%% file: main.tex
\documentclass[11pt]{article}
\usepackage[letterpaper,margin=1in]{geometry}
\usepackage[T1]{fontenc}
\usepackage{lmodern,microtype,amsmath,amssymb,amsthm,mathtools,booktabs,graphicx,xcolor,enumitem}
\usepackage[colorlinks,linkcolor=blue!50!black,citecolor=green!40!black,urlcolor=blue!50!black]{hyperref}
\usepackage[capitalise,nameinlink,noabbrev]{cleveref}
\usepackage{etoolbox}
\numberwithin{equation}{section}
\theoremstyle{plain}
\newtheorem{theorem}{Theorem}[section]
\newtheorem{lemma}[theorem]{Lemma}\newtheorem{proposition}[theorem]{Proposition}
\newtheorem{corollary}[theorem]{Corollary}\newtheorem{claim}[theorem]{Claim}\newtheorem{fact}[theorem]{Fact}
\theoremstyle{definition}
\newtheorem{definition}[theorem]{Definition}\newtheorem{openproblem}{Open Problem}
\theoremstyle{remark}\newtheorem{remark}[theorem]{Remark}
\newtheorem*{exactrestated}{\Cref{thm:exact} (restated)}
\newtheorem*{allrestated}{\Cref{thm:all} (restated)}
\newenvironment{claimproof}[1][Proof of claim]{\begin{proof}[#1]}{\end{proof}}
\AddToHook{env/lemma/begin}{\crefalias{theorem}{lemma}}
\AddToHook{env/proposition/begin}{\crefalias{theorem}{proposition}}
\AddToHook{env/corollary/begin}{\crefalias{theorem}{corollary}}
\AddToHook{env/claim/begin}{\crefalias{theorem}{claim}}
\AddToHook{env/fact/begin}{\crefalias{theorem}{fact}}
\AddToHook{env/definition/begin}{\crefalias{theorem}{definition}}
\AddToHook{env/remark/begin}{\crefalias{theorem}{remark}}
\crefname{claim}{Claim}{Claims}\crefname{fact}{Fact}{Facts}\crefname{openproblem}{Open Problem}{Open Problems}
\newcommand{\F}{\mathbb F}\newcommand{\N}{\mathbb N}\newcommand{\Z}{\mathbb Z}\newcommand{\Q}{\mathbb Q}\newcommand{\R}{\mathbb R}\newcommand{\T}{\mathbb T}
\newcommand{\rd}{\operatorname{rd}}\newcommand{\bos}{\mathtt{BOS}}\newcommand{\eos}{\mathtt{EOS}}\newcommand{\Rh}{\widehat R}
\newcommand{\TC}{\mathsf{TC}^0}\newcommand{\AC}{\mathsf{AC}^0}\newcommand{\NC}{\mathsf{NC}^1}\newcommand{\Lsp}{\mathsf L}
\newcommand{\REG}{\mathsf{REG}}\newcommand{\RoPE}[2]{\mathsf{RoPE}^{\mathsf{#1}}[#2]}\newcommand{\NoPE}[1]{\mathsf{NoPE}^{\mathsf{#1}}}
\newcommand{\poly}{\operatorname{poly}}\newcommand{\since}{\mathbin{\mathsf S}}\newcommand{\ip}[2]{\langle #1,#2\rangle}\newcommand{\eps}{\varepsilon}
\newcommand{\Leven}{L_{\mathrm{even}}}
\title{Rotary Transformers\\Recognize No New Regular Languages}
\newcommand{\authorentry}[3]{\begin{tabular}[t]{@{}c@{}}#1\\{\normalsize #2}\ifblank{#3}{}{\\{\normalsize\href{mailto:#3}{\texttt{#3}}}}\end{tabular}}
\author{\begin{tabular}[t]{@{}c@{\hspace{3em}}c@{}}
\authorentry{Xiaoyu Li}{University of New South Wales}{} &
\authorentry{Zhizhou Sha}{University of Texas at Austin}{}
\end{tabular}\\[2.3em]
\begin{tabular}[t]{@{}c@{\hspace{3em}}c@{\hspace{3em}}c@{}}
\authorentry{Suozhi Huang}{Princeton University}{} &
\authorentry{Xu Yang}{University of Texas at Austin}{} &
\authorentry{Zhongzhu Zhou}{FutureMLS}{}
\end{tabular}}
\date{}
\begin{document}
\begin{titlepage}\maketitle\thispagestyle{empty}
\begin{abstract}
We prove that rotary position embeddings do not change the class of regular languages that a causal Transformer of fixed numerical precision can recognize. This holds for every schedule of algebraic frequencies, and therefore for the standard schedule, in which queries and keys have an even dimension $D$ and their $d$-th pair of coordinates, for $1\le d\le D/2$, is rotated at position $n$ by the angle $n\theta_d$ with $\theta_d=\beta^{-2(d-1)/D}$, for any algebraic base $\beta>0$. It holds whether attention sums are rounded once or accumulated from left to right with rounding after every addition, although the class itself grows from the $\mathcal R$-trivial languages to the star-free languages when the second rule replaces the first. In particular, no such model decides whether its input has even length. For arbitrary real frequencies we give an exact criterion: the class remains unchanged if and only if the orbit of the rotation has a connected closure in the torus. The criterion fails, for instance, for $D=4$ and $\beta=\pi^{-2}$, and the language $(aa)^*$ of words of even length is then recognized. In general, rotations contribute to the regular languages exactly what a counter modulo~$q$ contributes, where $q$ is the number of connected components of this closure.

For algebraic frequencies the closure is connected because $\pi$ is transcendental, and rounded rotations then carry no information about position modulo any integer. For left-to-right sums we combine this fact with an ergodic argument, which uses that rounded addition is monotone.

We complement the collapse with a contrasting result at higher precision. With $\Theta(\log N)$ bits for inputs of length $N$ and with polynomial padding, the choice of encoding is immaterial: standard rotary and sinusoidal encodings, and under a causal mask also linear biases or no encoding at all, yield exactly $\mathsf L$-uniform $\mathsf{TC}^0$. Logarithmic precision is also necessary, even for simple languages: for models of constant depth and dimension without padding whose sums are rounded once, recognizing $(ab)^*$ requires $\Omega(\log N)$ bits with every fixed schedule of rational frequencies, and also without any encoding.
\end{abstract}
\end{titlepage}
\thispagestyle{empty}\setcounter{tocdepth}{2}{\small\makeatletter\patchcmd{\l@section}{1.0em}{0.8em}{}{\errmessage{toc patch failed}}\makeatother\tableofcontents}\newpage\setcounter{page}{1}
\input{sec/intro}\input{sec/overview}\input{sec/prelim}\input{sec/once}\input{sec/seq}\input{sec/log}\input{sec/threshold}
\bibliographystyle{alpha}\bibliography{refs}
\appendix\addtocontents{toc}{\protect\setcounter{tocdepth}{1}}\crefalias{section}{appendix}\crefalias{subsection}{appendix}\input{sec/app_prelim}\input{sec/app_clarify}\input{sec/app_examples}\input{sec/app_exact}\input{sec/experiments}\input{sec/app_related}\input{sec/app_discussion}\input{sec/app_open}
\end{document}

%% file: sec/intro.tex
\section{Introduction}
Self-attention treats its input as a set. Whatever a Transformer knows about the order of its input symbols it learns from a \emph{positional encoding}, or from a causal mask that hides the future. The encoding in widest use today is the rotary position embedding (RoPE) of Su et al.~\cite{su2024roformer}: before the query at position $n$ is compared with the key at position $j$, both are rotated, by angles proportional to $n$ and to $j$. How much computational power do these rotations add?

Circuit complexity gives a first answer. Chen et al.~\cite{chen2025circuit} proved that constant-depth Transformers with RoPE and polynomial precision can be simulated in uniform $\TC$, so they cannot evaluate Boolean formulas unless $\TC=\NC$. Their argument uses only that the encoding can itself be computed in $\TC$. It applies to every encoding in use, and for that reason it cannot tell one encoding from another. This leaves open the question that motivates the present paper:
\begin{center}\emph{When does the choice of positional encoding change what a Transformer can recognize?}\end{center}

The natural place to look for a difference is \emph{fixed precision}, where all activations lie in one finite set $\F$ regardless of the input length. In this regime the power of a causal Transformer without positional encoding is completely understood. If attention sums are rounded once, it recognizes exactly the languages whose syntactic monoid is $\mathcal R$-trivial (Li and Cotterell~\cite{li2025fixed}). If they are accumulated from left to right and rounded after every addition, it recognizes exactly the star-free languages (Nowak, Cotterell and Boumasmoud~\cite{nowak2026compositional}). For RoPE, Jerad et al.~\cite{jerad2026rope} settled the case of \emph{periodic} schedules, in which every frequency is a rational multiple of $2\pi$. For once-rounded sums these add exactly the predicates ``$n\equiv r\pmod m$''. The schedules used in practice are not periodic. For them, only a simulation up to a length that depends on the precision was known.

\subsection{Our results}\label{sec:results}
A \emph{schedule} is a finite set $\Theta\subset\R$ of frequencies. For an evaluation rule $\mathsf r\in\{\mathsf{once},\mathsf{seq}\}$, let $\RoPE{r}{\Theta}$ be the class of languages recognized by causal Transformers over some finite number set $\F$ whose rotations use frequencies from $\Theta$ and whose sums are rounded once, or sequentially after each addition. Let $\NoPE{r}$ be the corresponding class without positional encoding. Formal definitions are in \cref{sec:prelim}. Our first main result is that for algebraic frequencies the rotations contribute nothing to the recognition of regular languages.

\begin{theorem}[Collapse]\label{thm:main}
Let $\Theta$ be a finite nonempty set of real algebraic numbers. Then
\[\REG\cap\RoPE{once}{\Theta}=\NoPE{once}\qquad\text{and}\qquad\REG\cap\RoPE{seq}{\Theta}=\NoPE{seq}.\]
\end{theorem}

For queries and keys of even dimension $D$, the \emph{standard schedule} with base $\beta>0$ rotates the $d$-th pair of coordinates with the frequency $\theta_d=\beta^{-2(d-1)/D}$, for $1\le d\le D/2$. It is algebraic whenever $\beta$ is, and so are all schedules obtained from it by rounding the frequencies to floating-point numbers or by rescaling them with algebraic factors. The theorem concerns exact rotations that are rounded to $\F$. An implementation that uses floating-point frequencies and reduces $n\theta$ modulo a floating-point approximation of $2\pi$ computes a periodic function of $n$ instead. For $\theta=1$ and the single-precision value of $2\pi$, its period is $13{,}176{,}795$, and the theorem does not apply to it. The following consequence is worth stating separately.

\begin{corollary}\label{cor:main}
No fixed-precision causal Transformer with algebraic rotary frequencies recognizes $(aa)^*$ or \textsc{Parity}, under either evaluation rule. If sums are rounded once, then none recognizes $(ab)^*$ either.
\end{corollary}

Algebraicity is a convenient hypothesis, but it is not the reason for the collapse. Our second main result identifies the reason, and settles the question for all real schedules.

\begin{theorem}[Exact criterion]\label{thm:exact}
For every finite nonempty set $\Theta=\{\theta_1,\dots,\theta_h\}\subset\R$ the following are equivalent.
\begin{enumerate}[label=(\roman*),itemsep=1pt,topsep=2pt]
\item Every integer combination of elements of $\Theta$ that lies in $2\pi\Q$ lies in $2\pi\Z$.
\item The closure of $\{n(\theta_1,\dots,\theta_h):n\in\Z\}$ in the torus $(\R/2\pi\Z)^h$ is connected.
\item $\REG\cap\RoPE{once}{\Theta}=\NoPE{once}$.
\item $\REG\cap\RoPE{seq}{\Theta}=\NoPE{seq}$.
\end{enumerate}
\end{theorem}

If the frequencies are algebraic, then the transcendence of $\pi$ implies (i), and we recover \cref{thm:main}. Condition (i) also holds for Lebesgue-almost all $(\theta_1,\dots,\theta_h)$, and for all but countably many real bases of the standard schedule. It fails for $D=4$ and $\beta=\pi^{-2}$, where one of the two standard frequencies equals $\pi$ and $(aa)^*$ becomes recognizable (\cref{rem:base}). The criterion concerns the frequencies jointly. For example, neither of the frequencies $1$ and $1+\pi$ adds a regular language on its own, but together they suffice to recognize $(aa)^*$ (\cref{cor:two}). 

If the criterion fails, one would like to know which languages are added. The answer depends on $\Theta$ only through one integer. Let $q$ be the number of connected components of the orbit closure in (ii). Equivalently, $q$ is the least positive integer such that every integer combination of elements of $\Theta$ that lies in $2\pi\Q$ lies in $\frac{2\pi}q\Z$. We write $\mathsf P\psi$ for ``$\psi$ held at some earlier position'', and $\psi_1\since\psi_2$ for ``$\psi_2$ held at some earlier position, and $\psi_1$ has held since then''.

\begin{theorem}[All schedules]\label{thm:all}
Let $\Theta\subset\R$ be any finite nonempty set and let $q$ be as above. Let $L\subseteq\Sigma^*$ be a regular language, and let $\eta$ be the homomorphism from $\Sigma^*$ to the syntactic monoid of~$L$.
\begin{enumerate}[label=(\roman*),itemsep=1pt,topsep=2pt]
\item $L\in\RoPE{once}{\Theta}$ iff the monoid $\eta((\Sigma^q)^*)$ is $\mathcal R$-trivial. Equivalently, $L$ is defined, at the position after the last symbol, by a formula built from letters, the predicates $n\equiv r\pmod q$, Boolean connectives and $\mathsf P$.
\item $L\in\RoPE{seq}{\Theta}$ iff the monoid $\eta((\Sigma^q)^*)$ is aperiodic. Equivalently, $L$ is defined in the same way with $\since$ in place of $\mathsf P$.
\end{enumerate}
\end{theorem}

So a rotation contributes to the regular languages exactly what a counter modulo $q$ contributes. For $q=1$ this is the collapse. For periodic schedules and once-rounded sums, the description by formulas is due to Jerad et al.~\cite{jerad2026rope}. The theorem has consequences for all real frequencies (\cref{cor:all}). For instance, $(a^k)^*$ is recognized iff $k$ divides $q$, and no schedule whatsoever suffices to recognize \textsc{Parity}. We prove \cref{thm:main} in \cref{sec:once,sec:seq}, and derive \cref{thm:exact,thm:all} from its proof in \cref{sec:app-exact}.

The restriction to regular languages is necessary in all three theorems: under either rule, a single nonzero algebraic frequency suffices to recognize a non-regular language (\cref{prop:nonreg}). Moreover, the collapse is not shared by all encodings.

\begin{theorem}[Encodings differ at fixed precision]\label{thm:sep}The following hold.
\begin{enumerate}[label=(\roman*),itemsep=1pt,topsep=2pt]
\item $\NoPE{r}\subsetneq\REG\cap\RoPE{r}{\{\pi\}}$ for both rules $\mathsf r$.
\item If sums are rounded once, then linear biases (ALiBi) of any slope $\mu>\ln2$ suffice to recognize $\Sigma^*a$, which is not in $\NoPE{once}$ when $|\Sigma|\ge2$. If sums are rounded sequentially, then linear biases of any slope yield only languages in $\NoPE{seq}$.
\end{enumerate}
\end{theorem}

Part~(i) is due to Jerad et al.~\cite{jerad2026rope} for once-rounded sums. The picture changes completely once the precision is allowed to grow logarithmically with the length $N$ of the input.

\begin{theorem}[Encodings coincide at logarithmic precision]\label{thm:loginf}
Consider $\Lsp$-uniform families of constant-depth Transformers with $\Theta(\log N)$ bits of precision and polynomially many padding symbols. With or without a causal mask, the languages recognized with the standard rotary schedule of any algebraic base are exactly those in $\Lsp$-uniform $\TC$. The same holds for the standard sinusoidal encodings, which use the same frequencies. Under a causal mask it also holds for linear biases, for periodic rotary schedules, and for no positional encoding at all.
\end{theorem}

For free-form absolute encodings this characterization is due to Svete et al.~\cite{svete2026padded}, who build on London and Kanade~\cite{london2025pause}. \Cref{thm:loginf} shows in particular that the upper bound of~\cite{chen2025circuit} is tight for padded families. The full statement, for every encoding from which positions can be decoded and whose effect on the scores can be cancelled, is \cref{thm:log}.

The two regimes also differ in uniformity and padding. The next result shows that precision alone accounts for the change. Let $\Leven$ be the set of words over $\{a,b\}$ that have an $a$ at every even position.

\begin{theorem}[Precision threshold]\label{thm:thrinf}
Consider causal Transformer families without padding, of constant depth, residual width and key dimension, that evaluate sums sequentially.
\begin{enumerate}[label=(\roman*),itemsep=1pt,topsep=2pt]
\item With constant precision and a fixed algebraic rotary schedule, no family recognizes $\Leven$, even if all other parameters depend arbitrarily on $N$.
\item With $O(\log N)$ bits, $\Lsp$-uniform families recognize $\Leven$ with standard rotary, sinusoidal, linearly biased, and absent encodings.
\end{enumerate}
If sums are rounded once, both statements also hold for $(ab)^*$ in place of $\Leven$.
\end{theorem}

For once-rounded sums we can locate the threshold: nothing below logarithmic precision is enough.

\begin{theorem}[Logarithmic precision is necessary]\label{thm:bitsinf}
Consider families as in \cref{thm:thrinf}, but with once-rounded sums, over the fixed-point numbers with $b(N)\ge1$ integer and $b(N)$ fractional bits. Let the schedule be a fixed finite set of rational frequencies; the set $\{0\}$, which means no encoding, is allowed. If such a family recognizes $(ab)^*$, then $b(N)=\Omega(\log N)$ for even $N$, even if all other parameters depend arbitrarily on $N$.
\end{theorem}

Many standard schedules consist of rational numbers, for instance $\{1,10^{-2}\}$ for $D=4$ and $\beta=10^4$, and so does every schedule whose frequencies are stored as floating-point numbers. By \cref{thm:thrinf}, the bound is tight. We prove a more general statement, \cref{thm:bits}, in \cref{sec:app-bits}. For sequential sums we have a bound of this kind only without positional encoding (\cref{prop:bitsseq}).

\begin{table}[t]\centering\small
\begin{tabular}{@{}llll@{}}\toprule
& \multicolumn{2}{c}{Regular languages at fixed precision} & \\\cmidrule(lr){2-3}
Encoding & rounded once & rounded sequentially & $\Theta(\log N)$ bits, padded\\\midrule
none (causal) & $\mathcal R$-trivial \cite{li2025fixed} & star-free \cite{nowak2026compositional} & $\Lsp$-uniform $\TC$\\
rotary, algebraic & $\mathcal R$-trivial & star-free & $\Lsp$-uniform $\TC$\\
rotary, periodic & $\mathcal R$-trivial $+$ modular \cite{jerad2026rope} & star-free $+$ modular & $\Lsp$-uniform $\TC$ (causal)\\
linear bias (causal) & contains $\Sigma^*a$ if $\mu>\ln2$ & $\subseteq$ star-free & $\Lsp$-uniform $\TC$\\\bottomrule
\end{tabular}
\caption{Summary of results. Entries without a citation are proved in this paper. In the last column, ``rotary, algebraic'' refers to standard schedules.}\label{tab:summary}
\end{table}

\Cref{tab:summary} summarizes the results. The theorems describe what a model can represent and not what training finds. In \cref{sec:exp} we report numerical checks of the constructions and small training experiments. They agree with the theory; for instance, models without positional encoding do learn $(ab)^*$ under sequential rounding ($8$ of $20$ runs generalize without error from length $40$ to length $1024$) and never do so when sums are rounded once ($0$ of $20$).

\subsection{Related work}\label{sec:related}
\paragraph{Fixed precision.} The logical characterization of~\cite{li2025fixed} extends to positional encodings in the sense that a fixed-precision encoding amounts to some family of numerical predicates. Which predicates rotary encodings provide was left open there, and was answered for periodic schedules in~\cite{jerad2026rope}. The algebraic method of~\cite{nowak2026compositional} covers sequential summation but not positional encodings: the authors point out that tagging symbols with positions is not a morphism, so their decomposition of the recognizing semigroup is unavailable. We avoid this obstacle by comparing words at different positions that carry the same labels.

\paragraph{Growing precision.} Simulations of Transformers by threshold circuits go back to Merrill and Sabharwal~\cite{merrill2023parallelism} and were refined by Chiang~\cite{chiang2025uniform} and, for RoPE, by Chen et al.~\cite{chen2025circuit}. Exact characterizations with padding are due to Merrill and Sabharwal~\cite{merrill2025padding}, London and Kanade~\cite{london2025pause}, and Svete et al.~\cite{svete2026padded}. Our circuit simulation follows their pattern of wire and gate tokens. Br\"osamle and Eckstein~\cite[Appendix~F.2]{brosamle2026low} extract the binary expansion of a position from rotations with frequencies $2\pi/2^s$, using a number of layers that grows with the number of bits. We use the standard frequency~$1$ and constant depth, at the cost of logarithmic precision. That a causal mask alone reveals positions is well known; see, e.g.,~\cite{kazemnejad2023impact}. Our work is also inspired by recent work on communication protocols for LLM multi-agent systems~\cite{du2025protocolbench} and on agentic scientific literature search~\cite{li2026multi}. Further related work is discussed in \cref{sec:app-related}.

\subsection{Open problems}\label{sec:open}
\begin{openproblem}\label{op:format}
Fix a number set $\F$, for instance that of \texttt{float32}, and the sequential rule. Is every regular language that is recognized over $\F$ with an algebraic rotary schedule also recognized over the same $\F$ without positional encoding?
\end{openproblem}
\noindent Our upper bound holds for each $\F$, but the matching construction chooses $\F$ freely. Over a prescribed $\F$, both classes may be smaller than the class of star-free languages.
\begin{openproblem}\label{op:tree}
Does the collapse persist for pairwise summation?
\end{openproblem}
\noindent Here the order of additions depends on the length of the input, and prefixes no longer determine the state of the computation. Both of our proofs rest on this property. If sums are instead split into blocks of a fixed size, then the collapse fails (\cref{prop:block}).
\begin{openproblem}\label{op:uniform}
Is the choice of encoding immaterial at logarithmic precision for \emph{fully uniform} models, in which one set of parameters serves all lengths?
\end{openproblem}
\noindent The proof of \cref{thm:loginf} uses lookup tables of polynomial size, which a single set of parameters cannot provide. Further open problems and partial answers are collected in \cref{sec:app-open}.

\subsection{Organization}
\Cref{sec:overview} gives an overview of the proofs. \Cref{sec:prelim} fixes the model. \Cref{sec:once} proves the collapse for once-rounded sums, and \cref{sec:seq} for sequential sums. \Cref{sec:log} treats logarithmic precision and \cref{sec:threshold} the precision threshold. The appendices contain additional background (\cref{sec:app-prelim}), clarifications on the model (\cref{sec:app-clar}), examples (\cref{sec:app-ex}), the proofs of the exact criterion and of the classification for all schedules (\cref{sec:app-exact}), experiments (\cref{sec:exp}), additional related work (\cref{sec:app-related}), further discussion (\cref{sec:app-disc}), and further results and open problems (\cref{sec:app-open}).

%% file: sec/overview.tex
\section{Technical Overview}\label{sec:overview}
\subsection{Why rotations cannot count}\label{sec:ov-count}
Consider the simplest instance of the problem: the alphabet is $\{a\}$, there is one frequency $\theta=1$, and the model must decide whether the length $N$ of its input is even. Everything the model can learn about a position $n$ from the rotation is the rounded value $\Rh_n=\rd(\cos n,\sin n)$, which takes finitely many values. Call this value the \emph{label} of~$n$. If the frequency were $\theta=\pi$, the labels of even and odd positions would differ, and the model could read off the parity of $N$.

For $\theta=1$ this fails. The points $2n\bmod2\pi$ are dense in the circle, because $\pi$ is irrational, and so are the points $(2n+1)\bmod2\pi$. Every arc on which the rounded value is constant is visited by even and by odd positions, infinitely often. A label therefore says nothing about parity.

With several frequencies the same argument needs more than irrationality. The points $n\theta=(n\theta_1,\dots,n\theta_h)$ lie on a torus, and their closure $H$ is a closed subgroup, possibly of smaller dimension. If $H$ had several connected components, the component of $n\theta$ would determine $n$ modulo some $m>1$. This is what happens for periodic schedules. The components of $H$ are detected by integer combinations $a_1\theta_1+\dots+a_h\theta_h$ that are rational multiples of $2\pi$ without being multiples of $2\pi$. If the frequencies are algebraic, such a combination is an algebraic number, and the transcendence of $\pi$ forces it to vanish. Hence $H$ is connected. A connected group has no closed subgroup of finite index, so every arithmetic progression of positions is dense in $H$. We conclude (\cref{lem:rec}): \emph{every block of consecutive labels that occurs at a late position occurs again, arbitrarily late, in every residue class modulo every integer.}

Conversely, suppose that $H$ has $q\ge2$ components. Then the component of $n\theta$ determines $n$ modulo $q$, and since distinct components have positive distance, an approximation of the phase determines the component. A head that compares position $n$ with the first token returns one bit of information about the phase, namely on which side of a half circle it lies. Finitely many such heads, with queries in different directions, locate the phase up to any desired error. So the model can count modulo $q$. This proves the necessity of the condition in \cref{thm:exact}. It also shows how \cref{thm:all} arises: positions in the same component are as well mixed as in the connected case, so the arguments below apply to words whose lengths are divisible by $q$, and the residue modulo $q$ is all that the rotation adds.

\subsection{From counting to all regular languages}\label{sec:ov-once}
Let $L$ be a regular language recognized with algebraic frequencies, and suppose that sums are rounded once. To show that the syntactic monoid of $L$ is $\mathcal R$-trivial we must prove, for all words $u,s,t,v$ and a suitable exponent~$\omega$,
\begin{equation}\label{eq:ov}
u(st)^{\omega}s\,v\in L\iff u(st)^{\omega}v\in L.
\end{equation}
The known proofs for models without positional encoding proceed by translation into logic or into a semigroup. Both routes become awkward when symbols carry position labels, since the two words in \eqref{eq:ov} place $v$ at different positions, where the labels differ.

We argue directly on the computation. Two observations suffice. First, a fixed-precision head cannot count: its output depends on how often each type of token has occurred only up to a constant threshold $T$ (\cref{lem:cap}). These capped counts are nondecreasing along the infinite word $u\,st\,st\,st\cdots$, so from some point on they no longer change. Second, the exponents in \eqref{eq:ov} are not rigid. Because $L$ is regular, we may replace the two occurrences of $\omega$ by any multiples $a\omega$ and $b\omega$, independently of each other. This shifts the two copies of $v$ to positions in two fixed residue classes, and by the recurrence property we can choose $a$ and $b$ so that both copies see \emph{the same labels} and lie beyond the point of stabilization. The two computations then agree on all of $v$, and \eqref{eq:ov} follows.

The reverse inclusion asks for something that is obvious without rotations: a head that detects whether some earlier position has a given property. With rotations, the score between two positions oscillates with their distance. We let several heads look in different directions. Whatever the phase, one of four orthogonal directions has cosine at least $1/\sqrt2$, and the decisions of $16$ heads can be combined into the correct answer (\cref{lem:rlower}). This works for all real frequencies.

\subsection{Sequential summation}\label{sec:ov-seq}
If the sum is rounded after every addition, the first observation fails. The accumulator performs a walk $o\mapsto\rd(o+t)$ on the finite set $\F$, driven by summands of both signs. It may move forever, and the point of stabilization need not exist. This is not a weakness of the proof: the class of recognized languages does grow, to include $(ab)^*$ and all other star-free languages.

What must be shown now is that $L$ is star-free, that is, $us^{\omega}v\in L\iff us^{\omega+1}v\in L$. As before we want two positions $n_1$ and $n_2$ in the residue classes prescribed by these words at which the labels agree. In addition the \emph{states} of all accumulators must agree, and these now depend on the entire past.

The structure that replaces stabilization is monotonicity. Rounding is monotone, so $o\mapsto\rd(o+t)$ is a nondecreasing map of the chain $\F$. Consider the computation on $us^\infty$ as a dynamical system: the base is the rotation on $H$ together with the position modulo $m=\omega|s|$, and the accumulator states form a finite fibre. Take an ergodic invariant measure of this system. Over almost every point $g$ of the base, the possible states of an accumulator form a finite subset $S(g)$ of a chain, and one step of the computation maps $S(g)$ onto $S(Rg)$. By ergodicity the size of $S(g)$ is constant, so the map is a \emph{bijection}. A monotone bijection between finite chains preserves ranks. The rank of the current state is therefore an invariant of the dynamics, and hence constant. In other words, the state is a \emph{function} $\varphi(g)$ of the phase and of the position modulo $m$ (\cref{lem:graph}).

The same rank argument, applied to the translates of $\varphi$ under the shift by $|s|$ positions, shows that $\varphi$ depends on the position only modulo $|s|$ and not modulo $\omega|s|$. This is the statement we need: the phases, the labels and the states that occur in the residue class of $n_1$ are the same as those in the class of $n_2$. A weak-limit argument transfers it from the invariant measure to the actual computation.

\subsection{Logarithmic precision}\label{sec:ov-log}
With $\Theta(\log N)$ bits, a position can be read off from its rotation. Two positions $n\ne n'$ below $M=\poly(N)$ have phases at distance about $|k-2\pi l|$ for integers $k=n-n'$ and $l$, and this is at least $1/\poly(M)$ because $\pi$ has a finite irrationality measure, a theorem of Mahler. A single attention layer that compares each position with the first token separates all positions, and a lookup table turns the result into~$n$. Once a token knows its position, it can multiply its queries and keys by the inverse rotation in advance. The rotation applied by the model then cancels, and attention behaves as if there were no encoding. From here on, all encodings that allow these two steps, \emph{decoding} and \emph{neutralizing}, are on the same footing, and a standard simulation of threshold circuits applies.

\subsection{The threshold}\label{sec:ov-thr}
To isolate the role of precision we must rule out constant-precision families whose parameters depend on $N$ in an arbitrary way. Such a family uses only finitely many different computations, so it is enough to defeat each of them at all large lengths. For $\Leven$ under sequential summation, we compare the runs on $a^{p-1}ba^{N-p}$ for odd and even $p$ and show that an odd and an even run must eventually merge. By the argument of \cref{sec:ov-seq}, every run settles on one of finitely many graphs $\varphi_k$ over the base. Which graph it settles on depends on the phase at which the letter $b$ was read, and again not on the parity of its position. So some odd run and some even run settle on the same graph, and from then on they are indistinguishable.

For once-rounded sums the argument can be made quantitative, which gives \cref{thm:bitsinf}. With $b$ bits there are $2^{O(b)}$ types, and their capped counts change at most $2^{O(b)}$ times in total. So a word of length $N\ge2^{Cb}$, for a large constant $C$, contains a long interval in which no count changes. Since the irrationality measure of $\pi$ is finite, labels recur within this interval at positions of the other parity, and two adjacent letters of $(ab)^{N/2}$ can be exchanged without any effect on the computation.

%% file: sec/prelim.tex
\section{Preliminaries}\label{sec:prelim}
\paragraph{Notation.} We write $\T=\R/2\pi\Z$ and $[n]=\{1,\dots,n\}$. For $\theta\in\R$ let $R(\theta)=\left(\begin{smallmatrix}\cos\theta&-\sin\theta\\\sin\theta&\cos\theta\end{smallmatrix}\right)$. A number is \emph{algebraic} if it is a root of a nonzero polynomial with rational coefficients. Alphabets are finite, $\Sigma^*$ is the set of words over $\Sigma$, and $|w|$ is the length of $w$. We write $\REG$ for the class of regular languages.

\subsection{Transformers of fixed precision}
\begin{definition}[Number set]\label{def:F}
A \emph{number set} is a finite set $\F\subset\R\cup\{\pm\infty\}$ with $0,1,\infty\in\F$, together with a nondecreasing map $\rd:\R\cup\{\pm\infty\}\to\F$ that fixes $\F$ pointwise and satisfies $\rd(x)=\infty$ for all $x$ above some bound $B$. We extend $\rd$ to vectors and matrices entrywise, and we set $x/\infty=0$ for finite $x$ and $0\cdot(\pm\infty)=0$.
\end{definition}

\begin{definition}[Schedule and labels]\label{def:schedule}
A \emph{schedule} is a finite nonempty set $\Theta\subset\R$. The \emph{label} of a position $n\in\N$ is the tuple $\Rh_n=(\rd(R(n\theta)))_{\theta\in\Theta}$. The \emph{standard schedule} of dimension $D$ and base $\beta>0$ is $\{\beta^{-2(d-1)/D}:1\le d\le D/2\}$. A schedule is \emph{algebraic} if all its elements are.
\end{definition}

Labels take finitely many values. As in~\cite{jerad2026rope}, they are roundings of the exact rotation.

\begin{definition}[Fixed-precision Transformer]\label{def:tf}
A \emph{fixed-precision causal Transformer} over $\F$ with schedule $\Theta$ consists of finitely many layers, each with finitely many heads. It reads a word $w=w_1\cdots w_N\in\Sigma^*$ as $\bos\,w\,\eos$ at positions $0,\dots,N+1$. Every position $n$ holds a \emph{state} $x_n\in\F^D$, which is initially a function of its symbol. In each layer, a head computes
\[q_n=\rd\bigl(R_{(n)}\,Q(x_n)\bigr),\qquad k_n=\rd\bigl(R_{(n)}\,K(x_n)\bigr),\qquad v_n=V(x_n),\qquad S_{n,j}=\rd(\ip{q_n}{k_j})\quad(j<n),\]
where $Q,K,V$ are arbitrary maps between finite sets, $R_{(n)}$ is block diagonal with $2\times2$ blocks taken from $\Rh_n$, and each coordinate pair has been assigned a frequency in $\Theta$. The head returns the average of the values $v_j$, $j<n$, with softmax weights, evaluated by one of the rules of \cref{def:rules}. The new state $x_n$ is an arbitrary function of the old state and of the outputs of the heads. The word is accepted or rejected according to the final state at $\eos$. One set of parameters serves all lengths.
\end{definition}

A coordinate pair of frequency $0$ is not rotated, so $\Theta=\{0\}$ describes a Transformer without positional encoding. Heads with \emph{linear biases} (ALiBi,~\cite{press2022alibi}) of slope $\mu>0$ use $\Theta=\{0\}$ and $S_{n,j}=\rd(\ip{q_n}{k_j}-\mu(n-j))$ instead.

\begin{definition}[Evaluation rules]\label{def:rules}
Let $m_n=\max_{j<n}S_{n,j}$ and $e_{n,j}=\rd(\exp(S_{n,j}-m_n))$.
\begin{itemize}[itemsep=1pt,topsep=2pt]
\item Under the \emph{once-rounded} rule, $Z_n=\rd\bigl(\sum_{j<n}e_{n,j}\bigr)$, $\alpha_{n,j}=\rd(e_{n,j}/Z_n)$, and the output is $\rd\bigl(\sum_{j<n}\alpha_{n,j}v_j\bigr)$, where both sums are exact before rounding.
\item Under the \emph{sequential} rule, $Z_n$ and the output are the final values of $z\gets\rd(z+e_{n,j})$ and $o\gets\rd(o+\rd(\alpha_{n,j}v_j))$, computed for $j=0,1,\dots,n-1$ from the initial value $0$. Here we assume that scores and values are finite.
\end{itemize}
Under the once-rounded rule, infinite scores or values are treated by any fixed convention that depends only on the set of pairs $(S_{n,j},v_j)$ that occur. The output at position $0$ is a fixed constant.
\end{definition}

The first rule is the convention under which the characterization of~\cite{li2025fixed} is proved. The second is left-to-right summation as in floating-point arithmetic.

\begin{definition}[Language classes]\label{def:classes}
For $\mathsf r\in\{\mathsf{once},\mathsf{seq}\}$ let $\RoPE{r}{\Theta}$ be the class of languages recognized by fixed-precision causal Transformers with schedule $\Theta$ and rule $\mathsf r$, over some number set $\F$. Let $\NoPE{r}=\RoPE{r}{\{0\}}$.
\end{definition}

\subsection{Regular languages}
The \emph{syntactic monoid} of $L\subseteq\Sigma^*$ is the quotient of $\Sigma^*$ by the congruence $x\sim y$ iff $uxv\in L\Leftrightarrow uyv\in L$ for all $u,v$. It is finite iff $L$ is regular. In a finite monoid there is an integer $\omega\ge1$ such that $x^\omega$ is idempotent for every $x$. The monoid is \emph{$\mathcal R$-trivial} if $(xy)^\omega x=(xy)^\omega$ for all $x,y$, and \emph{aperiodic} if $x^{\omega+1}=x^\omega$ for all $x$. A language is \emph{star-free} if it is obtained from finite languages by Boolean operations and concatenation.

\begin{fact}[\cite{brzozowski1980rtrivial}]\label{fact:rtriv}
A regular language has an $\mathcal R$-trivial syntactic monoid iff its minimal automaton has no cycles other than self-loops.
\end{fact}
\begin{fact}[\cite{schutzenberger1965finite,mcnaughton1971counter,kamp1968tense,gabbay1980temporal}]\label{fact:sf}
For a regular language $L$ the following are equivalent: $L$ is star-free; its syntactic monoid is aperiodic; $L$ is definable in $\mathsf{FO}[<]$; $L$ is defined, at the position after the last symbol, by a formula built from letters, Boolean connectives and the strict operator $\since$. Here $\psi_1\since\psi_2$ holds at $n$ iff $\psi_2$ holds at some $k<n$ and $\psi_1$ holds at every $j$ with $k<j<n$.
\end{fact}
\begin{fact}[\cite{li2025fixed}]\label{fact:nope}
$\NoPE{once}$ is the class of regular languages with an $\mathcal R$-trivial syntactic monoid. Equivalently, it is the class of languages that are defined, at the position after the last symbol, by a formula built from letters, Boolean connectives and the strict operator $\mathsf P$, where $\mathsf P\psi$ holds at $n$ iff $\psi$ holds at some $j$ with $1\le j<n$.
\end{fact}

\section{Recurrence of Rounded Rotations}\label{sec:rec}
The following lemma is the only place where the arithmetic of the frequencies enters.
\begin{lemma}[Recurrence]\label{lem:rec}
Let $\Theta$ be an algebraic schedule, let $\F$ be a number set, and let $K\ge0$. There is $n_0\in\N$ such that for all $n\ge n_0$, all $m\ge1$, $r\in\Z$ and $n_1\in\N$, there is $n'\ge n_1$ with
\[n'\equiv r\pmod m\qquad\text{and}\qquad\Rh_{n'+k}=\Rh_{n+k}\ \text{ for all }0\le k\le K.\]
\end{lemma}
Write $\Theta=\{\theta_1,\dots,\theta_h\}$ and $\theta=(\theta_1,\dots,\theta_h)\in\T^h$, and let $H\subseteq\T^h$ be the closure of $\{n\theta:n\in\Z\}$. This is a compact abelian group.

\begin{claim}\label{cl:conn}
$H$ is connected.
\end{claim}
\begin{claimproof}
A compact abelian group is connected iff its character group is torsion-free. Every character of $H$ is the restriction of $x\mapsto e^{i\ip ax}$ for some $a\in\Z^h$. Suppose that such a restriction has finite order $q$. Then $q\ip a\theta\in2\pi\Z$, where $\ip a\theta=\sum_da_d\theta_d$ is computed in $\R$ and is therefore algebraic. Since $\pi$ is transcendental, $\ip a\theta=0$. The character is thus trivial at $\theta$, and hence on $H$.
\end{claimproof}
\begin{claim}\label{cl:dense}
For all $m\ge1$, $r\in\Z$ and $n_1\in\N$, the set $\{n'\theta:n'\ge n_1,\ n'\equiv r\pmod m\}$ is dense in $H$.
\end{claim}
\begin{claimproof}
Let $H_m$ be the closure of $\{mk\theta:k\in\Z\}$. This is a closed subgroup of $H$, and $H=\bigcup_{0\le s<m}(s\theta+H_m)$. So $H_m$ has finite index and is open. By \cref{cl:conn}, $H_m=H$. In a compact group the closure of $\{mk\theta:k\ge k_0\}$ is $H_m$ for every $k_0$. The set in question therefore has closure $r\theta+H=H$.
\end{claimproof}
\begin{proof}[Proof of \cref{lem:rec}]
Since $\F$ is finite and sine and cosine are piecewise monotone, there is a finite set $E\subset\T$ outside which $\rd\circ\cos$, $\rd\circ\sin$ and $\rd\circ(-\sin)$ are locally constant. If $\theta_d\ne0$, then $\theta_d/2\pi$ is irrational, so $n\mapsto n\theta_d\in\T$ is injective and $n\theta_d\in E$ for only finitely many $n$. Let $n_0$ exceed all these $n$, over all $d$ with $\theta_d\ne0$.

Let $n\ge n_0$. The label block of a phase $x\in H$, that is, the tuple of roundings of $R(x_d+k\theta_d)$ over all $d$ and $0\le k\le K$, is constant for $x$ in $U\cap H$, where $U$ is some neighbourhood of $n\theta$. (Coordinates with $\theta_d=0$ vanish on $H$.) By \cref{cl:dense}, some $n'\ge n_1$ with $n'\equiv r\pmod m$ satisfies $n'\theta\in U\cap H$.
\end{proof}
We write $E$, $H$ and $\theta$ with the meaning above throughout the paper.

%% file: sec/once.tex
\section{Collapse for Once-Rounded Sums}\label{sec:once}
In this section sums are rounded once. We prove the first half of \cref{thm:main}.
\subsection{Heads count up to a threshold}
The \emph{type} of position $n$ at a layer is the pair $\sigma_n=(x_n,\Rh_n)$ of its state before that layer and its label.
\begin{lemma}[Capped counts]\label{lem:cap}
For every number set $\F$ there is $T\in\N$ such that, in every layer, the new state of position $n$ is a function of its type and of the capped counts
\[c_n(\sigma)=\min\bigl(T,\,|\{j<n:\sigma_j=\sigma\}|\bigr),\]
where $\sigma$ ranges over the finitely many types.
\end{lemma}
\begin{proof}
Fix a head and a position $n$. Both $S_{n,j}$ and $v_j$ depend only on $\sigma_n$ and $\sigma_j$. For a type $\sigma$ let $C(\sigma)$ be the number of $j<n$ with $\sigma_j=\sigma$, and let $S_\sigma$ and $v_\sigma$ be the corresponding score and value. The maximum $m_n$ depends only on the set of types that occur. Let $e_\sigma\in[0,1]$ be the rounded exponential, let $\eps$ be the least positive element of $\F$, and let $T=\lceil B/\eps\rceil+1$.

If some type with $e_\sigma>0$ has $C(\sigma)\ge T$, then $\sum_\sigma C(\sigma)e_\sigma>B$. The same holds with $c_n$ in place of $C$. In both cases $Z_n=\infty$ and all weights vanish. Otherwise $C(\sigma)=c_n(\sigma)$ for all types with $e_\sigma>0$, and all other types have weight $0$. So both sums are determined by the capped counts.
\end{proof}

\subsection{Detecting the past with rotated scores}
The next lemma gives one inclusion of the theorem. It holds for all real frequencies.
\begin{lemma}\label{lem:rlower}
For every schedule $\Theta$ we have $\NoPE{once}\subseteq\RoPE{once}{\Theta}$.
\end{lemma}
\begin{proof}
By \cref{fact:nope} it suffices to evaluate, at every position, a formula built from letters, Boolean connectives and $\mathsf P$. Boolean connectives are position-wise. We evaluate each occurrence of $\mathsf P\psi$ by one layer.

Let $\F=(\tfrac1{16}\Z\cap[-64,64])\cup\{\infty\}$, with rounding to the nearest element, to $-64$ below $-64$, and to $\infty$ above $70$. Then $e^{-x}$ rounds to $0$ for all $x\ge5$. Let $\theta\in\Theta$, and let $U=\{(\pm1,0),(0,\pm1)\}$. For each pair $(u,u')\in U^2$ we use a head with two coordinate pairs, both of frequency $\theta$. Every position has the query $(32u,8u')$. A position $j\ge1$ at which $\psi$ holds has the key $((1,0),(0,0))$, the symbol $\bos$ has the key $((0,0),(1,0))$, and all other keys are $0$. The value is $1$ at $\bos$ and $0$ elsewhere. We claim that at every position $n\ge1$,
\begin{equation}\label{eq:sixteen}
\mathsf P\psi\text{ fails}\iff\text{there is }u'\in U\text{ such that for all }u\in U\text{ the head }(u,u')\text{ returns }1.
\end{equation}

\emph{Scores.} The entries of the labels have error at most $\frac1{32}$, and the products with $32$ and $8$ are in $\F$. The score of $\bos$ is $8c'$, where $c'$ is the rounded value of $\ip{R(n\theta)u'}{(1,0)}$. It is at most $8$. A position $j$ at which $\psi$ holds has a score that differs from $32\ip{R((n-j)\theta)u}{(1,0)}$ by less than $3$. All other scores are $0$. As $u$ ranges over $U$, the number $\ip{R(\vartheta)u}{(1,0)}$ takes the values $\pm\cos\vartheta$ and $\pm\sin\vartheta$, one of which is at least $1/\sqrt2$.

\emph{Suppose that $\mathsf P\psi$ holds}, and let $\psi$ hold at $j$ with $1\le j<n$. Choose $u$ such that the score of $j$ is at least $32/\sqrt2-3>19$. For every $u'$ the score of $\bos$ is smaller by more than $5$, its weight is $0$, and the head $(u,u')$ returns $0$.

\emph{Suppose that $\mathsf P\psi$ fails.} Choose $u'$ such that the score of $\bos$ is at least $8(1/\sqrt2-\frac1{32})>5$. For every $u$, all other scores are $0$, and their exponentials round to $0$. So $Z_n=1$ and the head $(u,u')$ returns $1$.
\end{proof}

\subsection{The collapse}
\begin{theorem}\label{thm:collapse}
Let $\Theta$ be an algebraic schedule. Then $\REG\cap\RoPE{once}{\Theta}=\NoPE{once}$, and both are equal to the class of regular languages with an $\mathcal R$-trivial syntactic monoid.
\end{theorem}
\begin{proof}
The inclusion from right to left is \cref{lem:rlower}, since all languages in $\NoPE{once}$ are regular. For the other inclusion, let $L\in\REG\cap\RoPE{once}{\Theta}$. Let $M$ be its syntactic monoid and let $\omega\ge1$ be such that $x^\omega$ is idempotent for all $x\in M$. By \cref{fact:nope} it suffices to show that $M$ is $\mathcal R$-trivial. So we fix words $u,s,t,v$ and show that
\begin{equation}\label{eq:goal}
u(st)^\omega s\,v\in L\iff u(st)^\omega v\in L.
\end{equation}
If $st$ is empty there is nothing to prove. Let $\ell=|st|\ge1$. By idempotence $(st)^{a\omega}=(st)^\omega$ in $M$ for all $a\ge1$. Hence each of the two exponents in \eqref{eq:goal} may be replaced, independently, by any positive multiple of $\omega$.

\begin{claim}[Stabilization]\label{cl:stab}
In the computation on the infinite word $\bos\,u(st)(st)\cdots$ there is $I\in\N$ such that in every layer the capped counts $c_n$ are equal to a limit $\kappa$ for all $n\ge I$.
\end{claim}
\begin{claimproof}
The computation is well defined because attention is causal. In each layer and for each type, $c_n(\sigma)$ is nondecreasing in $n$ and bounded by $T$.
\end{claimproof}

\begin{claim}[Alignment]\label{cl:align}
There are $a,b\ge1$ such that $p_1=|u|+a\omega\ell+|s|$ and $p_2=|u|+b\omega\ell$ satisfy $p_1,p_2\ge I$ and $\Rh_{p_1+1+k}=\Rh_{p_2+1+k}$ for $0\le k\le|v|$.
\end{claim}
\begin{claimproof}
Let $n_0$ be the number from \cref{lem:rec} for $K=|v|$. Choose $a$ with $p_1\ge\max(I,n_0)$. Apply \cref{lem:rec} with $n=p_1+1$, $m=\omega\ell$ and $r=|u|+1$ to obtain arbitrarily large $n'\equiv|u|+1\pmod{\omega\ell}$ with the same label block, and write $n'=p_2+1$.
\end{claimproof}

Let $w_1=u(st)^{a\omega}s\,v$ and $w_2=u(st)^{b\omega}v$. The first $p_i$ symbols of $w_i$ form a prefix of $u(st)(st)\cdots$. By causality and \cref{cl:stab}, the capped counts over positions at most $p_i$ are equal to $\kappa$ in every layer, for $i=1$ and $i=2$.

\begin{claim}\label{cl:agree}
For $0\le k\le|v|$ and in every layer, the state at position $p_1+1+k$ in the computation on $w_1$ equals the state at position $p_2+1+k$ in the computation on $w_2$.
\end{claim}
\begin{claimproof}
We use induction on $k$ and, for fixed $k$, on the layer. The symbols at the two positions agree: they are the $(k+1)$-st symbol of $v$, or $\eos$ if $k=|v|$. The labels agree by \cref{cl:align}. The capped counts agree because they are determined by $\kappa$ and by the types of the $k$ preceding positions. \Cref{lem:cap} yields the claim.
\end{claimproof}
For $k=|v|$ the two states at $\eos$ coincide. Hence $w_1\in L\iff w_2\in L$, which gives \eqref{eq:goal}.
\end{proof}

\begin{corollary}\label{cor:langs}
Let $\Theta$ be algebraic. Then $\RoPE{once}{\Theta}$ contains none of the languages $(aa)^*$, $(ab)^*$, \textsc{Parity}, $\Sigma^*a$ for $|\Sigma|\ge2$, and $\Sigma^*ab\,\Sigma^*$ for $|\Sigma|\ge3$.
\end{corollary}
\begin{proof}
Each of these minimal automata has a cycle through two states. Apply \cref{thm:collapse}, \cref{fact:nope,fact:rtriv}.
\end{proof}

\begin{remark}\label{rem:abs}
The proof that $\REG\cap\RoPE{once}{\Theta}\subseteq\NoPE{once}$ uses only the property stated in \cref{lem:rec}. It applies without change to absolute sinusoidal encodings with algebraic frequencies, and to every encoding that attaches to each position a label from a finite set with this recurrence property.
\end{remark}
\begin{remark}[On the base]\label{rem:base}
Algebraicity cannot simply be dropped. For $D=4$ and $\beta=\pi^{-2}$ the standard schedule contains $\beta^{-1/2}=\pi$, whose rotations have period $2$, and $(aa)^*$ becomes recognizable (\cref{prop:periodic}). The proof uses algebraicity only through the implication $\ip a\theta\in2\pi\Q\Rightarrow\ip a\theta=0$. For fixed nonzero $a\in\Z^{D/2}$ and $\rho\in\Q$, the equation $\sum_da_d\beta^{-2(d-1)/D}=2\pi\rho$ has finitely many solutions $\beta>0$: its left side is a nonzero polynomial in $\beta^{-2/D}$, and if this polynomial is constant, then it is a nonzero integer and not in $2\pi\Q$. So the collapse holds for all but countably many real bases.
\end{remark}

\subsection{What encodings can do at fixed precision}\label{sec:sep}
We now show that other encodings behave differently, and that \cref{thm:collapse} does not extend beyond the regular languages. The first proposition holds for both evaluation rules.
\begin{proposition}[Periodic schedules]\label{prop:periodic}
$(aa)^*\in\RoPE{r}{\{\pi\}}$ for $\mathsf r\in\{\mathsf{once},\mathsf{seq}\}$.
\end{proposition}
\begin{proof}
Let $\F=\{-10,-1,0,1,10,100,101,\infty\}$ with rounding to the nearest element, and to $\infty$ above $200$. Use one head of frequency $\pi$ with $Q\equiv(-10,0)$. At $\bos$ let $K=(1,0)$ and $V=1$, and let $K$ and $V$ vanish elsewhere. The score of $\bos$ is $10$ at odd positions and $-10$ at even positions, and all other scores are $0$. Since $e^{-10}$ rounds to $0$, the head returns $1$ at odd positions and $0$ at even positions $n\ge2$. The position of $\eos$ is $N+1$.
\end{proof}

\begin{proposition}[Linear biases]\label{prop:alibi}
For every $\mu>\ln2$ there is a Transformer with linear biases of slope $\mu$ that recognizes $\Sigma^*a$ under the once-rounded rule.
\end{proposition}
\begin{proof}
Let $\F=\{-2\mu,-\mu,0,1,\infty\}$ with rounding to the nearest element, where values below $-2\mu$ round to $-2\mu$. Let $Q=K=0$, so $S_{n,j}=\rd(-\mu(n-j))$. The position $j=n-1$ has score $-\mu$, and all $j<n-1$ have score $-2\mu$. Since $e^{-\mu}<\frac12$ rounds to $0$, the head returns $v_{n-1}$. With $v_j=\mathbf 1[w_j=a]$, the state at $\eos$ records whether the last symbol is $a$.
\end{proof}
The slopes of the original $8$-head ALiBi are at most $\frac12$ and are not covered. We also do not claim that linear biases subsume the absence of an encoding.

\begin{proposition}[Non-regular languages]\label{prop:nonreg}
Let $\theta\ne0$ be algebraic. Then $\RoPE{r}{\{\theta\}}$ contains a non-regular language, for $\mathsf r\in\{\mathsf{once},\mathsf{seq}\}$.
\end{proposition}
\begin{proof}
We begin with the once-rounded rule. Let $\F=\{0,\pm\frac14,\pm\frac12,\pm\frac34,\pm1,\pm\frac32,\pm3,\pm\frac92,\pm6,\pm\infty\}$ with rounding to the nearest element, and overflow above $B=7$ in absolute value. Then $e^{-3}$ rounds to $0$ and $e^{-3/2}$ rounds to $\frac14$. Use one head with $Q\equiv(6,0)$, with $K=(1,0)$ and $V=1$ at $\bos$, and with $K=V=0$ elsewhere. The score of $\bos$ at position $n$ is $s_n=6\rd(\cos n\theta)\in\F$, and all other scores are $0$.

If $\rd(\cos n\theta)\ge\frac12$, then $s_n\ge3$, all other exponentials round to $0$, and the head returns $1$. Otherwise $s_n\le\frac32$, and the other $n-1$ exponentials are at least $\frac14$ after rounding. For large $n$ the sum overflows and the head returns $0$. So for all but finitely many $N$, the word $a^N$ is accepted iff $\rd(\cos((N+1)\theta))\ge\frac12$. Both outcomes occur infinitely often, because $\theta/2\pi$ is irrational. By \cref{lem:rec} each then occurs in every residue class modulo every $m$. So the set of accepted lengths is not eventually periodic.

For the sequential rule, use the number set and the head of \cref{prop:periodic}, now with frequency $\theta$. The score of $\bos$ at position $n$ is $-10$, $0$ or $10$ if $\rd(\cos n\theta)$ is $1$, $0$ or $-1$, respectively. In the first case the head returns $0$ for $n\ge2$. In the other cases $Z_n=1$, because $\rd(1+1)=1$, and the head returns $1$. So $a^N$ is accepted iff $\rd(\cos((N+1)\theta))\ne1$, for $N\ge1$, and we conclude as before.
\end{proof}

\begin{proposition}[Unconditional hardness]\label{prop:uncond}
Let positions carry arbitrary labels from a finite set, which may enter the states, queries and keys. Under the once-rounded rule, a fixed-precision causal Transformer recognizes only languages in non-uniform $\AC$. In particular it does not solve the Boolean formula value problem.
\end{proposition}
\begin{proof}
By \cref{lem:cap}, each layer is a Boolean combination of threshold counts with the constant threshold $T$, and for each length the labels are constants. \textsc{Parity} is not in $\AC$~\cite{furst1984parity}. It reduces to formula evaluation, since the parity of $N$ bits has a formula of size $O(N^2)$ into which the input bits are substituted.
\end{proof}
This removes the assumption $\TC\ne\NC$ from the corresponding bound of~\cite{chen2025circuit} at fixed precision. The containment in $\AC$ is known for constant-precision families~\cite{svete2026padded}.

\begin{remark}[The rounding of weights matters]\label{rem:sens}
The bound of \cref{thm:collapse} relies on the rounding of each weight $\alpha_{n,j}$. Suppose instead that activations have constant precision, but that $\sum_j\alpha_{n,j}v_j$ is computed exactly from exact weights and rounded only once. Then $(ab)^*$ is recognized even without positional encoding. Let $\delta$ be the number of $a$'s minus the number of $b$'s before position $n$. The average of $\mathbf 1[w_j=a]$ over the $n$ preceding positions, with value $0$ or $1$ at $\bos$, is at least $\frac12$ iff $\delta\ge1$ or $\delta\ge-1$, respectively, and symmetrically for $b$. Four uniform heads whose outputs round to $0$ or $1$, with ties rounded up, thus tell each position whether $\delta=0$, $\delta=1$, or neither, so that it can flag a wrong letter. A second layer averages $\mathbf 1[w_j=a]+\mathbf 1[j\text{ flagged}]$. If $\delta=0$ at $\eos$, this average is $(N/2+E)/(N+1)$, where $E$ is the number of flags, and it is at least $\frac12$ iff $E\ge1$. Exact averages amount to unbounded internal precision. We do not know whether rotations add regular languages in that model.
\end{remark}

%% file: sec/seq.tex
\section{Collapse for Sequential Sums}\label{sec:seq}
We now turn to sums that are rounded after every addition. The goal is the second half of \cref{thm:main}.
\begin{theorem}\label{thm:seq}
Let $\Theta$ be an algebraic schedule. Then $\REG\cap\RoPE{seq}{\Theta}=\NoPE{seq}$, and both are equal to the class of star-free languages.
\end{theorem}
That $\NoPE{seq}$ is the class of star-free languages is due to Nowak et al.~\cite{nowak2026compositional}, who, like us, allow arbitrary maps between finite sets. We include a short proof, since we need that it also applies to rotary schedules.

\subsection{Star-free languages are recognized}
\begin{lemma}\label{lem:sflower}
For every schedule $\Theta$, all star-free languages are in $\RoPE{seq}{\Theta}$.
\end{lemma}
\begin{proof}
By \cref{fact:sf} it suffices to evaluate, at every position, a formula built from letters, Boolean connectives and $\since$. Boolean connectives are position-wise. We evaluate each occurrence of $\since$ by one head over the set $\F=\{-10,-1,0,1,10,100,101,\infty\}$, with rounding to the nearest element and to $\infty$ above $200$.

Let $Q=K=0$. Rotations then have no effect, and all $e_{n,j}$ equal $1$. Since $\rd(1+1)=1$, we get $Z_n=1$ and $\alpha_{n,j}=1$. Let $v_0=100$, and for $j\ge1$ let
\[v_j=\begin{cases}10&\text{if }\psi_2\text{ holds at }j,\\0&\text{if }\psi_1\text{ holds at $j$ and }\psi_2\text{ does not},\\-10&\text{otherwise.}\end{cases}\]
After $\bos$ the accumulator is $o=100$. We have $\rd(110)=\rd(111)=101$ and $\rd(90)=\rd(91)=100$. So a summand $10$ sets $o$ to $101$, a summand $-10$ sets it to $100$, and a summand $0$ leaves it unchanged. The output at $n$ is therefore $101$ iff $\psi_1\since\psi_2$ holds at $n$.
\end{proof}

\subsection{Ordered cascades}
What remains is an upper bound. We first extract the structure of the computation on which it rests.
\begin{definition}[Ordered cascade]\label{def:casc}
An \emph{ordered cascade} over $\Sigma$ and a finite label set $C$ consists of finitely many \emph{accumulators}, arranged in layers. An accumulator $c$ has a finite, totally ordered set $Q_c$ of states and an initial state. Let $Q=\prod_cQ_c$ and let $q_n\in Q$ be the joint state before position $n$. When a symbol $a$ with label $\rho$ is read at position $n$, the state of $c$ changes by a \emph{nondecreasing} map $Q_c\to Q_c$, which is determined by $a$, by $\rho$, and by the components of $q_n$ in lower layers. A word of length $N$ is accepted according to $q_{N+1}$ and the label of position $N+1$.
\end{definition}
\begin{lemma}\label{lem:casc}
Under either evaluation rule, a fixed-precision causal Transformer is an ordered cascade over the label set $\{\Rh_n:n\in\N\}$.
\end{lemma}
\begin{proof}
We use induction on the layers of the Transformer. By induction, the type $\sigma_n=(x_n,\Rh_n)$ of a position at the given layer is a function of its symbol, its label, and accumulators of lower layers. For the once-rounded rule we use the capped counts of \cref{lem:cap}. They are updated by $c\mapsto\min(c+1,T)$ or by the identity.

For the sequential rule we use the following accumulators for each head and each type $\tau$ of the querying position:
\begin{itemize}[itemsep=1pt,topsep=2pt]
\item the running maximum of the scores between $\tau$ and $\sigma_j$;
\item for each $m\in\F$, the sum $z$, computed as if $m$ were the final maximum;
\item for each $m,Z\in\F$ and each output coordinate, the sum $o$, computed as if $m$ and $Z$ were the final maximum and the final denominator.
\end{itemize}
Types whose score exceeds $m$ contribute an arbitrary fixed summand. Each update has the form $x\mapsto\max(x,s)$ or $x\mapsto\rd(x+t)$ with $s,t$ determined by $\sigma_j$. These maps are nondecreasing. The output of the head at $n$ is read off as follows: $\sigma_n$ determines $\tau$, the first accumulator then determines $m$, the second determines $Z$, and the third determines the output.
\end{proof}
The one-pass rule of~\cite{nowak2026compositional}, which accumulates $e_{n,j}v_j$ and $e_{n,j}$ and divides at the end, leads to an ordered cascade in the same way.

\subsection{States are functions of the phase}
Fix an algebraic schedule and an ordered cascade as in \cref{lem:casc}. Recall $H$, $\theta$ and $E$ from \cref{sec:rec}. Fix integers $\ell,\omega\ge1$ and let $m=\omega\ell$. We consider
\[G=H\times\Z/m,\qquad R(h,i)=(h+\theta,i+1),\qquad\psi(h,i)=(h,i+\ell),\]
and write $\lambda$ for the Haar probability measure on $G$. The maps $R$ and $\psi$ commute and preserve $\lambda$, and $\psi^\omega=\mathrm{id}$. By \cref{cl:dense} the orbit of $0$ under $R$ is dense in $G$. Hence $\lambda$ is the only $R$-invariant probability measure~\cite{walters1982ergodic}, and in particular it is ergodic.

Let $\chi(h)$ be the label at phase $h$, so $\Rh_n=\chi(n\theta)$. The discontinuities of $\chi$ on $H$ lie in the closed set of all $h$ with $h_d\in E$ for some $d$ with $\theta_d\ne0$. This set is $\lambda$-null, because each of these coordinates maps $H$ onto $\T$.

Finally, let $a:\Z/m\to\Sigma$ satisfy $a(i+\ell)=a(i)$. For $g=(h,i)$ let $A_g:Q\to Q$ be the update of the cascade for the symbol $a(i)$ and the label $\chi(h)$, and let
\[\Phi:G\times Q\to G\times Q,\qquad\Phi(g,q)=(Rg,A_g(q)).\]
Note that $A_{\psi g}=A_g$.

\begin{lemma}[States are functions of the phase]\label{lem:graph}
Let $\mu$ be an ergodic $\Phi$-invariant probability measure on $G\times Q$. Then $\mu$ projects to $\lambda$, and there is a measurable $\varphi:G\to Q$ such that $q=\varphi(g)$ for $\mu$-almost all $(g,q)$. Moreover, $\varphi\circ\psi=\varphi$ almost everywhere.
\end{lemma}
\begin{proof}
The projection of $\mu$ is $R$-invariant and therefore equal to $\lambda$. For the other statements we treat one accumulator $c$ at a time, by induction on its layer. By induction, the lower accumulators are functions of $g$ that are $\psi$-invariant almost everywhere. So the update of $c$ is a nondecreasing map $f_g:Q_c\to Q_c$ that depends only on $g$, and $f_{\psi g}=f_g$ almost everywhere.

\begin{claim}\label{cl:function}
The state $q^c$ is a function $\varphi_c(g)$ of $g$, $\mu$-almost everywhere.
\end{claim}
\begin{claimproof}
Let $S(g)\subseteq Q_c$ be the support of the conditional distribution of $q^c$ given $g$. Since $\mu$ is invariant and $R$ is invertible, $S(Rg)=f_g(S(g))$ almost everywhere. So $|S|$ does not increase along orbits of $R$, and by ergodicity it is constant almost everywhere. Hence $f_g$ is a bijection from $S(g)$ onto $S(Rg)$. As $f_g$ is nondecreasing, it preserves the rank of an element. The rank of $q^c$ in $S(g)$ is thus a $\Phi$-invariant function, and by ergodicity of $\mu$ it is constant. So $q^c$ is determined by $g$.
\end{claimproof}

\begin{claim}\label{cl:shift}
$\varphi_c\circ\psi=\varphi_c$ almost everywhere.
\end{claim}
\begin{claimproof}
Let $P(g)=\{\varphi_c(\psi^jg):0\le j<\omega\}$. We have $\varphi_c(Rg')=f_{g'}(\varphi_c(g'))$ for almost all $g'$. Applying this to $g'=\psi^jg$ and using $f_{\psi^jg}=f_g$ gives $P(Rg)=f_g(P(g))$. As in the previous proof, $f_g$ is a rank-preserving bijection from $P(g)$ onto $P(Rg)$, and the rank of $\varphi_c(g)$ in $P(g)$ is an $R$-invariant function, hence a constant. But $P(\psi g)=P(g)$. So $\varphi_c(\psi g)$ and $\varphi_c(g)$ are elements of the same rank in the same set.
\end{claimproof}
\noindent This completes the induction.
\end{proof}

\subsection{Proof of the collapse}
\begin{proof}[Proof of \cref{thm:seq}]
A cascade without labels is a finite automaton, so all languages in $\NoPE{seq}$ are regular. In view of \cref{lem:sflower} it remains to show that every $L\in\REG\cap\RoPE{seq}{\Theta}$ is star-free, for every algebraic $\Theta$ including $\{0\}$.

Let $M$ be the syntactic monoid of $L$, and let $\omega\ge1$ be such that $x^\omega$ is idempotent for all $x\in M$. By \cref{fact:sf} we have to show that $M$ is aperiodic. So we fix words $u,s,v$ with $s$ nonempty and show that
\begin{equation}\label{eq:sfgoal}
us^\omega v\in L\iff us^{\omega+1}v\in L.
\end{equation}
Let $\ell=|s|$, $m=\omega\ell$ and $p=|u|+1$. We consider the cascade of \cref{lem:casc} on the infinite word $us^\infty$ and denote its state before position $n$ by $q_n$.

\begin{claim}\label{cl:pair}
There are arbitrarily large $n_1\equiv p$ and $n_2\equiv p+\ell\pmod m$ such that $q_{n_1}=q_{n_2}$ and $\Rh_{n_1+k}=\Rh_{n_2+k}$ for $0\le k\le|v|$.
\end{claim}
\noindent Before proving the claim, we show that it implies \eqref{eq:sfgoal}. The prefixes of $us^\infty$ before $n_1$ and $n_2$ are $us^a$ and $us^b$ with $a\equiv0$ and $b\equiv1\pmod\omega$, and we may take $a,b>\omega$. If we continue both with $v$ and $\eos$, the two computations go through the same states, since they read the same symbols with the same labels. Hence $us^av\in L\iff us^bv\in L$. In $M$ we have $s^a=s^\omega$ and $s^b=s^{\omega+1}$.

\begin{claimproof}[Proof of \cref{cl:pair}]
Let $a(i)$ be the symbol of $us^\infty$ at the positions beyond $u$ that are congruent to $i$ modulo~$m$. For $n\ge p$ let $y_n=(n\theta,\,n\bmod m,\,q_n)\in G\times Q$. Then $y_{n+1}=\Phi(y_n)$. Let $\mu'$ be a weak-$*$ limit of the empirical measures $\frac1t\sum_{p\le n<p+t}\delta_{y_n}$ as $t\to\infty$. Its projection to $G$ is $R$-invariant and hence equal to $\lambda$. The discontinuities of $\Phi$ are therefore $\mu'$-null, and $\mu'$ is $\Phi$-invariant (\cref{lem:empirical}). It is supported in the closed set $\Omega$ of limit points of $(y_n)$. The same is true of almost every component in the ergodic decomposition of $\mu'$. Let $\mu$ be such a component and let $\varphi$ be the function from \cref{lem:graph}.

The set of all $h\in H$ at which $\chi(h),\chi(h+\theta),\dots,\chi(h+|v|\theta)$ are all locally constant is open and has full measure. It is a disjoint union of finitely many open sets on which this block of labels is constant. So there are such an open set $U$ and a state $q^*\in Q$ with
\[\lambda\{(h,p):h\in U,\ \varphi(h,p)=q^*\}>0.\]
Since $\psi$ preserves $\lambda$ and $\varphi\circ\psi=\varphi$, the same holds with $p+\ell$ in place of $p$. So the open sets $U\times\{p\}\times\{q^*\}$ and $U\times\{p+\ell\}\times\{q^*\}$ both have positive $\mu$-measure, and both meet $\Omega$. Therefore $(y_n)$ enters each of them infinitely often.
\end{claimproof}
\end{proof}

\subsection{Consequences}
\begin{corollary}\label{cor:seq}
Let $\Theta$ be algebraic. Then $\RoPE{seq}{\Theta}$ contains $(ab)^*$, $\Sigma^*a$ and $\Sigma^*ab\,\Sigma^*$, but neither $(aa)^*$ nor \textsc{Parity}.
\end{corollary}
\begin{proof}
The first three languages are star-free and the last two are not.
\end{proof}

The advantage of linear biases that we saw in \cref{prop:alibi} is specific to once-rounded sums.
\begin{proposition}\label{prop:alibiseq}
Under the sequential rule, fixed-precision causal Transformers with linear biases of any slopes recognize only star-free languages.
\end{proposition}
\begin{proof}
We show by induction on the layers that the set of positions with a given state is definable in $\mathsf{FO}[<]$. For fixed types of the query and the key, the rounded biased score is a monotone function of $n-j$ with finitely many values. So there is $D$ such that it depends only on $\min(n-j,D)$, for all pairs of types. Fix the type of the query and candidates $m$ and $Z$ for the maximum and the denominator. The sums over $j\le n-D$ are compositions of nondecreasing maps that are determined by the type at $j$ alone. The nondecreasing maps of a finite chain form an aperiodic monoid. So the value of such a sum is definable in $\mathsf{FO}[<]$ from the types (\cref{fact:sf}), and so is the maximum over these $j$. The remaining updates, at most $D-1$ in number, depend on the types at positions $n-D+1,\dots,n-1$, which are definable. Hence the output of the head is definable, and so is the next state.
\end{proof}

\begin{proof}[Proof of \cref{thm:main,cor:main,thm:sep}]
\Cref{thm:main} combines \cref{thm:collapse,thm:seq}. \Cref{cor:main} is contained in \cref{cor:langs,cor:seq}. In \cref{thm:sep}, the inclusions in part (i) follow from \cref{lem:rlower}, and from \cref{thm:seq,lem:sflower}. They are strict by \cref{prop:periodic}, because $(aa)^*$ is not star-free and $\NoPE{once}\subseteq\NoPE{seq}$ by \cref{fact:nope,fact:sf}. Part (ii) follows from \cref{prop:alibi,prop:alibiseq}.
\end{proof}

%% file: sec/log.tex
\section{Logarithmic Precision}\label{sec:log}
\subsection{The model}
We now let the parameters depend on the length of the input. In this section and the next, $\log N$ stands for $\log_2(N+2)$.
\begin{definition}[$\Lsp$-uniform padded families]\label{def:family}
A \emph{family} $(T_N)_{N\ge0}$ of Transformers with precision $b=b(N)$ and padding $P=P(N)$ is subject to the following conditions.
\begin{enumerate}[label=(\alph*),itemsep=1pt,topsep=2pt]
\item On an input $w$ of length $N$, the model $T_N$ reads $\bos\,w$ followed by $P(N)=\poly(N)$ padding symbols. Positions are numbered $0,\dots,M$, where $M=\poly(N)$, and the decision is read at position $M$.
\item Numbers are fixed point, with $b$ integer and $b$ fractional bits.
\item The number of layers, the dimension of the states, and the dimension of queries and keys are constant. Position-wise maps are ReLU networks of constant depth and polynomial width. The number of heads is polynomial; only linear biases will use more than $O(1)$ heads.
\item The functions $P$ and $b$ are logspace constructible. A logspace machine outputs on input $1^N$ all parameters of $T_N$ and all constants that the encoding attaches to positions (rotation entries, an additive table, or biases), with error at most $2^{-b}$.
\item Each sublayer returns the exact value for its given inputs up to an additive error of $2^{-b}\poly(N)$, by a procedure in $\Lsp$-uniform $\TC$.
\item Attention is either strictly causal or unmasked. A head with nothing to attend to returns $0$.
\end{enumerate}
\end{definition}
Condition (d) requires that frequencies and slopes can be computed to the stated accuracy. This holds for algebraic numbers, because roots of fixed polynomials can be approximated in uniform $\TC$~\cite{jerabek2012root}. Condition (e) is satisfied by the once-rounded rule on the $b$-bit grid if $2^b\ge M+2$ and all values have size $\poly(N)$. Indeed, the largest exponential is $1$, so $Z_n\ge1$, and each of the $O(M)$ roundings contributes at most $2^{-b}\poly(N)$.

\begin{remark}\label{rem:grid}
The two evaluation rules can differ even on a grid, because products are rounded and signed partial sums can overflow. They agree exactly if the values are integers of size $\poly(N)$ and no partial sum overflows, and then the rounding of the weights contributes an error of $2^{-b}\poly(N)$. All constructions below use such values and tolerate such errors. They therefore work under both rules.
\end{remark}

\subsection{Decoding and neutralizing}
Two properties of an encoding are all that matters at this precision.
\begin{definition}\label{def:dec}
Fix a mask. An encoding is \emph{decodable} if for every polynomial bound on $M$ there is a constant $c$ such that for all $b\ge c\log N$ there is an $\Lsp$-uniform prelude of constant depth after which every position $n$ stores its symbol and the number $n$, up to an error of $2^{-b}\poly(N)$.

It is \emph{neutralizable} if the following holds once positions store $n$. For all vectors $q^\circ_n,k^\circ_n\in\R^2$ with entries of size $\poly(N)$ that are logspace computable from $n$ and $O(1)$ stored bits, some head has the scores
\[\ip{q^\circ_n}{k^\circ_j}+g_n+O(2^{-b}\poly(N)),\]
where $g_n$ does not depend on $j$.
\end{definition}

We use the following standard fact.
\begin{lemma}[Table lookup]\label{lem:lookup}
Let $c_1,\dots,c_J\in\R^{O(1)}$, with $J=\poly(N)$, have pairwise $\ell_\infty$ distance at least $4\eta$, where $\eta\ge1/\poly(N)$. For all $y_1,\dots,y_J$ there is a ReLU network of constant depth and polynomial size that outputs $y_i$ on every input within $\ell_\infty$ distance $\eta$ of $c_i$.
\end{lemma}
\begin{proof}
Let $\phi_i(x)=\sum_k[\max(x_k-c_{i,k}-\eta,0)+\max(c_{i,k}-x_k-\eta,0)]$. If $\|x-c_i\|_\infty\le\eta$, then $\phi_i(x)=0$. For $i'\ne i$ some coordinate has $|x_k-c_{i',k}|\ge3\eta$, so $\phi_{i'}(x)\ge2\eta$. The network outputs $\sum_iy_i\max(1-\phi_i(x)/2\eta,\,0)$.
\end{proof}

For rotary encodings, decoding rests on the following separation of phases.
\begin{lemma}[Phases are polynomially separated]\label{lem:phase}
Let $\theta$ be a nonzero rational number. Then $|e^{in\theta}-e^{in'\theta}|\ge1/\poly(M)$ for all $0\le n<n'\le M$.
\end{lemma}
\begin{proof}
Let $|\theta|=p/q$ and $k=n'-n$. Let $l\ge0$ be the integer nearest to $k|\theta|/2\pi$, and let $x=\bigl|k|\theta|-2\pi l\bigr|\le\pi$. The distance in question is $2\sin(x/2)\ge2x/\pi$. If $l=0$, then $x\ge1/q$. If $l\ge1$, then
\[x=2l\,\Bigl|\pi-\frac{kp}{2lq}\Bigr|\ge2l\,(2lq)^{-42},\]
because $|\pi-r/s|>s^{-42}$ for all integers $r$ and $s\ge2$~\cite{mahler1953pi}. Since $l=O(M)$, the claim follows.
\end{proof}
Any finite irrationality measure of $\pi$ suffices here. For a much better bound see~\cite{zeilberger2020pi}.

\begin{lemma}[Encodings that qualify]\label{lem:which}
The following encodings are decodable and neutralizable.
\begin{enumerate}[label=(\alph*),itemsep=1pt,topsep=2pt]
\item \emph{Absolute encodings} $p(n)$, with or without a mask, if they are logspace computable with entries of size $\poly(N)$, and if the vectors $e(\sigma)+p(n)$, over all symbols $\sigma$ and positions $n$, are $1/\poly(N)$-separated for some token embedding $e$. This includes sinusoidal encodings that contain the frequency $1$.
\item \emph{Rotary encodings} with a logspace computable schedule: always under the causal mask, and without a mask if some frequency is a nonzero rational. The latter includes every standard schedule, which contains the frequency $1$. No unrotated pair is needed.
\item \emph{No encoding}, under the causal mask.
\item \emph{Linear biases} of any constant, logspace computable slope $\mu>0$, under the causal mask.
\end{enumerate}
\end{lemma}
\begin{proof}
We treat the four cases separately. The symbol $\bos$ is always identified by its embedding.

\emph{(a)} Decoding is \cref{lem:lookup}. For sinusoidal encodings, let the token embedding shift one coordinate of the pair of frequency $1$ by distinct multiples of $4$. Pairs $(\sigma,n)$ with distinct symbols then have distance at least $2$, and pairs with equal symbols are separated by \cref{lem:phase}. Scores are plain inner products, so nothing needs to be neutralized.

\emph{(c)} Let $Q=K=0$, and let the value be $1$ at $\bos$ and $0$ elsewhere. Then position $n\ge1$ receives $1/n$. These numbers are $1/M^2$-separated. Again nothing needs to be neutralized.

\emph{(b)} Under the causal mask, the head from (c) is unaffected by rotations and decodes $n$. Without a mask, use a pair of rational frequency $\theta\ne0$ and set all other pairs to zero. Give $\bos$ the key $(1,0)$ and the value $1$, and all other tokens the key and the value $0$. Two heads with constant queries produce at position $n$ the scores $s=\cos n\theta$ and $s=\sin n\theta$ on $\bos$, up to $O(2^{-b})$, and the score $0$ on the $M$ other tokens. The output is $\alpha=e^s/(e^s+M)$, and its derivative in $s$ is $\alpha(1-\alpha)\ge c/M$. By \cref{lem:phase}, for $n\ne n'$ at least one of the two outputs differs by $1/\poly(M)$. So \cref{lem:lookup} recovers $n$ once $b\ge c\log N$.

To neutralize the rotation, take any pair, of frequency $\theta$. A position-wise map writes the vectors $\tilde q_n=R(-n\theta)q^\circ_n$ and $\tilde k_n=R(-n\theta)k_n^\circ$ to the state, by a lookup on $n$ and $O(1)$ bits. The rotation applied by the model turns them into $q^\circ_n+O(2^{-b}\poly(N))$ and $k^\circ_n+O(2^{-b}\poly(N))$.

\emph{(d)} Use heads $h=1,\dots,H$ with query $1$, with key $\mu h$ and value $1$ at $\bos$, and with key and value $0$ elsewhere. At position $n\ge1$, head $h$ returns
\[\alpha_h(n)=\bigl(1+A_ne^{\mu(n-h)}\bigr)^{-1},\qquad A_n=\sum_{t=1}^{n-1}e^{-\mu t}.\]
Let $F(n)=\sum_{h\le H}\alpha_h(n)$. Since $A_{n+1}\ge A_n$, we have $\alpha_{h+1}(n+1)\le\alpha_h(n)$, and therefore
\[F(n)-F(n+1)\ge\alpha_H(n)-\alpha_1(n+1)\ge\tfrac34-\tfrac12.\]
Here $\alpha_1(n+1)\le\frac12$ because $A_{n+1}e^{\mu n}\ge e^{\mu(n-1)}\ge1$. The bound $\alpha_H(n)\ge\frac34$ holds for $H=M+h_0$ with a constant $h_0=h_0(\mu)$, because $A_n\le1/(e^\mu-1)$. So the numbers $F(n)$ are $\frac14$-separated, and \cref{lem:lookup} recovers $n$. To neutralize the bias, append the coordinate $1$ to $q^\circ_n$ and the coordinate $-\mu j$ to $k^\circ_j$. The score becomes $\ip{q_n^\circ}{k_j^\circ}-\mu j-\mu(n-j)=\ip{q_n^\circ}{k_j^\circ}-\mu n$.
\end{proof}

\subsection{Encoding invariance}
\begin{theorem}\label{thm:log}
Fix a mask.
\begin{enumerate}[label=(\roman*),itemsep=1pt,topsep=2pt]
\item Every language recognized by a family as in \cref{def:family} with $b(N)\le\poly(N)$, with any encoding, is in $\Lsp$-uniform $\TC$.
\item Suppose that the encoding is decodable and neutralizable. For every language in $\Lsp$-uniform $\TC$ there are a polynomial padding $P$ and a constant $c$ such that, for every logspace constructible $b$ with $c\log N\le b(N)\le\poly(N)$, some family with this encoding, padding $P$ and precision $b$ recognizes the language.
\end{enumerate}
\end{theorem}
\begin{proof}[Proof of (i)]
All parameters and all constants attached to positions are output by a logspace machine and can be hard-wired. Each sublayer is in $\Lsp$-uniform $\TC$ by definition, and there are constantly many. This covers the standard implementations, because iterated addition, multiplication, division and the exponential function on numbers with $\poly(N)$ bits are in $\TC$~\cite{hesse2002uniform,chiang2025uniform,chen2025circuit}.
\end{proof}
\begin{proof}[Proof of (ii)]
Let $(C_N)$ be an $\Lsp$-uniform family of threshold circuits of depth $\Delta$ and size $S=\poly(N)$. We may assume that the circuits are levelled and have no parallel wires, that every gate is a threshold gate over literals of its in-wires and has at least one in-wire, and that the output gate is the last gate of level $\Delta$.

\paragraph{Layout.} We assign one position to each of the following objects, in this order: the symbol $\bos$; the $N$ inputs; and then, for each level $i=1,\dots,\Delta$, first $S^2$ slots for the wires into level $i$ and then $S$ slots for the gates of level $i$. The output gate comes last, at position $M$. So every wire comes after its source and before its target. Unused slots are marked as empty. The object at position $n$, the source $\mathrm{src}(n)$ and the target $\mathrm{tgt}(n)$ of a wire, and the threshold of a gate are logspace computable from~$n$.

\paragraph{Pointers.} We first run the decoding prelude. From then on, each position stores $n$ and a value $z_n$ from a finite set: the symbol for inputs, and a bit, initially $0$, for gates. Let $M'=M+1$ and $\rho(a)=(\cos\frac{2\pi a}{M'},\sin\frac{2\pi a}{M'})$. For distinct $a,a'\in\{0,\dots,M\}$ we have $\ip{\rho(a)}{\rho(a')}\le1-8/M'^2$. Let $C=\lceil\frac12M'^2\ln M'\rceil$, so that $8C/M'^2\ge4\ln M'$.

\paragraph{Simulation.} The following two steps are repeated $\Delta$ times. Positions that are not addressed by a step ignore its output, which is possible because each position knows its role.
\begin{enumerate}[itemsep=1pt,topsep=2pt]
\item \emph{Wires read their sources.} A wire at position $n$ has the query $C\rho(\mathrm{src}(n))$. Inputs and gates at positions $j$ have the key $\rho(j)$ and the value $z_j$. All other keys and values are $0$. The source has score $C$, and every other position scores at least $4\ln M'$ less. So the output is $z_{\mathrm{src}(n)}+O(M^{-3})$. A lookup rounds it and applies the literal, which gives a bit $y_n$.
\item \emph{Gates count.} A gate at position $n$ has the query $C\rho(n)$. Wires at positions $j$ have the key $\rho(\mathrm{tgt}(j))$ and the value $y_j$. All other keys and values are $0$. The $f_n$ wires into the gate share the highest score, so the output is $\frac1{f_n}\sum_jy_j+O(M^{-3})$, where $j$ ranges over these wires. The average is a multiple of $1/f_n\ge1/S$. So a lookup on $n$ and the output can apply the threshold exactly and overwrite $z_n$.
\end{enumerate}

\paragraph{Correctness.} Since the encoding is neutralizable, all scores are correct up to $O(2^{-b}\poly(N))$ and up to a shift that cancels in the softmax. For $b\ge c\log N$ this error is at most $M^{-4}$ and changes each output by $O(M^{-3})$. So both lookups are correct once $M$ exceeds a constant, which we ensure by padding. After round $i$ all gates of level at most $i$ hold their correct values. After $\Delta$ rounds, $z_M$ is the output of the circuit. All parameters are logspace computable. By the choice of the layout, both steps attend only to earlier positions, so the simulation also works under the causal mask.
\end{proof}
\begin{proof}[Proof of \cref{thm:loginf}]
Combine \cref{thm:log} with \cref{lem:which}. Rotation entries of algebraic and of periodic schedules satisfy condition (d) of \cref{def:family}.
\end{proof}
Some condition on the encoding is necessary. A Transformer without mask and without encoding is invariant under permutations of its input symbols, and therefore does not even recognize $a^*b^*$.

%% file: sec/threshold.tex
\section{The Precision Threshold}\label{sec:threshold}
We now fix everything except the number format. In this section, families have no padding and read $\bos\,w\,\eos$ with a causal mask. They have constant depth, constant state dimension, and constant dimension of queries and keys, while the width of the position-wise maps and the number of heads may depend on $N$. Attention is evaluated by one of the two rules of \cref{def:rules} over a number set $\F_N$. A family has \emph{constant precision} if $\F_N=\F$ for all $N$, and \emph{logarithmic precision} if $\F_N$ is the fixed-point grid with $c\log N$ bits, together with $\pm\infty$, for some constant $c$.

\begin{theorem}\label{thm:threshold}
Under the once-rounded rule the following hold for $L=(ab)^*$, and under the sequential rule they hold for $L=\Leven$.
\begin{enumerate}[label=(\roman*),itemsep=1pt,topsep=2pt]
\item Let $\Theta$ be an algebraic schedule that does not depend on $N$. No family of constant precision with schedule $\Theta$ recognizes $L$, even if all other parameters of $T_N$ depend arbitrarily on $N$. In contrast, some family of constant precision with a periodic schedule recognizes $L$.
\item There are $\Lsp$-uniform families of logarithmic precision that recognize $L$ with each of the following encodings: standard rotary encodings of any algebraic base, sinusoidal encodings, linear biases of any constant, logspace computable slope, and no encoding.
\end{enumerate}
\end{theorem}
The schedule in (i) must be fixed. If it may vary with $N$, then rational frequencies that approach $\pi$ sufficiently fast produce the same labels as $\pi$ up to position $N+1$.

\subsection{Logarithmic precision suffices}
\begin{proof}[Proof of \cref{thm:threshold}(ii)]
By \cref{rem:grid} the constructions of \cref{sec:log} are valid under both rules. By \cref{lem:which}, each position stores its number after a prelude of constant depth. No padding is needed for this, and here $M=N+1$. A position-wise map sets $y_n=1$ if the symbol $w_n$ violates the condition at position $n$, and $y_n=0$ otherwise. For $(ab)^*$ the condition is that $w_n$ is the $n$-th symbol of $abab\cdots$; for $\Leven$ it is that $n$ is odd or $w_n=a$. By neutralizability, one further head has scores that are independent of $j$ up to $1/\poly(N)$. So $\eos$ receives the average of the $y_j$ up to an error of $O(N^{-2})$. Without the error, this average is $0$ or at least $1/(N+1)$, and a lookup decides. For $(ab)^*$, acceptance also requires that $N$ is even, which is a constant of $T_N$.
\end{proof}

\subsection{Constant precision does not suffice}
States and labels range over fixed finite sets. The update rules of a layer, as described in \cref{lem:cap} and \cref{lem:casc}, are maps between fixed finite sets, whatever the number of heads, since heads with the same updates can be identified. Hence a family of constant precision realizes only finitely many different computations $G_1,\dots,G_g$. We say that $G_i$ \emph{treats two words alike} if both or neither are accepted.

\begin{proof}[Proof of \cref{thm:threshold}(i) for once-rounded sums]
For each $G_i$, consider the computation on the infinite word $W=abab\cdots$. As in \cref{cl:stab}, there is a common $I$ such that all capped counts have reached their limits $\kappa$ at all positions $n\ge I$. Let $n_0$ be the number from \cref{lem:rec} for $K=0$, and fix an even $p\ge\max(I,n_0)$. For $k>p/2$ we compare the words
\[w=(ab)^k\in(ab)^*\qquad\text{and}\qquad w'=(ab)^{p/2}(ba)^{k-p/2}\notin(ab)^*.\]
They have the same length $N$. So they are read by the same model $T_N$, and with the same labels.

\begin{claim}\label{cl:same}
In the computation on $w'$, the capped counts before every position $n>p$ are equal to $\kappa$.
\end{claim}
\begin{claimproof}
This holds for $n=p+1$. Suppose that it holds for some $n$ with $p<n\le N$. By \cref{lem:rec} with $m=2$ there are infinitely many positions $n'\ge I$ with $W_{n'}=w'_n$ and $\Rh_{n'}=\Rh_n$. By \cref{lem:cap} and induction on the layer, position $n$ of $w'$ has in each layer the same type as all these positions of $W$. So this type occurs infinitely often in $W$, and its capped count is already $T$. Adding position $n$ does not change it.
\end{claimproof}
The capped counts before $\eos$ are therefore equal to $\kappa$ in both computations. The symbols and labels at $\eos$ agree as well. So $T_N$ treats $w$ and $w'$ alike and errs on one of them.

The positive statement about periodic schedules is due to~\cite{jerad2026rope}.
\end{proof}

\begin{proof}[Proof of \cref{thm:threshold}(i) for sequential sums]
For the positive statement, let the schedule contain $\pi$. The head of \cref{prop:periodic} supplies the parity of each position. The head for $\since$ from \cref{lem:sflower}, with $\psi_1$ true and over the same number set, detects a violation of the condition.

For the negative statement, fix one of the finitely many ordered cascades that the family realizes. For $p\ge1$ and $n>p$, let $q^{(p)}_n$ be its state before position $n$ on the word $a^{p-1}ba^\infty$. The word $a^{p-1}ba^{N-p}$ is in $\Leven$ iff $p$ is odd.
\begin{claim}\label{cl:merge}
There are an odd $p$, an even $p'$ and an $n_0$ with $q^{(p)}_{n_0}=q^{(p')}_{n_0}$.
\end{claim}
\noindent We first show that the claim suffices. Two equal states remain equal. So for all $N\ge n_0$ the cascade treats $a^{p-1}ba^{N-p}$ and $a^{p'-1}ba^{N-p'}$ alike. If $N$ is larger than the values of $n_0$ for all cascades that the family realizes, then $T_N$ errs on a word of length $N$.

\begin{claimproof}[Proof of \cref{cl:merge}]
Suppose the claim is false. Let $q_n$ be the state before position $n$ on $a^\infty$. Let $V_1(n)$ and $V_0(n)$ be the sets of all states $q^{(p)}_n$ with $p<n$ odd and even, respectively. By assumption $V_1(n)\cap V_0(n)=\emptyset$ for all $n$.

\emph{The dynamical system.} We use the notation of \cref{lem:graph} with $\ell=1$, $\omega=2$ and the constant letter $a$. So $G=H\times\Z/2$ and $\psi(h,i)=(h,i+1)$. Let $B_g:Q\to Q$ be the update for the letter $b$ at $g$. The sequence $(n\theta,\,n\bmod2,\,q_n,\,V_1(n),\,V_0(n))$ evolves by a map $\widehat\Phi$ on $G\times Q\times2^Q\times2^Q$. This map changes $q$ by $A_g$, maps both sets by $A_g$, and adds the state $B_g(q)$ to the first set if $i$ is odd and to the second set if $i$ is even. As in the proof of \cref{cl:pair}, there is an ergodic $\widehat\Phi$-invariant probability measure $\eta$ that is supported in the set of limit points of this sequence. Hence
\begin{equation}\label{eq:disj}
V_1\cap V_0=\emptyset\qquad\eta\text{-almost everywhere}.
\end{equation}
The projection of $\eta$ to $G\times Q$ is $\Phi$-invariant and ergodic. By \cref{lem:graph}, $q=\varphi(g)$ almost everywhere.

\emph{All computations settle on finitely many graphs.} Let $\varphi_1,\varphi_2,\dots$ be the functions that \cref{lem:graph} assigns to the distinct ergodic $\Phi$-invariant measures. If two of them agree on a set of positive measure, then this set is forward invariant up to null sets, hence of full measure. So distinct ones differ almost everywhere, and there are at most $|Q|$ of them. Let $\Gamma$ be the union of their graphs. We show that for almost every $g$ and every $x\in Q$, the $\Phi$-orbit of $(g,x)$ enters $\Gamma$.

Let $S$ be the set of all $(g,x)$ whose forward orbit never meets $\Gamma$, and let $S_g=\{x:(g,x)\in S\}$. The set $\{g:S_g\ne\emptyset\}$ is forward invariant under $R$, so its measure is $0$ or $1$. Suppose that it is $1$. Let $\sigma_0$ be the measure with marginal $\lambda$ that is uniform on each fibre $S_g$. The averages $\frac1t\sum_{j<t}\Phi^j_*\sigma_0$ have marginal $\lambda$ and are carried by $S$. They are therefore given by densities $w_x(g)\in[0,1]$, for $x\in Q$, that vanish where $(g,x)\notin S$. A weak-$*$ limit of these densities in $L^\infty(\lambda)$ defines a $\Phi$-invariant probability measure carried by $S$. But by \cref{lem:graph}, almost every ergodic component of a $\Phi$-invariant measure is carried by $\Gamma$. This is a contradiction.

An orbit that has entered the graph of $\varphi_k$ stays on it, almost surely.

\emph{Conclusion.} For almost every $g$, the orbit that starts at $Rg$ in the state $B_g(\varphi(g))$ enters the graph of some $\varphi_k$. Choose $k$ such that the set $D$ of those $g$ for which it enters the graph of $\varphi_k$ has positive measure. The maps $A$, $B$, $\varphi$ and $\varphi_1,\varphi_2,\dots$ are all $\psi$-invariant almost everywhere, and so is $D$. Since $\psi$ exchanges the sets $\{i=0\}$ and $\{i=1\}$, both $D\cap\{i=1\}$ and $D\cap\{i=0\}$ have positive measure. By ergodicity, the forward orbit of $\eta$-almost every point visits both. After a visit to $D\cap\{i=1\}$, the set $V_1$ contains $\varphi_k(g)$ at all sufficiently late times. After a visit to $D\cap\{i=0\}$, the same holds for $V_0$. This contradicts \eqref{eq:disj}.
\end{claimproof}
\end{proof}
\begin{proof}[Proof of \cref{thm:thrinf}]
This is the content of \cref{thm:threshold}.
\end{proof}

%% file: sec/app_prelim.tex
\section{Additional Preliminaries}\label{sec:app-prelim}
This appendix collects standard background for readers from different communities. It contains no new results.

\subsection{Circuit classes and uniformity}
A family $(C_N)$ of Boolean circuits, one for each input length, recognizes a language. The classes used in this paper consist of the languages recognized by circuit families of polynomial size with the following restrictions.
\begin{itemize}[itemsep=1pt,topsep=2pt]
\item $\AC$: constant depth, with $\neg$ gates and with $\wedge$ and $\vee$ gates of unbounded fan-in.
\item $\TC$: constant depth, with $\neg$ gates and with threshold gates of unbounded fan-in, which test whether at least $t$ of their inputs are $1$.
\item $\NC$: depth $O(\log N)$, with gates of fan-in $2$.
\end{itemize}
We have $\AC\subsetneq\TC\subseteq\NC$. The first inclusion is strict because of \textsc{Parity}~\cite{furst1984parity}, and whether the second is strict is open. The Boolean formula value problem is complete for $\NC$~\cite{buss1987boolean}. A family is \emph{$\Lsp$-uniform} if a Turing machine that uses $O(\log N)$ space outputs $C_N$ on input $1^N$. Without a uniformity condition even undecidable sets of input lengths would be recognizable. Iterated addition, iterated multiplication and division of $\poly(N)$-bit integers are in uniform $\TC$~\cite{hesse2002uniform}. Together with truncated power series, this yields the exponential and trigonometric functions to $\poly(N)$ bits, as used in~\cite{chiang2025uniform,chen2025circuit}.

\subsection{Closed subgroups of the torus}
A \emph{character} of a compact abelian group $H$ is a continuous homomorphism from $H$ to the unit circle in $\mathbb C$. The characters form a discrete group, the dual of $H$. We use two facts of Pontryagin duality. Every character of a closed subgroup $H\subseteq\T^h$ is the restriction of a character $x\mapsto e^{i\ip ax}$ of $\T^h$, with $a\in\Z^h$. The group $H$ is connected iff its dual has no element of finite order other than the identity.

A closed subgroup of $\T^h$ is a compact Lie group, so it has finitely many connected components, and its identity component $H_0$ is open. If $H$ is the closure of $\{n\theta:n\in\Z\}$, then the finite group $H/H_0$ is generated by the image of $\theta$ and is therefore cyclic. If $q$ is its order, then the component of $H$ that contains $n\theta$ determines $n$ modulo $q$, and is determined by it. This is the exact sense in which \emph{the components of $H$ are what the rotation knows about position modulo integers}.

\subsection{Invariant measures}
Let $X$ be a compact metric space and $\Phi:X\to X$ a Borel map. A Borel probability measure $\mu$ is \emph{$\Phi$-invariant} if $\mu(\Phi^{-1}A)=\mu(A)$ for all Borel sets $A$, and \emph{ergodic} if in addition $\mu(A)\in\{0,1\}$ whenever $\Phi^{-1}A=A$ up to null sets. Every invariant measure is an average of ergodic ones, its ergodic components. The map is \emph{uniquely ergodic} if it has exactly one invariant probability measure, which is then ergodic. For the rotation $x\mapsto x+g$ of a compact abelian group, unique ergodicity holds iff the multiples of $g$ are dense, and the invariant measure is Haar measure~\cite{walters1982ergodic}.

In \cref{sec:seq,sec:threshold} we pass from a single orbit of a discontinuous map to an invariant measure. The following lemma makes this step explicit.
\begin{lemma}[Empirical measures]\label{lem:empirical}
Let $y_{n+1}=\Phi(y_n)$ for $n\ge0$, and let $\mu$ be a weak-$*$ limit of the measures $\mu_t=\frac1t\sum_{n<t}\delta_{y_n}$ along some sequence of $t\to\infty$. If the set of discontinuities of $\Phi$ is contained in a closed $\mu$-null set, then $\mu$ is $\Phi$-invariant. In any case $\mu$ is supported in the closed set $\Omega$ of limit points of $(y_n)$.
\end{lemma}
\begin{proof}
Let $f:X\to\R$ be continuous. Then $f\circ\Phi$ is bounded and continuous outside a closed $\mu$-null set, so $\int f\circ\Phi\,d\mu_t\to\int f\circ\Phi\,d\mu$ along the sequence. On the other hand, $\bigl|\int f\circ\Phi\,d\mu_t-\int f\,d\mu_t\bigr|\le\frac2t\sup|f|$, because the two sums differ only in their first and last terms. Hence $\int f\circ\Phi\,d\mu=\int f\,d\mu$. For the second statement, let $x\notin\Omega$. Some open neighbourhood $U$ of $x$ contains $y_n$ for only finitely many $n$, so $\mu(U)\le\liminf\mu_t(U)=0$.
\end{proof}

\subsection{Arithmetic of \texorpdfstring{$\pi$}{pi}}
We use two facts about $\pi$ of different strength. The \emph{transcendence} of $\pi$ (Lindemann, 1882) says that no nonzero polynomial with rational coefficients vanishes at $\pi$. It is used in \cref{cl:conn}, where only the qualitative statement matters. The \emph{irrationality measure} of $\pi$ is a quantitative statement: $|\pi-r/s|>s^{-42}$ for all integers $r$ and $s\ge2$~\cite{mahler1953pi}. It is used in \cref{lem:phase}, where we need to know how many bits separate two phases. In the first case the frequencies may be arbitrary algebraic numbers. In the second case we only use the frequency $1$, or another rational number, which every standard schedule contains.

%% file: sec/app_clarify.tex
\section{Clarifications on the Model}\label{sec:app-clar}
Results on the expressive power of Transformers are sensitive to modelling choices. We list the choices made in \cref{sec:prelim}, explain what depends on them, and point out variants to which our proofs do or do not extend.

\paragraph{Which operation is rounded.} The label $\Rh_n$ is the rounding of the \emph{exact} rotation by $n\theta$, as in~\cite{jerad2026rope}. The exact position $n$ is not an element of $\F$, and no fixed-precision model could store it at all lengths. The definition abstracts from how the angle is computed. If an implementation computes a different function of $n$, for example by reducing $n\theta$ modulo a rational approximation of $2\pi$, then its behaviour is governed by that function. For a periodic function, the results on periodic schedules are the appropriate guide.

\paragraph{Queries and keys are rotated separately.} Common implementations rotate $q_n$ and $k_j$ and then take their inner product. The proofs use this, because it makes the score a function of the types of the two positions. If instead the relative rotation $R((n-j)\theta)$ were rounded as a whole, then labels would belong to pairs of positions, and \cref{lem:cap,lem:casc} would not apply. For once-rounded sums the collapse in fact fails for this variant, at least for the general rounding maps of \cref{def:F}. Let $\theta=1$, let
\[\F=\{-1,0,\cos1,\sin1,1,9,20,21,\infty\},\]
and let $\rd$ round down, except that it is $-1$ below $-1$ and $\infty$ above some bound. Use the key $(1,0)$ and the query $(9,20)$ at every position, so that the score is computed from $9\cos(n-j)+20\sin(n-j)$ with rounded cosine and sine. For $n-j=1$ this is $9\cos1+20\sin1\approx21.7$, which rounds to $21$. Every other offset has $\cos(n-j)<\cos1$ or $\sin(n-j)<\sin1$. In the first case the rounded cosine is at most $0$, and the sum is at most $20\sin1<17$. In the second case the rounded sine is at most $\cos1$ and the rounded cosine is at most $\sin1$, and the sum is at most $9\sin1+20\cos1<19$. Both round to at most $9$. The head therefore attends to the previous position only, and $\Sigma^*a$ is recognized. For sequential sums we do not know whether the collapse holds.

\paragraph{Strict and non-strict masks.} Position $n$ attends to positions $j<n$. If it also attends to itself, then the new state is still a function of its own type and of the capped counts over $j<n$, or of its own type and the accumulators before position $n$. So all upper bounds hold for non-strict masks as well. We make no claim about the matching lower bounds. In the model of~\cite{li2025fixed}, which has no symbol $\bos$, non-strict masks are strictly weaker.

\paragraph{Where the decision is read.} We read the decision at $\eos$. If it is read at the last input symbol instead, then the model also knows that symbol. For sequential sums this makes no difference to the class of star-free languages. For once-rounded sums the class becomes slightly larger: a recognized regular language is then a union of languages $L_\sigma\sigma$ over $\sigma\in\Sigma$, up to the empty word, where each $L_\sigma$ has an $\mathcal R$-trivial syntactic monoid. To see this, let the last symbol $\sigma$ play the role of $\eos$. This class contains $\Sigma^*a$, but it still contains neither $(ab)^*$ nor $(aa)^*$. The training experiments of \cref{sec:exp} use this convention.

\paragraph{Position-wise maps.} We allow arbitrary functions between finite sets in place of feed-forward layers, normalization and residual connections. This makes the upper bounds stronger. For the lower bounds it is a genuine assumption, which is also made in~\cite{nowak2026compositional}. Every such function is computed by a sufficiently wide feed-forward network whose intermediate results are exact.

\paragraph{The number set.} A language is recognized at fixed precision if \emph{some} finite $\F$ suffices. The upper bounds hold for each $\F$ separately. The lower bounds use number sets that are chosen for the purpose and that are not floating-point formats. See \cref{op:format}.

\paragraph{How the two rules differ.} Consider the number set $\F=\{-10,-1,0,1,10,100,101,\infty\}$ of \cref{lem:sflower} and uniform attention. Suppose that three positions carry the values $100$, $10$ and $-10$ in this order. Under the once-rounded rule, $Z_n=\rd(3)=1$, and the output is $\rd(100+10-10)=100$. Under the sequential rule the accumulator takes the values $100$, $101$ and $100$. If the last two positions are exchanged, the values are $100$, $100$ and $101$. The once-rounded sum does not see the order, while the sequential sum records which of the two values came last.

\paragraph{Modified frequencies.} Several methods for extending the context length change the frequencies of a trained model. Position interpolation divides them by a rational number, and other methods change the base. As long as the modification is algebraic and does not depend on the length of the input, \cref{thm:main} applies to the resulting schedule. Methods that rescale the frequencies as a function of the input length are not covered.

\paragraph{The first position.} We place $\bos$ at position $0$. If positions are numbered from another integer $n_1$, then $\bos$ is rotated by a fixed label, and the constructions work with queries that are rotated accordingly. The upper bounds do not depend on the numbering.

\paragraph{Notation.} For convenience, \cref{tab:notation} lists the symbols that are used in more than one section.
\begin{table}[h]\centering\small
\begin{tabular}{@{}ll@{}}\toprule
Symbol & Meaning\\\midrule
$\F$, $\rd$ & number set and rounding map (\cref{def:F})\\
$\Theta$, $\Rh_n$ & schedule and label of position $n$ (\cref{def:schedule})\\
$\RoPE{r}{\Theta}$, $\NoPE{r}$ & language classes for the rule $\mathsf r$ (\cref{def:classes})\\
$\sigma_n$, $c_n(\sigma)$, $T$ & type, capped count, and threshold (\cref{lem:cap})\\
$H$, $\theta$, $E$ & orbit closure, vector of frequencies, breakpoints of rounding (\cref{sec:rec})\\
$G$, $R$, $\psi$, $\lambda$ & extended phase space, rotation, shift, Haar measure (\cref{sec:seq})\\
$\Phi$, $\varphi$ & one step of the computation; state as a function of the phase (\cref{lem:graph})\\
$N$, $M$, $b$ & input length, last position, bits of precision (\cref{def:family})\\\bottomrule
\end{tabular}
\caption{Notation.}\label{tab:notation}
\end{table}

%% file: sec/app_examples.tex
\section{Examples}\label{sec:app-ex}
\subsection{Small languages, side by side}
\Cref{tab:langs} classifies the languages that appear in this paper. The first two columns give algebraic properties. The remaining columns say whether the language is recognized at fixed precision, by \cref{thm:main} with an algebraic schedule and by \cref{prop:periodic,thm:sep} with a schedule that contains $\pi$.
\begin{table}[h]\centering\small
\begin{tabular}{@{}lccccc@{}}\toprule
& $\mathcal R$-trivial & star-free & \multicolumn{2}{c}{algebraic schedule} & $\pi\in\Theta$\\\cmidrule(lr){4-5}
Language & & & once & sequential & sequential\\\midrule
$a\Sigma^*$, $\Sigma^*a\Sigma^*$, $a^*b^*$ & yes & yes & yes & yes & yes\\
$\Sigma^*a$ $(|\Sigma|\ge2)$ & no & yes & no & yes & yes\\
$(ab)^*$ & no & yes & no & yes & yes\\
$\Sigma^*ab\,\Sigma^*$ $(|\Sigma|=2)$ & yes & yes & yes & yes & yes\\
$\Sigma^*ab\,\Sigma^*$ $(|\Sigma|\ge3)$ & no & yes & no & yes & yes\\
$(aa)^*$, $\Leven$ & no & no & no & no & yes\\\bottomrule
\end{tabular}
\caption{Which languages are recognized at fixed precision.}\label{tab:langs}
\end{table}

The language $\Sigma^*ab\,\Sigma^*$ shows that the alphabet matters. Over $\{a,b\}$, a word contains the factor $ab$ iff some $b$ occurs after some $a$, which can be checked by asking what has occurred so far. Over $\{a,b,c\}$ this is no longer the same, because a letter $c$ may come in between.

For the last column, $\Leven$ is recognized as in the proof of \cref{thm:threshold}: one head computes the parity of each position, and one evaluation of $\since$ detects an even position with the letter $b$.

\subsection{A sequential sum that remembers the last letter}
The proof of \cref{lem:sflower} rests on an accumulator that acts as a memory cell. We trace it for the language $\Sigma^*a$ over $\{a,b\}$, that is, for the formula $\mathit{false}\since a$. Here $v_0=100$ at $\bos$, and $v_j$ is $10$ for $a$ and $-10$ for $b$. On the word $aabba$ the accumulator takes the values
\[100\xrightarrow{\;a\;}101\xrightarrow{\;a\;}101\xrightarrow{\;b\;}100\xrightarrow{\;b\;}100\xrightarrow{\;a\;}101 .\]
The four additions that occur are $100+10\mapsto101$, $101+10\mapsto101$, $101-10\mapsto100$ and $100-10\mapsto100$. Rounding absorbs the size of the summand and keeps its sign. If the sum were rounded only once, then the output would depend on the \emph{number} of letters $a$ and $b$ and not on which came last.

\subsection{Bounded lengths}\label{sec:app-bounded}
Jerad et al.~\cite{jerad2026rope} show that a head with an irrational rotation can attend to the position $n-k$, for a fixed offset $k$, at all positions up to a bound that depends on the precision. With such heads a model recognizes $\Sigma^*a$ and $(ab)^*$ up to that bound, under either rule. This does not contradict \cref{thm:main}. For every length bound there is a number set $\F$ that works up to this bound, whereas the theorem fixes $\F$ and lets the length grow. The order of quantifiers is what separates the two statements. The mechanism fails eventually because the phases $n\theta$ return arbitrarily close to $k\theta$ for infinitely many $n$, by \cref{cl:dense}, and a fixed $\F$ cannot tell these positions apart.

%% file: sec/app_exact.tex
\section{The Exact Criterion and Arbitrary Schedules}\label{sec:app-exact}
In this appendix we prove \cref{thm:exact,thm:all}. We write
\[H=\overline{\{n(\theta_1,\dots,\theta_h):n\in\Z\}}\subseteq\T^h,\qquad\Theta=\{\theta_1,\dots,\theta_h\}.\]
\begin{exactrestated}
For every finite nonempty set $\Theta\subset\R$ the following are equivalent.
\begin{enumerate}[label=(\roman*),itemsep=1pt,topsep=2pt]
\item Every integer combination of elements of $\Theta$ that lies in $2\pi\Q$ lies in $2\pi\Z$.
\item $H$ is connected.
\item $\REG\cap\RoPE{once}{\Theta}=\NoPE{once}$.
\item $\REG\cap\RoPE{seq}{\Theta}=\NoPE{seq}$.
\end{enumerate}
\end{exactrestated}
For a single frequency, (i) says that $\theta/2\pi$ is irrational or an integer. For several frequencies it is not enough that each of them has this property.
\begin{corollary}\label{cor:two}
Let $\Theta=\{1,1+\pi\}$. Both frequencies are irrational multiples of $2\pi$, and $\REG\cap\RoPE{r}{\{\theta\}}=\NoPE{r}$ for each $\theta\in\Theta$ and both rules. But $(aa)^*\in\RoPE{r}{\Theta}$.
\end{corollary}
\begin{proof}
The numbers $1/2\pi$ and $(1+\pi)/2\pi=1/2\pi+1/2$ are irrational, so \cref{thm:exact} applies to each frequency separately. The difference of the two frequencies is $\pi\in2\pi\Q\setminus2\pi\Z$. The point $(n,n+n\pi)\in\T^2$ lies on the diagonal if $n$ is even, and on its translate by $(0,\pi)$ if $n$ is odd. So $H$ has two components, and $(aa)^*$ is recognized by \cref{prop:disc}.
\end{proof}
\begin{corollary}
For every $h\ge1$, the four statements of \cref{thm:exact} hold for $\Theta=\{\theta_1,\dots,\theta_h\}$ for Lebesgue-almost all $(\theta_1,\dots,\theta_h)\in\R^h$.
\end{corollary}
\begin{proof}
Condition (i) fails only on the union of the hyperplanes $\{\theta:\ip a\theta=2\pi\rho\}$ over all nonzero $a\in\Z^h$ and all $\rho\in\Q\setminus\Z$. This is a countable union of null sets.
\end{proof}

\subsection{Disconnected orbits count}
\begin{proposition}\label{prop:disc}
Suppose that $H$ is not connected, and let $q\ge2$ be the number of its components. Then $(a^q)^*\in\RoPE{r}{\Theta}$ for both rules $\mathsf r$.
\end{proposition}
The idea is that a head that compares a position with $\bos$ measures one bit of its phase, and that finitely many such bits determine the component. Fix an integer $C\ge5$ and let $N_0=C^2$. We use the number set
\[\F=\bigl(\tfrac1{N_0}\Z\cap[-4C,4C]\bigr)\cup\{\infty\},\]
with rounding to the nearest element, to $-4C$ below $-4C$, and to $\infty$ above $5C$. Let $\tau=\ln(2N_0)$, so that $\rd(e^{-x})=0$ for $x>\tau$. For $\theta\in\Theta$ and $\phi\in\R$ we consider the head of frequency $\theta$ with the constant query $\rd(C\cos\phi,C\sin\phi)$, with key $(1,0)$ and value $1$ at $\bos$, and with key and value $0$ elsewhere.
\begin{claim}\label{cl:bit}
Under either rule, this head returns the following output at a position $n\ge2$: it is $1$ if $\cos(n\theta+\phi)\ge(\tau+2)/C$, and $0$ if $\cos(n\theta+\phi)\le-(\tau+2)/C$. At $n=1$ it is always $1$.
\end{claim}
\begin{claimproof}
The score $s$ of $\bos$ is computed from $C\cos(n\theta+\phi)$ by rounding the query, the label, the rotated query, and the score, each with an error of at most $\frac1{2N_0}$ per entry. The total error is at most $(C+4)/N_0\le1$. All other scores are $0$.

In the first case $s\ge\tau+1$, so the exponentials of all other positions round to $0$. Under both rules $Z_n=1$ and the output is $1$. In the second case $s\le-\tau-1$. Then the exponential of $\bos$ rounds to $0$, the weight of $\bos$ is $0$, and all other values are $0$. At $n=1$ the only earlier position is $\bos$, and its weight is $1$.
\end{claimproof}
\begin{claim}\label{cl:phase}
For every $\delta>0$ there are $C$ and a finite set of angles $\phi$ such that the following holds. If the heads of \cref{cl:bit}, for all these angles, return the same outputs at two positions $n,n'\ge2$, then $n\theta$ and $n'\theta$ have distance at most $\delta$ in $\T$. Moreover, not all of these outputs are $1$ at any position $n\ge2$.
\end{claim}
\begin{claimproof}
Let $\phi$ range over the multiples of $2\pi/K$ for an even $K\ge4$, and let $\gamma=\arcsin((\tau+2)/C)$, which is defined for all sufficiently large $C$. This number tends to $0$ as $C\to\infty$, because $\tau=\ln(2C^2)$. Let $x$ and $y$ be two phases at distance $\rho$. The angles $\phi$ with $\cos(x+\phi)\ge\sin\gamma$ form an arc of length $\pi-2\gamma$ with midpoint $-x$. The angles with $\cos(y+\phi)\le-\sin\gamma$ form an arc of the same length with midpoint $\pi-y$. The midpoints have distance $\pi-\rho$, so the arcs overlap in an arc of length at least $\rho-2\gamma$. If $\rho>2\gamma+2\pi/K$, this arc contains one of the chosen angles, and by \cref{cl:bit} the outputs differ. So $\delta=2\gamma+2\pi/K$ has the first property, and it can be made arbitrarily small. For the second property, choose $C$ and $K$ such that $\pi-2\gamma\ge2\pi/K$. Then some chosen angle satisfies $\cos(n\theta+\phi)\le-\sin\gamma$.
\end{claimproof}
\begin{proof}[Proof of \cref{prop:disc}]
The components of $H$ are compact and pairwise disjoint. So there is $\delta>0$ such that points in distinct components differ by more than $\delta$ in at least one coordinate. Use the heads of \cref{cl:phase} for this $\delta$, for all $\theta\in\Theta$, over a common number set. If they return the same outputs at $n,n'\ge2$, then $n(\theta_1,\dots,\theta_h)$ and $n'(\theta_1,\dots,\theta_h)$ lie in the same component of $H$. Hence $n\equiv n'\pmod q$, as explained in \cref{sec:app-prelim}. So $n$ modulo $q$ is a function of the outputs for $n\ge2$. The position $n=1$ is recognized by the fact that all outputs are $1$. The state at $\eos$, which is at position $n=N+1$, can therefore record whether $q$ divides $N$.
\end{proof}

\subsection{Proof of the criterion}
\begin{proof}[Proof of \cref{thm:exact}]
\emph{(i)$\Leftrightarrow$(ii).} The group $H$ is connected iff no character of $H$ has a finite order $q\ge2$. The characters of $H$ are the restrictions of $x\mapsto e^{i\ip ax}$ with $a\in\Z^h$. Since the multiples of $(\theta_1,\dots,\theta_h)$ are dense in $H$, such a restriction is trivial iff $\ip a\theta\in2\pi\Z$, and its order is finite iff $\ip a\theta\in2\pi\Q$.

\emph{(ii)$\Rightarrow$(iii),(iv).} The inclusions $\NoPE{once}\subseteq\RoPE{once}{\Theta}$ and $\NoPE{seq}\subseteq\RoPE{seq}{\Theta}$ hold for every schedule by \cref{lem:rlower}, and by \cref{thm:seq} for $\{0\}$ together with \cref{lem:sflower}. The proofs of the other inclusions use that $\Theta$ is algebraic in two places only: in \cref{cl:conn}, which we now assume, and in the statement that $\theta_d/2\pi$ is irrational whenever $\theta_d\ne0$. By (i), applied to a single frequency, $\theta_d/2\pi$ is irrational whenever $\theta_d\notin2\pi\Z$. If $\theta_d\in2\pi\Z$, then the $d$-th coordinate vanishes on $H$ and the corresponding part of the label is constant. So \cref{lem:rec} and the arguments of \cref{sec:once,sec:seq} remain valid if the condition $\theta_d\ne0$ is replaced by $\theta_d\notin2\pi\Z$ throughout.

\emph{(iii)$\Rightarrow$(ii) and (iv)$\Rightarrow$(ii).} Suppose that $H$ is not connected. By \cref{prop:disc}, $(a^q)^*\in\RoPE{r}{\Theta}$ for some $q\ge2$. The syntactic monoid of $(a^q)^*$ is the cyclic group of order $q$, which is not aperiodic. So $(a^q)^*$ is not star-free and belongs neither to $\NoPE{seq}$ nor to $\NoPE{once}$.
\end{proof}

\subsection{The class for an arbitrary schedule}\label{sec:app-all}
\Cref{thm:exact} says when a schedule adds regular languages. The same methods show which languages it adds. The answer depends on $\Theta$ only through the number $q$ of components of $H$. This number can be read off from the frequencies: $q$ is the least positive integer such that every integer combination of elements of $\Theta$ that lies in $2\pi\Q$ lies in $\frac{2\pi}q\Z$. Indeed, the characters of $H$ of finite order are those that are trivial on the identity component $H_0$, so they form the dual of $H/H_0$, which has order $q$. By the proof of (i)$\Leftrightarrow$(ii), the values $\ip a\theta/2\pi$ modulo $\Z$ identify this dual with a subgroup of $\Q/\Z$ of order $q$, and the only such subgroup is $\frac1q\Z/\Z$.

\begin{allrestated}
Let $\Theta$ be any schedule and let $q$ be the number of components of $H$. Let $L\subseteq\Sigma^*$ be a regular language with syntactic morphism $\eta:\Sigma^*\to M$.
\begin{enumerate}[label=(\roman*),itemsep=1pt,topsep=2pt]
\item $L\in\RoPE{once}{\Theta}$ iff the monoid $\eta((\Sigma^q)^*)$ is $\mathcal R$-trivial. Equivalently, $L$ is defined, at the position after the last symbol, by a formula built from letters, the predicates $n\equiv r\pmod q$, Boolean connectives and $\mathsf P$.
\item $L\in\RoPE{seq}{\Theta}$ iff the monoid $\eta((\Sigma^q)^*)$ is aperiodic. Equivalently, $L$ is defined in the same way with $\since$ in place of $\mathsf P$.
\end{enumerate}
\end{allrestated}

\begin{corollary}\label{cor:all}
Let $\Theta$ be any schedule and let $q$ be as above.
\begin{enumerate}[label=(\alph*),itemsep=1pt,topsep=2pt]
\item For both rules, $k\ge1$ and $\Sigma=\{a\}$, we have $(a^k)^*\in\RoPE{r}{\Theta}$ iff $k$ divides $q$.
\item No schedule of real frequencies suffices to recognize \textsc{Parity}, under either rule.
\item $(ab)^*\in\RoPE{once}{\Theta}$ iff $q$ is even.
\item If sums are rounded once and $|\Sigma|\ge2$, then no schedule of real frequencies suffices to recognize $\Sigma^*a$.
\end{enumerate}
\end{corollary}
\begin{proof}
We evaluate $\eta((\Sigma^q)^*)$. In (a) it is the subgroup of $\Z/k$ generated by $q$, and a group is $\mathcal R$-trivial or aperiodic only if it is trivial. In (b) it contains the image of $ba^{q-1}$, which generates the group $\Z/2$. In (c), for odd $q$, let $x=a(ba)^{(q-1)/2}$ and $y=b(ab)^{(q-1)/2}$. Then $(xy)^\omega\in(ab)^*$ and $(xy)^\omega x\notin(ab)^*$. If $q$ is even, then every nonempty word of length divisible by $q$ has the image of $ab$, of $ba$, or of $aa$. These are commuting idempotents, so the monoid is $\mathcal R$-trivial. In (d) let $x=a^q$ and $y=b^q$. Then $(xy)^\omega x$ ends in $a$ and $(xy)^\omega$ ends in $b$.
\end{proof}
Part (d) should be compared with \cref{prop:alibi}: linear biases can do something that no rotation can do. By (a), Resonance RoPE~\cite{wang2024resonance}, whose wavelengths are integers $\lambda_1,\dots,\lambda_h$, recognizes $(a^k)^*$ iff $k$ divides the least common multiple of the $\lambda_d$.

The proof of \cref{thm:all} goes around a circle. A formula is evaluated by a Transformer (\cref{lem:allcon}). A recognized regular language satisfies the algebraic condition (\cref{lem:allup}). The algebraic condition yields a formula (\cref{lem:allalg}).

\begin{lemma}[Construction]\label{lem:allcon}
Languages that are defined by formulas as in \cref{thm:all} are in $\RoPE{once}{\Theta}$ or in $\RoPE{seq}{\Theta}$, respectively.
\end{lemma}
\begin{proof}
We have to compute $n$ modulo $q$ at every position $n\ge1$ and to evaluate the temporal operator, over a common number set. If $q=1$, there is nothing to compute for the first task. Otherwise, by the proof of \cref{prop:disc}, $n$ modulo $q$ is a function of the outputs of the heads of \cref{cl:phase}, for a suitable constant $C$ that may be chosen as large as we wish.

\emph{Once-rounded sums.} We use the number set $\F$ of \cref{prop:disc}, and evaluate $\mathsf P\psi$ by the $16$ heads of \cref{lem:rlower} with other constants. Let $t=\lceil\tau\rceil+2$ and replace the query $(32u,8u')$ by $(6tu,2tu')$. Since $t=O(\log C)$, the products of $6t$ and $2t$ with labels are in $\F$ and the scores have error at most $1$ if $C$ is large. If $\psi$ holds at some $j$ with $1\le j<n$, then for some $u$ the score of $j$ is at least $6t/\sqrt2-1$. The score of $\bos$ is at most $2t+1$, which is smaller by more than $\tau$. If $\mathsf P\psi$ fails, then for some $u'$ the score of $\bos$ is at least $2t/\sqrt2-1>\tau$, and all other scores are $0$. So \eqref{eq:sixteen} holds as before.

\emph{Sequential sums.} Let $C$ be a multiple of $10$, let $N_0=C^2$ and $X=100C$. We use
\begin{equation}\label{eq:Fmix}
\F=\bigl(\tfrac1{N_0}\Z\cap[-1,1]\bigr)\cup\bigl(10\Z\cap[-4C,4C]\bigr)\cup\{X,X+1,\infty\},
\end{equation}
with rounding to the nearest element, to $-4C$ below $-4C$, and to $\infty$ above $2X$. Labels and exponentials have error at most $\frac1{2N_0}$. The rounded query $\rd(C\cos\phi,C\sin\phi)$ has error at most $5$ per entry, which contributes at most $5\sqrt2$ after the rotation. Rounding the rotated query adds at most $5$. The key at $\bos$ is exactly $(1,0)$, and the errors of the labels contribute $O(1/C)$. So the total error of a score is at most $19$ if $C$ is large. So \cref{cl:bit} holds with $(\tau+20)/C$ in place of $(\tau+2)/C$. Here $Z_n=1$ in both cases, because $\rd(1+1)=1$. As $(\tau+20)/C\to0$, \cref{cl:phase} follows as before. The operator $\since$ is evaluated by the head of \cref{lem:sflower} with $X$ and $X+1$ in the roles of $100$ and $101$. Indeed, $\rd(X+10)=\rd(X+11)=X+1$ and $\rd(X-10)=\rd(X-9)=X$.
\end{proof}

\begin{lemma}[Upper bound]\label{lem:allup}
Let $L$ be regular. If $L\in\RoPE{once}{\Theta}$, then $\eta((\Sigma^q)^*)$ is $\mathcal R$-trivial. If $L\in\RoPE{seq}{\Theta}$, then $\eta((\Sigma^q)^*)$ is aperiodic.
\end{lemma}
\begin{proof}
Let $H_0$ be the identity component of $H$. Recall that $n\theta\in H_0$ iff $q\mid n$. As $H_0$ is open, the multiples of $q\theta$ are dense in $H_0$. If $q\mid m$, then the closure of $\{mk\theta:k\in\Z\}$ is a closed subgroup of finite index in the connected group $H_0$ and is therefore equal to $H_0$. As in \cref{cl:dense} we obtain, for all $r$ and $n_1$,
\begin{equation}\label{eq:densecomp}
\overline{\{n'\theta:n'\ge n_1,\ n'\equiv r\!\!\pmod m\}}=r\theta+H_0\qquad\text{if }q\mid m.
\end{equation}
If $\theta_d/2\pi$ is rational, then the $d$-th coordinate takes only finitely many values on $H$, and the corresponding part of the label is locally constant on $H$. If $\theta_d/2\pi$ is irrational, then the $d$-th coordinate maps $H$ onto $\T$. So the label is locally constant on $H$ outside a closed null set, which $n\theta$ avoids for all but finitely many $n$. The proof of \cref{lem:rec} now gives its conclusion for all $m\in q\Z$ and all $r\equiv n\pmod q$.

\emph{Once-rounded sums.} We follow the proof of \cref{thm:collapse} for words $s$ and $t$ whose lengths are divisible by $q$. The number $\omega\ell$ is divisible by $q$, and in \cref{cl:align} the number $p_1+1\equiv|u|+|s|+1$ is congruent to $r=|u|+1$ modulo $q$. So the restricted form of \cref{lem:rec} suffices, and \eqref{eq:goal} follows.

\emph{Sequential sums.} We follow the proof of \cref{thm:seq} for a word $s$ whose length $\ell$ is divisible by $q$. We replace $G$ by the closure of $\{(n\theta,n\bmod m):n\in\Z\}$ in $H\times\Z/m$, where $m=\omega\ell$. The rotation $R$ by $(\theta,1)$ is uniquely ergodic on $G$. By \eqref{eq:densecomp} for $r=\ell$, the closure of $\{n\theta:n\equiv\ell\pmod m\}$ is $H_0$ and contains $0$. So $(0,\ell)\in G$, and $\psi$ is a translation of $G$. Now $\lambda$ is the Haar measure of $G$. It projects to the Haar measures of $H$ and of $\Z/m$, so the discontinuities of the labels are still $\lambda$-null, and the fibre over each residue has measure $1/m$. The proof of \cref{lem:graph} uses only that $\psi$ preserves $\lambda$, commutes with $R$, has finite order, and leaves the updates $A_g$ invariant. The proof of \cref{cl:pair} applies without further change and yields \eqref{eq:sfgoal}.
\end{proof}

\begin{lemma}[From algebra to formulas]\label{lem:allalg}
If $\eta((\Sigma^q)^*)$ is $\mathcal R$-trivial or aperiodic, then $L$ is defined by a formula as in part (i) or (ii) of \cref{thm:all}, respectively.
\end{lemma}
\begin{proof}
For a word $w$ of length $N$ let $w\otimes q=(w_1,1)(w_2,2)\cdots(w_N,N)$ over the alphabet $\Sigma\times\Z/q$, where the second entries are read modulo $q$. It suffices to find languages $K_c$ over this alphabet, for $c\in\Z/q$, whose syntactic monoids are $\mathcal R$-trivial or aperiodic, respectively, such that $w\in L$ iff $w\otimes q\in K_{|w|}$. Indeed, \cref{fact:nope,fact:sf} then provide formulas $\varphi_c$ for the $K_c$. We replace each letter $(a,i)$ in them by $a\wedge(n\equiv i)$. As formulas are evaluated at position $|w|+1$, the language $L$ is defined by the disjunction over $c$ of $(n\equiv c+1)\wedge\varphi_c$. Let $\mathcal A$ be the minimal automaton of $L$ with initial state $p_0$, and let $\mathcal A_q$ be the graph on pairs $(p,i)$ of a state and a residue with an edge from $(p,i-1)$ to $(pa,i)$ for every $a\in\Sigma$. We label this edge by $(a,i)$.

\emph{Aperiodic case.} Turn $\mathcal A_q$ into a complete automaton by sending all missing transitions to a sink. Let $K_c$ be the language accepted from $(p_0,0)$ with the final states $(p,c)$, $p$ final in $\mathcal A$. Consider a word $x$ over $\Sigma\times\Z/q$. If its second entries are not consecutive, or if its length is not divisible by $q$, then $x$ or $x^2$ sends every state to the sink. Otherwise $x$ fixes the residue at which it can be read and acts on the first component as an element $e$ of $\eta((\Sigma^q)^*)$, for which $e^\omega=e^{\omega+1}$. So the transition monoid is aperiodic.

\emph{$\mathcal R$-trivial case.} We claim that a strongly connected component of $\mathcal A_q$ contains at most one pair $(p,i)$ for each residue $i$. If it contains $(p,i)$ and $(p',i)$, then there are words $s,t$ of lengths divisible by $q$ with $ps=p'$ and $p't=p$. Hence $p=p(st)^\omega=p(st)^\omega s=p'$. Now let $\mathcal B$ be the automaton whose states are the strongly connected components. In state $S$ and on input $(a,i)$, it moves to the component of $(pa,i)$ if $S$ contains a pair $(p,i-1)$, and it stays in $S$ otherwise. This is well defined by the claim. While $\mathcal B$ reads $w\otimes q$ from the component of $(p_0,0)$, its state always contains the current pair. Let $K_c$ be the language that $\mathcal B$ accepts with those final states that contain a pair $(p,c)$ with $p$ final. Every move of $\mathcal B$ that changes the state leads to a lower component. So $\mathcal B$, and with it the minimal automaton of $K_c$, has no cycles other than self-loops. By \cref{fact:rtriv} the syntactic monoid of $K_c$ is $\mathcal R$-trivial.
\end{proof}
\begin{proof}[Proof of \cref{thm:all}]
Combine \cref{lem:allcon,lem:allup,lem:allalg}.
\end{proof}

%% file: sec/experiments.tex
\section{Experiments}\label{sec:exp}
None of our proofs depend on this appendix. The first three subsections check statements and constructions numerically, without training. The last two report on small trained models.

\subsection{Random models at fixed precision} We drew 60 random two-layer causal softmax Transformers with width 6 and evaluated them under the once-rounded rule. Activations were rounded to multiples of $\frac14$ in $[-8,8]$, exponentials to multiples of $2^{-4}$, and the denominator overflowed at $16$, so that counts saturate at $256$. The same 60 weight draws were used for every schedule. \Cref{fig:num} (left) reports the fraction of networks whose $\eos$ state distinguishes $(ab)^k$ from $(ab)^{\lfloor k/2\rfloor}(ba)^{\lceil k/2\rceil}$. For the standard schedules it falls to $0$ by length $1024$, as \cref{thm:threshold}(i) predicts. For the period-$2$ schedule it levels off at $0.167$.

\subsection{Precision needed to decode positions} 
\begin{figure}[t]\centering\includegraphics[width=\linewidth]{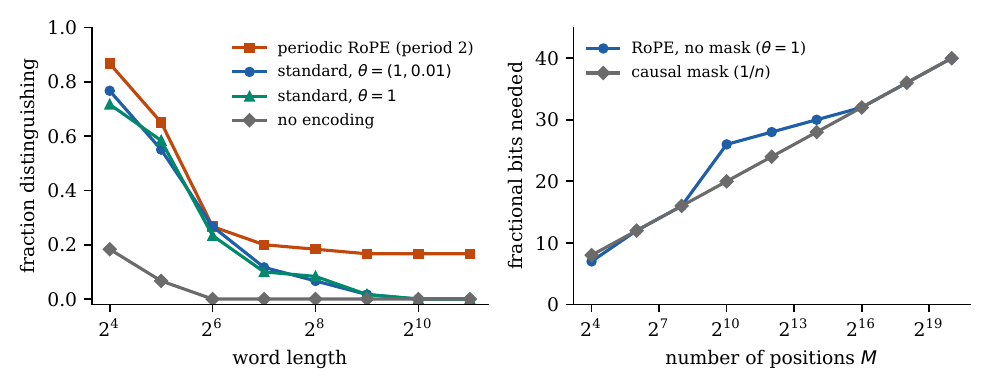}
\caption{Left: fraction of 60 random fixed-precision Transformers that distinguish $(ab)^k$ from a word with one defect. Right: fractional bits needed to make all decoded positions distinct.}\label{fig:num}\end{figure}

\Cref{fig:num} (right) shows the number of fractional bits at which the outputs of the decoding heads of \cref{lem:which}, computed in double precision and then rounded, become pairwise distinct. For $M$ up to $2^{20}$, 40 bits suffice for unmasked RoPE with $\theta=1$ and for the causal head, about $2\log_2M$. The jump at $M=2^{10}$ reflects $355/113\approx\pi$: positions that differ by $710$ have almost equal phases, at distance $6\times10^{-5}$.

\subsection{The circuit simulation, end to end} We implemented the construction of \cref{thm:log} with RoPE at $\theta=1$ on all query and key pairs, with counter-rotation and no other positional input, for a depth-two threshold circuit computing \textsc{Parity}. For $N=3,4,6,8$ (20 to 90 tokens) it was correct on all $2^N$ inputs, with and without a causal mask, at every tested precision from $12$, $14$, $16$ and $18$ fractional bits upward, respectively.

\subsection{Training: setup} The theorems bound what a model can do at all lengths. They do not say what training finds. We trained two-layer strictly causal Transformers (width 32, 4 heads) on words of length at most 40 and tested them up to length 1024. We compared no encoding, standard RoPE (base $10^4$, all pairs rotated), ALiBi (slopes $4,1,\frac14,\frac1{16}$), and periodic RoPE (half of the pairs with period 2, the others unrotated). Each was trained in three arithmetics: \texttt{float32}, and a small number set with 3 mantissa bits and largest finite value 240, evaluated either by the once-rounded rule or by the sequential rule. The last two use the same number set for attention weights, scores, rotations and states, so only the summation rule differs; trainable parameters stay in \texttt{float32}. In this set a sum of ones overflows beyond 240 when rounded once, and stops at 16 when accumulated from left to right, so the saturation effects behind the theorems occur within the test range. In \texttt{float32} they do not. Gradients are those of the unrounded computation (straight-through). The label at each position is membership of the prefix that ends there. We ran 3000 steps with 5 seeds per configuration. Settings and metrics were fixed after a pilot on a separate seed. After seeing these results we replicated the most informative configurations, no encoding and standard RoPE on $(ab)^*$ under both low-precision rules, with 15 new seeds and otherwise unchanged settings. The success criterion was again no error up to length 1024.

We report balanced accuracy at each even length. For $(aa)^*$, the negative example is $a^{N+1}$, so chance is $0.5$. For $(ab)^*$, the negatives have one flipped letter or one phase shift. Phase-shifted words end in $a$, so the last letters alone already give about $0.75$, and only values clearly above that indicate recognition.

\begin{figure}[t]\centering\includegraphics[width=\linewidth]{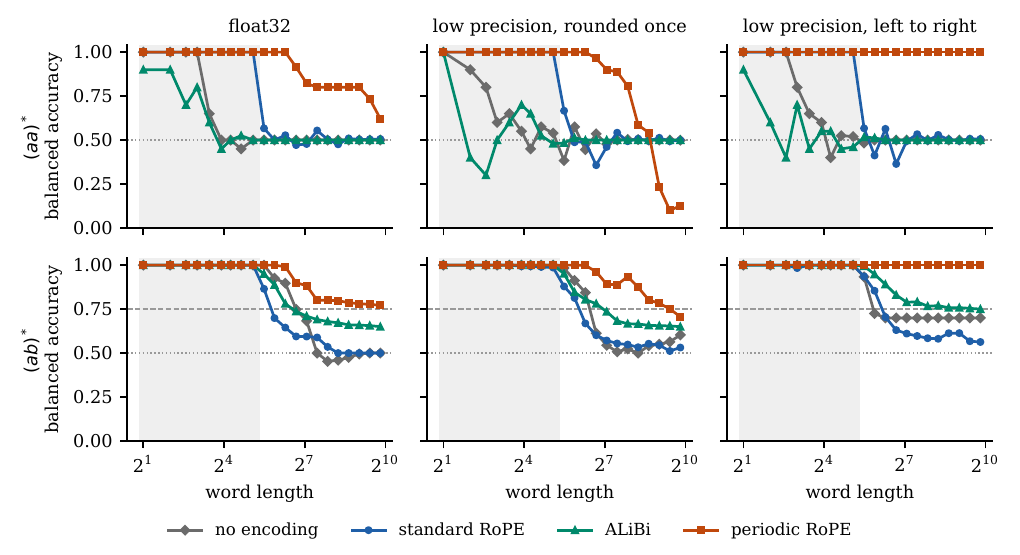}
\caption{Length generalization, mean over the first 5 seeds. Training lengths are shaded. Dotted: chance. Dashed: reachable on $(ab)^*$ from the last letters alone.}\label{fig:train}\end{figure}

\begin{table}[t]\centering\small
\begin{tabular}{@{}lccc@{\hskip 2em}ccc@{}}\toprule
& \multicolumn{3}{c}{$(aa)^*$} & \multicolumn{3}{c}{$(ab)^*$}\\
& \texttt{float32} & once & left to right & \texttt{float32} & once & left to right\\\midrule
No encoding & 0 (0.50) & 0 (0.50) & 0 (0.50) & 0 (0.50) & 0 (0.58) & 2 (0.70)\\
Standard RoPE & 0 (0.51) & 0 (0.50) & 0 (0.50) & 0 (0.50) & 0 (0.53) & 0 (0.57)\\
ALiBi & 0 (0.50) & 0 (0.50) & 0 (0.50) & 0 (0.65) & 0 (0.65) & 0 (0.75)\\
Periodic RoPE & 1 (0.69) & 0 (0.12) & 5 (1.00) & 0 (0.78) & 0 (0.73) & 5 (1.00)\\\bottomrule
\end{tabular}
\caption{Number of seeds (out of the first 5) without any error up to length 1024 and, in parentheses, mean balanced accuracy at lengths 514--1024.}\label{tab:train}
\end{table}

\subsection{Training: results} \Cref{fig:train,tab:train} agree with the impossibility results.
\begin{itemize}[leftmargin=*,itemsep=1pt,topsep=2pt]
\item \emph{$(aa)^*$ is out of reach for standard RoPE under either rule.} It fits the training lengths almost perfectly (accuracy at least $0.97$ for every seed) and is at chance beyond them in all three arithmetics. Models without encoding or with ALiBi do not even fit the training lengths.
\item \emph{Without an encoding, $(ab)^*$ depends on the summation rule.} Under left-to-right summation, 2 of the first 5 models make no error up to length 1024, and so do 6 of the 15 replication models. With once-rounded sums none of the 5 and none of the 15 do (Fisher's exact test on the replication alone: $p=0.017$). Over all 20 seeds this is $8/20$ (95\% Wilson interval $0.22$ to $0.61$) against $0/20$. When the 8 successful models are evaluated with once-rounded sums, all of them fail, with first errors at lengths between 48 and 82 and accuracy at most $0.75$ at lengths 514--1024. No model without encoding or with standard RoPE that was trained with once-rounded sums exceeds that level there. This is the separation between \cref{cor:langs} and \cref{cor:seq}.
\item \emph{Periodic RoPE learns both languages}, without any error for all 5 seeds under left-to-right summation. With once-rounded sums it also leaves the training range but fails later, with first errors at lengths between 78 and 316. The same weights that were trained on $(aa)^*$ with once-rounded sums make no error when evaluated from left to right. So the solutions found by training rely on sums that overflow, although for a suitable number set solutions without this defect exist (\cref{prop:periodic} and~\cite{jerad2026rope}).
\end{itemize}
The experiments also show that expressible languages need not be learned. Standard RoPE never generalized on $(ab)^*$ under left-to-right summation, in 20 seeds, although by \cref{thm:seq} suitable parameters exist for some number set, and ALiBi stayed at the level of the last-letter heuristic. All experiments use one small architecture, and apart from the replicated configurations the counts in \cref{tab:train} rest on 5 seeds and are indicative only.

%% file: sec/app_related.tex
\section{Additional Related Work}\label{sec:app-related}
We complement \cref{sec:related} with work that is less directly connected to our results.

\paragraph{Formal languages and logic.} Strobl et al.~\cite{strobl2024survey} survey the formal languages recognized by Transformers under various assumptions, and Yang et al.~\cite{yang2025cookbook} collect the constructions on which lower bounds of this kind are based. Hahn~\cite{hahn2020theoretical} gave early limitations of self-attention on periodic and hierarchical languages. Bhattamishra, Ahuja and Goyal~\cite{bhattamishra2020ability} observed empirically that Transformers handle only some of the regular languages well, and Yao et al.~\cite{yao2021bounded} showed that bounded nesting is within their reach. Chiang and Cholak~\cite{chiang2022overcoming} constructed a Transformer that recognizes parity exactly. This does not contradict \cref{cor:main}, because their model is not restricted to a finite number set.

For hard attention, Hao, Angluin and Frank~\cite{hao2022formal} proved an upper bound of $\AC$ for unique hard attention, Yang, Chiang and Angluin~\cite{yang2024masked} characterized masked models by the star-free languages, and Barcel\'o et al.~\cite{barcelo2024logical} studied encoders with positional information through logics with unary numerical predicates. Bergstr\"a{\ss}er et al.~\cite{bergstrasser2024power} treat inputs that are sequences of numbers. Yang et al.~\cite{yang2024simulating} determine when soft attention can simulate hard attention.

For soft attention, Chiang, Cholak and Pillay~\cite{chiang2023tighter} relate encoders to first-order logic with counting, and Merrill and Sabharwal~\cite{merrill2023logic} express log-precision models in first-order logic with majority quantifiers. The programming language RASP of Weiss, Goldberg and Yahav~\cite{weiss2021thinking} led to C-RASP, which Yang and Chiang~\cite{yang2024counting} show to be equivalent to a temporal counting logic. Yang, Cadilhac and Chiang~\cite{yang2025knee} establish a depth hierarchy for it. Li and Cotterell~\cite{li2026local} characterize local attention. Dooley et al.~\cite{dooley2026vc} bound the VC dimension of Transformers over the real numbers. Beyond recognition, Strobl et al.~\cite{strobl2025transducers} study Transformers as transducers, and the distributions that Transformer language models can express are studied in~\cite{svete2024ngram,yang2025probability}. Liu et al.~\cite{liu2023shortcuts} study how shallow models simulate automata, and Del\'etang et al.~\cite{deletang2023chomsky} compare architectures empirically along the Chomsky hierarchy.

\paragraph{Circuit complexity of neural architectures.} Merrill, Sabharwal and Smith~\cite{merrill2022saturated} placed saturated Transformers in $\TC$. The approach of~\cite{merrill2023parallelism,chiang2025uniform,chen2025circuit} has since been applied to other architectures. Containment in $\TC$ at constant depth has been shown, for instance, for state-space models~\cite{merrill2024illusion} and Mamba~\cite{chen2025mamba} and for flow-based autoregressive models~\cite{cao2026flowar}. These bounds are robust to the details of the architecture. Our results complement them at the other end of the scale: at fixed precision, details such as the arithmetic of the frequencies and the order of summation do change the class.

\paragraph{Depth, loops and chain of thought.} All our models have constant depth and make a single pass over the input. Merrill and Sabharwal~\cite{merrill2025depth} show that logarithmic depth suffices for all regular languages, and Jerad et al.~\cite{jerad2026contextfree} treat context-free languages by means of loops and padding. Sanford et al.~\cite{sanford2024parallel} relate the number of layers to the number of rounds in massively parallel computation. With a chain of thought, a linear number of steps suffices for all regular languages~\cite{merrill2024cot}, softmax models are Turing-complete~\cite{jiang2025turing}, and algorithms for the word RAM can be simulated with small overhead~\cite{li2026wordram}. Pfau, Merrill and Bowman~\cite{pfau2024dot} show that even meaningless filler tokens help on some tasks. This is the role that padding plays in \cref{thm:loginf}. Loops also give power to simpler networks: Liang et al.~\cite{liang2025looped} prove that a looped ReLU network with $23$ layers can operate as a programmable computer.

\paragraph{Recurrent models and stacks.} The view of a network of bounded precision as an automaton goes back to work on recurrent models. Merrill~\cite{merrill2019sequential} defined language acceptance for such networks, and Merrill et al.~\cite{merrill2020hierarchy} arranged recurrent architectures in a hierarchy. Related work studies counter machines as a model of recurrent networks~\cite{merrill2020counter} and the extraction of automata from trained networks~\cite{merrill2022extracting}. Linear recurrences and their combination with attention are analysed in~\cite{merrill2026lrnn,merrill2026olmohybrid}. Petty, Merrill and Sabharwal~\cite{petty2026statebench} order state-tracking problems by the levels $\mathcal R$-trivial, aperiodic, soluble and general. The first two levels are the classes that appear in \cref{thm:main} for the two evaluation rules. To go beyond regular languages, DuSell and Chiang equip recurrent networks~\cite{dusell2020stack,dusell2022hierarchical,dusell2023surprising} and attention~\cite{dusell2024stackattention} with nondeterministic stacks.

\paragraph{Length generalization.} Our theorems concern models that are correct at all lengths. Whether training on short inputs finds such a model is a separate question. Zhou et al.~\cite{zhou2024algorithms} conjecture that Transformers generalize to longer inputs on tasks with a short RASP program, and Huang et al.~\cite{huang2025formal} develop a formal framework for learnable absolute encodings. Yang et al.~\cite{yang2026lengthbounds} prove that no computable length-generalization bound exists for C-RASP, and give an exponential bound for a fragment that is equivalent to Transformers of fixed precision. Improved bounds for compressed inputs are given in~\cite{zetzsche2026compression}. Zhu and Chiang~\cite{zhu2026volume} measure the volume of the set of exact solutions, which is zero for parity in their setting. Hahn and Rofin~\cite{hahn2024sensitive} explain the difficulty of parity by the sensitivity of the function. Huang et al.~\cite{huang2026decompiling} extract RASP programs from trained models.

\paragraph{Absolute and relative encodings.} The original Transformer~\cite{vaswani2017attention} adds sinusoidal encodings to its input. Dufter, Schmitt and Sch\"utze~\cite{dufter2022position} survey the many alternatives. Absolute encodings have been generalized to complex-valued functions of the position~\cite{wang2020complex} and to solutions of a differential equation~\cite{liu2020floater}, separated from the content of the tokens~\cite{ke2021tupe}, and shifted at random during training~\cite{kiyono2021shape}. What trained models make of them is examined in~\cite{wang2020what,sinha2022curious}. Relative encodings were introduced by Shaw, Uszkoreit and Vaswani~\cite{shaw2018relative} and developed further in~\cite{huang2019music,dai2019transformerxl,huang2020improve,he2021deberta}. T5~\cite{raffel2020t5} uses a learned bias for each range of distances. Linear biases~\cite{press2022alibi} are analysed in~\cite{chi2023dissecting} and generalized to kernels in KERPLE~\cite{chi2022kerple}, and FIRE~\cite{li2024fire} can represent the biases of all three methods by a learned function. He et al.~\cite{he2024bipe} combine an absolute encoding within segments with a relative one between them. Among these encodings, our theorems cover sinusoidal encodings and linear biases (\cref{thm:sep,thm:loginf}).

\paragraph{Encodings that depend on the input.} In all encodings that we study, the label of a position depends only on its index. Some recent proposals let it depend on the input. Contextual position encoding~\cite{golovneva2024cope} counts only selected tokens, and PaTH~\cite{yang2025path} replaces rotations by products of Householder-like transformations determined by the tokens. For arithmetic, digits of equal significance are given related positions~\cite{mcleish2024arithmetic,cho2024coupling}. Randomized encodings~\cite{ruoss2023randomized} draw the positions at random. Our upper bounds do not apply to such encodings, since two words of the same length may then carry different labels.

\paragraph{Rotary embeddings in practice.} Barbero et al.~\cite{barbero2025round} analyse how trained models use rotary embeddings and find heads that attend to fixed offsets. Hong et al.~\cite{hong2024token} relate individual frequencies to the modelling of long distances. Men et al.~\cite{men2024base} relate the base to the usable context length, and Du et al.~\cite{du2026rope} show that rotary embeddings distinguish positions poorly in long contexts. Heo et al.~\cite{heo2024vision} apply rotary embeddings to images. These works address questions of practical context lengths, whereas we consider all inputs and all lengths.

Many methods modify the rotation in order to extend the context. Sun et al.~\cite{sun2023xpos} add an exponential decay to it. Others rescale positions or frequencies, either uniformly~\cite{chen2023extending}, separately for each frequency~\cite{peng2024yarn,ding2024longrope}, or continuously~\cite{chen2024clex}, and Hua et al.~\cite{hua2025fope} replace single frequencies by Fourier series. A schedule that is rescaled by algebraic factors remains algebraic, and \cref{thm:main} continues to apply to it. Resonance RoPE~\cite{wang2024resonance} behaves differently. It rounds the wavelengths $2\pi/\theta_d$ to integers, which makes the schedule periodic. If some rounded wavelength is at least~$2$, then condition~(i) of \cref{thm:exact} fails, and under exact rotations such models recognize regular languages that no model without positional encoding recognizes. In our setting, a modification that is meant to help with interpolation thus also changes the expressive power.

\paragraph{Transformers without positional encoding.} That causal models work without any positional encoding was observed by Haviv et al.~\cite{haviv2022transformer}, who suggest that the causal mask reveals the number of predecessors. Chi et al.~\cite{chi2023latent} find positional information in the variance of the attention output. Kazemnejad et al.~\cite{kazemnejad2023impact} and Wang et al.~\cite{wang2024nope} study length generalization in this setting, and Gelberg et al.~\cite{gelberg2025drope} remove the encoding from a model after training. \Cref{thm:main} adds a statement about expressive power: for regular languages at fixed precision, nothing is lost if a rotary encoding with algebraic frequencies is left out.

\paragraph{Theory of positional encodings.} Yun et al.~\cite{yun2020universal} show that Transformers with positional encodings approximate all continuous functions between sequences on a compact domain. Luo et al.~\cite{luo2022powerful} show that this fails for most relative encodings, because the softmax normalizes the attention weights. Li~\cite{li2025theoretical} compares encodings with respect to approximation, generalization and extrapolation, and Sanford, Hsu and Telgarsky~\cite{sanford2023representational} study the dependence of attention layers on width and embedding dimension. These results concern real-valued functions, mostly at a fixed input length. The setting closest to ours is that of Jerad et al.~\cite{jerad2026rope}, which we discuss in \cref{sec:related}.

\paragraph{Precision and running time.} Chakrabarti, Pitassi and Alman~\cite{chakrabarti2026precision} prove sharp trade-offs between precision and expressive power for one attention layer by means of communication complexity. The fine-grained complexity of attention was studied by Alman and Song~\cite{alman2023fast}, who show, under the strong exponential time hypothesis, that the magnitude of the entries governs whether it can be approximated in subquadratic time. Chen et al.~\cite{chen2025hsr} exploit sparsity and find the large entries of the attention matrix with a data structure for half-space reporting. For the pruning of weights with error compensation, the running time of SparseGPT is analysed in~\cite{li2024sparsegpt}, and the arithmetic complexity of the exact procedure in~\cite{li2026exactpruning}.

\paragraph{Provable guarantees beyond expressive power.} Our theorems say what a model can represent. A complementary line of theoretical work gives statistical guarantees for how models are used or trained. Examples are certificates for in-context learning with adaptively chosen examples~\cite{li2026price}, PAC-Bayes certificates for adaptive test-time scaling that hold at all stopping times~\cite{li2026anytime}, and guarantees for both privacy and accuracy in regression with the neural tangent kernel~\cite{gu2025dpntk}. For generative models there are approximation and estimation bounds for high-order flow matching~\cite{gong2025highorder}, and bounds on the smoothness of diffusion processes that start from a mixture of Gaussians~\cite{liang2025smoothness}.

\paragraph{Training.} \Cref{sec:app-disc} points out that expressible languages may be hard to learn. Training itself influences the effective class: Merrill et al.~\cite{merrill2021norm} show that growing parameter norms drive attention towards saturation. We are not aware of results that determine which of the languages studied here are found by gradient descent.

%% file: sec/app_discussion.tex
\section{Further Discussion}\label{sec:app-disc}
\subsection{What rotations do add}
By \cref{prop:nonreg} rotations add languages outside $\REG$. All of them have the following form. For a schedule $\Theta$ and a number set $\F$, let $C=\{\Rh_n:n\in\N\}$ be the finite set of labels, and for $w\in\Sigma^*$ let
\[w\otimes\Rh=(w_1,\Rh_1)(w_2,\Rh_2)\cdots(w_N,\Rh_N)\in(\Sigma\times C)^*.\]
\begin{proposition}[Structure of the recognized languages]\label{prop:structure}
Let $\Theta$ be any schedule and let $L\in\RoPE{seq}{\Theta}$. Then there are a number set $\F$ and star-free languages $K_c\subseteq(\Sigma\times C)^*$, for $c\in C$, such that for every word $w$ of length $N$,
\[w\in L\iff w\otimes\Rh\in K_c\quad\text{for }c=\Rh_{N+1}.\]
If $L\in\RoPE{once}{\Theta}$, then the $K_c$ can be chosen with $\mathcal R$-trivial syntactic monoids.
\end{proposition}
\begin{proof}
Let $K_c$ be the set of all words over $\Sigma\times C$ that are accepted by the ordered cascade of \cref{lem:casc} if the labels are read as part of the symbols, if $\bos$ carries the fixed label $\Rh_0$, and if $\eos$ carries the label $c$. This is the language of an ordered cascade over the alphabet $\Sigma\times C$ without labels. The proof of \cref{thm:seq} for the schedule $\{0\}$ uses only that the computation is an ordered cascade, and shows that $K_c$ is star-free. For the once-rounded rule, $K_c$ is regular for the same reason that an ordered cascade without labels is a finite automaton, and the proof of \cref{thm:collapse}, which uses only \cref{lem:cap}, shows that its syntactic monoid is $\mathcal R$-trivial.
\end{proof}
So a rotary Transformer is a simple device that reads a word in parallel with a fixed infinite word, the sequence of labels. \Cref{thm:main} says that for algebraic frequencies this infinite word is so well mixed that a \emph{regular} language cannot profit from it. A non-regular language can. For one irrational frequency and a rounding to two values, the infinite word is a coding of an irrational rotation, and the lengths accepted in \cref{prop:nonreg} correspond, up to a shift by one and finitely many exceptions, to the positions of one of its letters.

\subsection{Asymptotic statements and finite lengths}
The upper bounds hold for all lengths, but their proofs give no useful estimate of the length at which a given model first fails. For once-rounded sums, two effects have to set in. The capped counts must saturate, which takes on the order of $T$ occurrences of each relevant type. In addition, the required block of labels must recur in the right residue class. For sequential sums, the time to reach the invariant regime depends on the model.

For orientation, consider a sum of ones. In \texttt{float32} its left-to-right value stops growing at $2^{24}$, about $1.7\cdot10^7$. In the number set used for training in \cref{sec:exp}, which has $3$ mantissa bits, it stops at $16$. The effects behind the theorems may therefore become relevant at moderate lengths if the sums themselves are accumulated in low precision. For single precision the theorems are statements about the limit.

\subsection{Expressible and learnable}
A language that is recognized by some model need not be found by training, and the experiments in \cref{sec:exp} give examples in both directions of difficulty. Models without positional encoding learned $(ab)^*$ under the sequential rule in $8$ of $20$ runs. Models with the standard rotary schedule did not learn it in any of $20$ runs, although by \cref{thm:main} the language is recognizable with that schedule over a suitable number set. Our construction for this case ignores the rotation altogether by setting $Q=K=0$ (\cref{lem:sflower}). We do not know how hard it is for gradient descent to find such a solution when all coordinate pairs are rotated.

\subsection{One pass and many passes}
All results concern a single pass of a Transformer over its input. If a model may write intermediate symbols and read them again, its power changes fundamentally: with sufficiently many steps, Transformers simulate Turing machines~\cite{perez2021attention,brosamle2026low}, and polynomially many steps already suffice to solve problems that are not in $\TC$ under standard assumptions~\cite{feng2023revealing,li2024chain}. For instance, under the sequential rule a model can write the parity of the prefix after each symbol, because it only needs to read the last bit that it wrote. In this way it recognizes $(aa)^*$. The limits that we prove are limits on what is computed \emph{in parallel} at each position.

\subsection{Consequences for the choice of an encoding}
We summarize what the theorems suggest, with the reservation that they concern expressive power only.
\begin{itemize}[itemsep=1pt,topsep=2pt]
\item If a task depends on positions modulo a fixed integer, then the standard rotary schedule does not help at fixed precision, for any algebraic base. A frequency that is a non-integer rational multiple of $2\pi$ can help. If its period is $q$, then the model learns the position modulo~$q$, and for another modulus $k$ it learns only the residue modulo the greatest common divisor of $k$ and $q$ (\cref{thm:all}). The same is true of two frequencies whose difference is such a multiple (\cref{cor:two}).
\item At fixed precision, the evaluation order of sums is a modelling decision of the same weight as the encoding. Under the sequential rule, all star-free languages are recognized without any encoding.
\item With logarithmic precision and enough padding, the choice among the encodings of \cref{thm:loginf} affects how a language is computed but not whether it can be computed.
\end{itemize}

%% file: sec/app_open.tex
\section{Further Results and Open Problems}\label{sec:app-open}
We return to the questions that the main theorems leave open. For several of them we have partial answers, which we prove here. In each case we say what a full answer would require.

\subsection{Other orders of summation}\label{sec:app-order}
The two evaluation rules are extreme cases. In practice long sums are often split into parts that are summed separately. We consider two such schemes. In both, every addition is rounded, and the rule applies to the sums for $Z_n$ and for the output over $j=0,\dots,n-1$.
\begin{itemize}[itemsep=1pt,topsep=2pt]
\item \emph{Blocked summation} with block size $B\ge2$. The indices are divided into the blocks $\{iB,\dots,iB+B-1\}$, the last of which may be incomplete. Each block is summed from left to right, and then the block sums are added from left to right.
\item \emph{Pairwise summation.} A sum of $n\ge2$ terms is the rounded sum of the first $\lfloor n/2\rfloor$ and the last $\lceil n/2\rceil$ terms, each computed recursively.
\end{itemize}
We write $\mathsf{blk}_B$ and $\mathsf{pair}$ for these rules, and we assume as before that scores and values are finite. A sum of $\infty$ and $-\infty$, which may arise from two partial sums, has some fixed value in $\F$.

\begin{theorem}[Blocked summation]\label{prop:block}
Let $B\ge2$.
\begin{enumerate}[label=(\roman*),itemsep=1pt,topsep=2pt]
\item All languages over a one-letter alphabet in $\NoPE{blk_{\mathit B}}$ are finite or cofinite.
\item Let $\Theta\ne\{0\}$ be an algebraic schedule. A regular language with syntactic morphism $\eta$ is in $\RoPE{blk_{\mathit B}}{\Theta}$ iff $\eta((\Sigma^B)^*)$ is aperiodic.
\end{enumerate}
\end{theorem}
By (ii) and \cref{thm:all}, a blocked model with algebraic frequencies, not all $0$, recognizes the same regular languages as a sequential model with the periodic frequency $2\pi/B$. In particular it recognizes $(a^B)^*$. So for blocks of a fixed size the collapse fails, and rotations with nonzero algebraic frequencies do add regular languages. The reason is that the blocks are aligned with the positions modulo $B$. Without rotations this alignment is invisible on the words $a^N$, since all summands are eventually equal. Rotations supply summands that vary, and then the alignment shows.
\begin{proof}
\emph{(i)} We show by induction on the layers that the states at the positions $n$ of $a^\infty$ are eventually constant. Consider a sum whose summands are equal to $t$ from some index on, where $t\ge0$. Let $s_r$ be the partial sum of $r$ terms $t$ in a block. Then $0=s_0\le s_1\le\dots\le s_B$. The outer sum eventually evolves by the nondecreasing map $o\mapsto\rd(o+s_B)\ge o$ and reaches a value $o^*$ with $\rd(o^*+s_B)=o^*$. If the last block has $r<B$ terms, the result is $\rd(o^*+s_r)$, which lies between $o^*$ and $\rd(o^*+s_B)=o^*$. So the sum is eventually constant. The case $t\le0$ is symmetric. By induction all summands of the next layer are eventually constant, for a fixed query, and so are the maximum, the denominator, the output and the next state. The same argument applies to the query at $\eos$.

\emph{(ii), construction.} Let $0\ne\theta\in\Theta$. By \cref{lem:allalg} for $q=B$, it suffices to compute $n$ modulo $B$ at every position $n\ge1$ and to evaluate $\since$. We use the number set \eqref{eq:Fmix}, where $C$ is large and $10\cdot2^B\le C$. All heads other than those of \cref{cl:bit} have $Q=K=0$ and the value $X$ at $\bos$, and their values at other positions are multiples of $10$ of absolute value at most $10\cdot2^B$. For them all weights are $1$, because $\rd(1+1)=1$. The outer sum is then always $X$ or $X+1$. A positive block sum sets it to $X+1$, a negative one sets it to $X$, and $0$ leaves it unchanged. The same is true of the summands in the first block, which begins with $X$.

\emph{Readings.} Under blocked summation we still have $Z_n=1$ in the situations of \cref{cl:bit}, and $\bos$ is the only position with a nonzero value. So \cref{cl:phase} holds for a head of frequency $\theta$ and every $\delta>0$, if $C$ is large. The first layer consists of these heads. We call the tuple of their outputs at $n$ the \emph{reading} at $n$. The reading at $1$ is different from all others, and equal readings at $n,n'\ge2$ imply that $n\theta$ and $n'\theta$ have distance at most $\delta$. For $n\ge2$ let $n^*\ge2$ be a position with the same reading as $n$ that depends only on this reading.

\emph{Residues at large positions.} Since $\theta/2\pi$ is irrational, we can choose $\delta$ such that the points $i\theta$ with $0\le i<B$ have pairwise distances greater than $6\delta$ in $\T$. Let $X_0$ be a finite $\delta$-net of $\T$. For each $x\in X_0$ and $1\le r_0<B$ we use a head with the value $0$ at position $1$ and the following values at $j\ge2$: $-10$ if $j^*\theta$ is within $3\delta$ of $x$, $20$ if $j^*\theta$ is within $3\delta$ of $x-r_0\theta$, and $0$ otherwise. The query at $n$ uses the heads for a point $x\in X_0$ within $\delta$ of $(n^*-1)\theta$. This point depends only on the reading at $n$ and is within $2\delta$ of $(n-1)\theta$. Let $n\ge B+2$. Then the value at $n-1$ is $-10$, the value at $n-1-r_0$ is $20$, and the values at the other positions $n-1-i$ with $i<B$ are $0$. Let $r\in\{1,\dots,B\}$ be the number of terms in the last block. If $r>r_0$, then its sum is $20-10=10$ and the output is $X+1$. If $r\le r_0$, then its sum is $-10$ and the output is $X$. So the outputs for all $r_0$ determine $r$, and $n\equiv r\pmod B$.

\emph{Small positions.} Whether an earlier position $j\ge1$ has a property that is stored in its state is determined by a head with value $10$ at such $j$ and $0$ at the others. If position $i$ is known to itself, then the next layer computes at each $n$ whether $n>i$. The layer after that computes whether some $j<n$ satisfies $j>i$. So position $i+1$ is known to itself. We begin with $i=1$ and reach $i=B+1$ after finitely many layers.

\emph{The operator $\since$.} We use the head of \cref{lem:sflower} with the value $\pm10\cdot2^{\,j\bmod B}$ in place of $\pm10$ at position $j$, where $j\bmod B\in\{0,\dots,B-1\}$. A power of $2$ exceeds the sum of all smaller ones. So the sum of a block, complete or not, has the sign of its last nonzero term, and the output is $X+1$ iff $\psi_1\since\psi_2$ holds at $n$.

\emph{(ii), upper bound.} We obtain an ordered cascade over the labels $(\Rh_n,n\bmod B)$ if we replace each accumulator for a sum in \cref{lem:casc} by two: one for the sum of the current block, and in a higher layer one for the sum of the completed blocks. The first is updated by $s\mapsto\rd(s+t)$ or, at the end of a block, reset by a constant map. The second changes only at the end of a block, by $o\mapsto\rd(o+\rd(s+t))$. All these maps are nondecreasing, and the result of the sum is determined by both values and by $n$ modulo $B$. The proof of \cref{thm:seq} applies to these labels if the length of $s$ is divisible by $B$, because then $\psi$ leaves the updates invariant.
\end{proof}
Over larger alphabets the alignment can matter without rotations. For $B=2$ and the number set of \cref{lem:sflower}, consider uniform attention with the values $100$ at $\bos$, $10$ at $a$ and $-10$ at $b$. On $(aab)^k$ with $k\ge1$, the output at $\eos$ is $101$ if $k$ is odd and $100$ if $k$ is even. The language of all words with output $101$ is regular and not star-free. So $\NoPE{blk_2}$ also contains regular languages outside $\NoPE{seq}$. 
\begin{openproblem}\label{op:block}
Give an algebraic description of the class $\NoPE{blk_{\mathit B}}$.
\end{openproblem}
\noindent All languages in this class are regular, since the computation is carried out by a finite automaton that knows the position modulo $B$. It is contained in $\RoPE{blk_{\mathit B}}{\{0,\theta\}}$ for every $\theta$. So by \cref{prop:block} it lies strictly below the class of all regular $L$ for which $\eta((\Sigma^B)^*)$ is aperiodic.

For pairwise summation the situation is different again.
\begin{proposition}[Pairwise summation]\label{prop:pair}
$\NoPE{pair}$ contains a language that is not regular.
\end{proposition}
\begin{proof}
Take the number set of \cref{lem:sflower} and one head with $Q=K=0$, over the alphabet $\{a,b,c\}$. Since $\rd(1+1)=1$, all weights are $1$. Let the value be $100$ at $\bos$, $-10$ at $b$, $10$ at $c$ and $0$ at $a$. Consider the word $bca^k$ at $\eos$, where $n=k+3$ values are summed. If $n\ge6$, then the first $\lfloor n/2\rfloor$ terms include the three nonzero ones, and the other terms sum to $0$. So the result for $n$ is the result for $\lfloor n/2\rfloor$, and by induction it is the result for the unique $m\in\{3,4,5\}$ of the form $\lfloor n/2^i\rfloor$. For $m=3$ the sum is $\rd(100+\rd(-10+10))=100$. For $m=4$ and $m=5$ it is $\rd(\rd(100-10)+10)=\rd(110)=101$. So the output is $100$ iff the binary representation of $n$ begins with $11$. The set of these $n$ is not eventually periodic. Hence the language of all words with output $100$ has a non-regular intersection with $bca^*$, and is itself not regular.
\end{proof}
The model reads the leading digits of $n$ from the shape of the summation tree. This explains why the methods of \cref{sec:once,sec:seq} do not apply: there is no finite automaton to begin with. \Cref{op:tree} asks whether, among the regular languages, rotations still add nothing. We lean towards a negative answer. The last addition combines the sums over the first $\lfloor n/2\rfloor$ and the last $\lceil n/2\rceil$ terms. With rotated summands it can therefore be sensitive to the phase of $\lfloor n/2\rfloor$. Twice this phase is the phase of $n$ or of $n-1$, depending on the parity of $n$. However, the summation tree also carries information about the lower digits of $n$ if no encoding is present, and we do not know how much of it a model without encoding can extract.

\subsection{How much precision is necessary?}\label{sec:app-bits}
\Cref{thm:thrinf} separates constant from logarithmic precision. For once-rounded sums the methods of \cref{sec:once} give more: every precision below $c\log N$ is too small. This is \cref{thm:bitsinf}, which we now prove in a more general form. We use the families of \cref{sec:threshold}, now with any number sets $\F_N$. We say that the family has \emph{precision and range} $b(N)\ge1$ if $\F_N$ has at most $2^{b(N)}$ elements, and if there is $B_N$ such that $\rd(x)=\infty$ for all $x>B_N$ and $B_N\le2^{b(N)}\eps_N$, where $\eps_N$ is the least positive element of $\F_N$. For fixed-point grids and for floating-point formats with a bounded exponent range, $b(N)$ is the number of bits up to a constant factor, if the exponent range is counted by its length.
\begin{theorem}[Logarithmic precision is necessary, general form]\label{thm:bits}
Let $\Theta$ be a finite nonempty set of rational numbers, for example $\{0\}$ or the standard schedule for $D=4$ and $\beta=10^4$. For all bounds on the depth and on the dimensions of states, queries and keys there is $c>0$ with the following property. If a family with schedule $\Theta$, once-rounded sums, and precision and range $b(N)$ recognizes $(ab)^*$, then $b(N)\ge c\log N$ for all even $N\ge2$. The other parameters of the family may depend arbitrarily on $N$.
\end{theorem}
A fixed-point grid with $b$ integer and $b$ fractional bits has precision and range $O(b)$, so \cref{thm:bitsinf} follows. Together with \cref{thm:threshold}(ii), the number of bits required for $(ab)^*$ on fixed-point grids under this rule is $\Theta(\log N)$, both without any encoding and for standard schedules of this kind.
\begin{proof}
Let $c_1,c_2,\dots$ denote positive constants that depend only on $\Theta$ and on the bounds. Let $b=b(N)$ and assume that $T_N$ is correct on all words of length $N$. We show that $N\le2^{c_1b}$ for a suitable $c_1$.

\emph{A quiet interval.} There are at most $2^{c_2b}$ types in each layer, since states and labels have constant dimension. The threshold of \cref{lem:cap} is $T\le2^{c_2b}$. So on the word $w=(ab)^{N/2}$, the capped counts of all layers change at most $2^{c_3b}$ times. Hence there is an interval $I\subseteq[1,N]$ of $\Lambda\ge N2^{-c_4b}-1$ consecutive positions during which no capped count changes. In every layer, the type of a position $j\in I$ is then a function of $w_j$ and $\Rh_j$ only, and its capped count is already equal to $T$.

\begin{claim}\label{cl:swap}
If $\Lambda\ge2^{c_5b}$, then there are an even $p$ and an odd $k\ge1$ such that $p+1-k$, $p+1$ and $p+2$ lie in $I$, $\Rh_{p+1-k}=\Rh_{p+1}$ and $\Rh_{p+2-k}=\Rh_{p+2}$.
\end{claim}
\noindent We first show that the claim suffices. Let $w'$ be the word $w$ with the letters at $p+1$ and $p+2$ exchanged. Then $w'_{p+1}=b=w_{p+1-k}$ and $w'_{p+2}=a=w_{p+2-k}$. The computations on $w$ and $w'$ agree up to position $p$. By induction on the layers, position $p+1$ of $w'$ has the same types as position $p+1-k$ of $w$. The capped counts of these types are equal to $T$, so they do not change. The same holds for position $p+2$. So the capped counts before position $p+3$ agree in the two computations. All later symbols and labels are the same, and $T_N$ treats $w\in(ab)^*$ and $w'\notin(ab)^*$ alike. This is a contradiction. Hence $\Lambda<2^{c_5b}$, which gives the bound on $N$.

\begin{claimproof}[Proof of \cref{cl:swap}]
If $\Theta=\{0\}$, take $k=1$. Otherwise write the elements of $\Theta$ as integer multiples $g_d\theta_0$ of one rational number $\theta_0>0$. Let $\|x\|$ be the distance of $x$ from $2\pi\Z$. By \cref{lem:phase} there is $c_6$ such that $\|k\theta_0\|\ge k^{-c_6}/c_6$ for all $k\ge1$, and the same holds for $\theta_d$ in place of $\theta_0$ if $\theta_d\ne0$.

Let $0<\eta<1$, and let $\eta'=\eta/\max_d|g_d|$. By the pigeonhole principle there is $k_0\le2\pi/\eta'+1$ with $\|2k_0\theta_0\|\le\eta'$. The multiples of $2k_0\theta_0$ move around the circle in steps of a length between $\eta^{c_7}/c_7$ and $\eta'$. So one of the first $c_8\eta^{-c_8}$ of them has distance at most $\eta'$ from $-\theta_0$. This yields an odd $k\le c_9\eta^{-c_9}$ with $\|k\theta_0\|\le\eta'$, and thus $\|k\theta_d\|\le\eta$ for all $d$.

Let $E$ be the set of breakpoints from the proof of \cref{lem:rec}. It has at most $2^{c_{10}b}$ elements. We call $n$ \emph{bad} if $n\theta_d$ has distance at most $\eta$ from $E$ for some $d$ with $\theta_d\ne0$. Two bad numbers $n<n'$ that belong to the same $d$ and to the same element of $E$ satisfy $\|(n'-n)\theta_d\|\le2\eta$, and hence $n'-n\ge\eta^{-c_{11}}/c_{12}$. So an interval of length $\Lambda/2$ contains at most $|\Theta|\,|E|\,(c_{12}\eta^{c_{11}}\Lambda+1)$ bad numbers. Now choose $\eta=2^{-c_{13}b}$ such that this is less than $\Lambda/8$ for all $\Lambda\ge2^{c_5b}$, where $c_5$ is so large that also $k\le\Lambda/4$ and $\Lambda\ge100$. Each bad number excludes at most one even $p$. So there is an even $p$ such that $p+1$ and $p+2$ lie in the second half of $I$ and are not bad. Shifting such a position by $-k$ moves each phase by at most $\eta$ and does not cross a breakpoint. So the labels are equal.
\end{claimproof}
\end{proof}

The bound on the range is necessary, and the number of elements of $\F$ alone is not a good measure of precision.
\begin{proposition}[Four numbers suffice up to any length]\label{prop:four}
For every $M$ there are a number set with the four elements $-1,0,1,\infty$ and a Transformer of depth $2$ over it, without positional encoding and with once-rounded sums, that decides $(ab)^*$ correctly on all words of length less than $M$.
\end{proposition}
\begin{proof}
Let $\rd(x)$ be $-1$ for $x\le-\frac12$, $0$ for $-\frac12<x<\frac12$, $1$ for $\frac12\le x\le M$, and $\infty$ for $x>M$. Let $Q=K=0$. At all positions $1\le n\le M$ we have $Z_n=\rd(n)=1$, and all weights are $1$. A head with the values $1$ at $a$, $-1$ at $b$ and $0$ at $\bos$ returns the sign of the number of letters $a$ minus the number of letters $b$ before $n$. We flag a letter $a$ if this sign is not $0$, and a letter $b$ if it is not $1$. A word is in $(ab)^*$ iff no letter is flagged and the sign at $\eos$ is $0$: as long as no letter is flagged, the difference alternates between $0$ and $1$. A head in the second layer with value $1$ at flagged positions and $0$ elsewhere detects a flag.
\end{proof}
Of course the model fails at some larger length, in accordance with \cref{thm:main}. Its rounding map has the range $M$, and by the proof of \cref{thm:bits} a model with few elements and a small range fails early.

For sequential sums there is a simple bound without positional encoding, in which only the number of elements matters.
\begin{proposition}\label{prop:bitsseq}
Consider families of depth $\Delta$ without positional encoding, with sequential sums over number sets $\F_N$. If such a family recognizes $\Leven$, then $|\F_N|\ge(N-2)/(6\Delta)$ for all $N$. So at least $\log N-O(1)$ bits are necessary.
\end{proposition}
\begin{proof}
By \cref{lem:casc} the model $T_N$ is an ordered cascade. It has at most $3\Delta$ layers of accumulators, each with states in $\F_N$. Consider a run of letters $a$, starting in any state. Once the accumulators of all lower layers are constant, an accumulator iterates one nondecreasing map of a chain of $|\F_N|$ elements, and so it is constant after at most $|\F_N|$ steps. The whole state is therefore constant after $s=3\Delta|\F_N|$ steps. Suppose that $N\ge2s+2$. Then $T_N$ is in the same state after $a^s$ and after $a^{s+1}$, hence also after $a^sb$ and $a^{s+1}b$. Both $a^sba^{N-s-1}$ and $a^{s+1}ba^{N-s-2}$ end with at least $s$ letters $a$, so both computations end in the same state. But exactly one of the two words is in $\Leven$. Hence $N<2s+2$.
\end{proof}
With rotations the maps change from step to step, and this argument breaks down. The proof of \cref{thm:threshold}(i) for sequential sums passes to a limit measure and gives no rate.
\begin{openproblem}\label{op:bits}
Let $\Theta\ne\{0\}$ be a fixed algebraic schedule. Does every family with this schedule and with sequential sums over fixed-point grids that recognizes $\Leven$ need $\Omega(\log N)$ bits?
\end{openproblem}
\noindent A positive answer seems to require an effective version of \cref{lem:graph}: a bound, in terms of $|\F|$ and of the equidistribution of $n\theta$, on the time after which the state is determined by the phase.

\subsection{Languages that are not regular}\label{sec:app-dec}
Our theorems classify the regular languages in $\RoPE{r}{\Theta}$. By \cref{prop:structure} all other languages in these classes arise from star-free languages over an extended alphabet, in which each position carries its label. This description is good enough to answer many questions about a given model by an algorithm.

\begin{proposition}[Verification is decidable]\label{prop:decid}
There is an algorithm for the following problem. Given are an ordered cascade that describes a rotary Transformer under one of the two rules, with a finite set $\Theta$ of algebraic frequencies and a rounding map whose breakpoints are algebraic numbers, and a finite automaton. Decide whether the two recognize the same language. In particular, it is decidable whether a rotary Transformer accepts any word at all.
\end{proposition}
\begin{proof}
Let $x=\Rh_1\Rh_2\cdots$ be the infinite word of labels. The statement that some finite word is treated differently by the cascade and by the automaton can be expressed by a formula of monadic second-order logic over $x$: one quantifies over the length, the letters and the two computations. By a theorem of Semenov, the truth of such formulas is decidable for a computable word $x$ that is \emph{effectively almost periodic}~\cite{semenov1984logical,muchnik2003almost}. For this it suffices that, for every length $K$, one can compute the set $\mathcal B_K$ of blocks of length $K$ that occur in $x$, that all these blocks occur infinitely often, and that they occur with bounded gaps that can be computed.

\emph{The word is computable.} Let $\theta_d\ne0$ and $n\ge1$. Then $n\theta_d$ is a nonzero algebraic number, and by the theorem of Lindemann $e^{in\theta_d}$ is transcendental. So $n\theta_d$ is never in the breakpoint set $E$, whose elements $e$ have algebraic $e^{ie}$, and a sufficiently good approximation of $n\theta_d$ determines the label.

\emph{Blocks.} For a block $\rho$ of length $K$ let $U_\rho$ be the set of all $h\in H$ such that, for $0\le k<K$, the phase $h+k\theta$ has the label $\rho_k$ and avoids $E$ in all coordinates $d$ with $\theta_d\ne0$. This set is open in $H$. If $\rho$ occurs in $x$, then $U_\rho\ne\emptyset$, by the previous paragraph. If $U_\rho\ne\emptyset$, then $\rho$ occurs infinitely often, by \cref{cl:dense}. It remains to decide whether $U_\rho$ is empty. By the proof of \cref{cl:conn}, $H$ is the image in $\T^h$ of the space $V\subseteq\R^h$ of all vectors that satisfy the integer linear relations of $(\theta_1,\dots,\theta_h)$, which can be computed. Since $V$ is spanned by integer vectors, a bounded part of $V$ suffices. So $U_\rho\ne\emptyset$ iff one of finitely many systems of strict linear inequalities on $V$ is solvable. Their coefficients are integers, and their constant terms are integer combinations of the $\theta_d$, of representatives of the elements of $E$, and of $2\pi$. Fourier--Motzkin elimination reduces solvability to the signs of finitely many numbers
\[\xi=\alpha+\sum_{e\in E}g_ee+2\pi g,\qquad\alpha\in\Z\theta_1+\dots+\Z\theta_h,\quad g_e,g\in\Z.\]
If $\xi=0$, then $e^{i\alpha}$ is algebraic, and hence $\alpha=0$. Whether $\alpha=0$ can be decided, and so can whether $\prod_ee^{ig_ee}=1$, since both are questions about algebraic numbers. If both hold, then $\xi$ is a multiple of $2\pi$ and an approximation decides whether it is $0$. If one of them fails, then $\xi\ne0$ and an approximation determines its sign.

\emph{Gaps.} The orbit of $0$ is dense in $H$, and so is every forward orbit. By compactness every $\rho\in\mathcal B_K$ occurs in every block of some length $K'$. A suitable $K'$ is found by computing $\mathcal B_{K'}$ for $K'=K,K+1,\dots$
\end{proof}
The words $x$ belong to the class of \emph{toric words}, codings of rotations on a torus, whose logical theory is an active subject. The proposition implies that the question whether a rotary Transformer recognizes a regular language is semi-decidable: one tries all finite automata.

\begin{openproblem}\label{op:reg}
Is it decidable whether a given rotary Transformer with algebraic frequencies recognizes a regular language?
\end{openproblem}
\noindent If the answer is yes for a given model, then the language is star-free by \cref{thm:main}. What is missing is a bound on the size of the automaton in terms of the model.

The regular languages do not distinguish between algebraic schedules, but the classes $\RoPE{r}{\Theta}$ do. \Cref{lem:graph} shows how.
\begin{theorem}[Classes remember their frequencies]\label{prop:freq}
Let $\Theta$ and $\Theta'$ be algebraic schedules, and let $\mathsf r$ be either rule. If $\RoPE{r}{\Theta}\subseteq\RoPE{r}{\Theta'}$, then every nonzero $\theta\in\Theta$ is an integer linear combination of elements of $\Theta'$, and it is a rational multiple of a single element of $\Theta'$.
\end{theorem}
For example, let $D=4$. The standard schedules with the bases $10^4$ and $10^6$ are $\{1,10^{-2}\}$ and $\{1,10^{-3}\}$, and the second yields languages that the first does not. By the second condition, the frequency $1+\sqrt2$ yields languages that the frequencies $1$ and $\sqrt2$ together do not. Conversely, suppose that the two conditions hold, say $\theta=\frac pr\theta'_d$ and $\theta=\ip a{\theta'}$. The first equation confines $n\theta$ to $r$ possible values once the exact phase $n\theta'_d$ is given, and the second one selects the correct value from approximate phases. So for a suitable rounding map, the label of $n$ for the frequency $\theta$ is a function of the label for $\Theta'$, for all but finitely many $n$. In view of \cref{prop:structure} we expect that the conditions are sufficient for sequential sums, but we have not worked out the construction.
\begin{proof}
Let $0\ne\theta\in\Theta$. By the proof of \cref{prop:nonreg} there are an arc $J\subsetneq\T$ of positive length and a language in $\RoPE{r}{\Theta}$ such that, for all but finitely many $N$, whether it contains $a^N$ is determined by whether $(N+1)\theta\in J$, and conversely. Suppose that it is recognized with the schedule $\Theta'$, and consider the cascade of \cref{lem:casc} on $a^\infty$. Let $\theta'$ be the vector of the elements of $\Theta'$, let $H'$ be the closure of its multiples, and let $\chi'(h')$ be the label for $\Theta'$ at the phase $h'$. Let $H''\subseteq\T\times H'$ be the closure of the multiples of $(\theta,\theta')$. For all large $n$, whether $n\theta\in J$ is determined by the state $q_n$ and the label $\chi'(n\theta')$. As in the proof of \cref{cl:pair}, we pass to an ergodic invariant measure on $H''\times Q$. It projects to Haar measure on $H''$, and by \cref{lem:graph} with $\ell=\omega=1$ the state is almost everywhere a function $\varphi(h')$ of the phase in $H'$. So for almost every $(y,h')\in H''$,
\begin{equation}\label{eq:readout}
\text{whether }y\in J\text{ is determined by }\varphi(h')\text{ and }\chi'(h').
\end{equation}

\emph{Integer combinations.} Let $K=\{y\in\T:(y,0)\in H''\}$. This is a closed subgroup of $\T$, and by \eqref{eq:readout} we have $J+k=J$ up to a null set for every $k\in K$. As $J$ is a single arc, $K=\{0\}$. So the projection $H''\to H'$ is an isomorphism, and $y$ is a character of $h'$. It is the restriction of $h'\mapsto\ip{a}{h'}$ for an integer vector $a$. Hence $\theta-\ip a{\theta'}\in2\pi\Z$, and since the left side is algebraic, it is $0$.

\emph{Rational multiples.} The connected group $H'$ is the image in the torus of a rational subspace $V$, and $\theta'\in V$ by the description in the proof of \cref{prop:decid}. Consider $\ip a\cdot$ and the coordinates $h'_d$ with $\theta'_d\ne0$ as linear forms on $V$. If $\ip a\cdot$ is proportional to one of them, then the factor is rational, because both forms are rational, and evaluation at $\theta'$ shows that $\theta$ is a rational multiple of $\theta'_d$. Suppose that it is proportional to none of them. We derive a contradiction.

Fix $v\in V$ with $\ip av=1$, and for small $\epsilon>0$ let $u=\epsilon v$. Let $S_\epsilon$ be the set of all $h'\in H'$ such that exactly one of $\ip a{h'}$ and $\ip a{h'+u}$ is in $J$. Its measure is $2\epsilon/2\pi$ if $\epsilon$ is small, and $\ip a{h'}$ has distance at most $\epsilon$ from an endpoint of $J$ for all $h'\in S_\epsilon$. Let $M_\epsilon$ be the set of all $h'$ with $\chi'(h')\ne\chi'(h'+u)$. For $h'\in M_\epsilon$ some coordinate $h'_d$ with $\theta'_d\ne0$ has distance $O(\epsilon)$ from a breakpoint. Since the forms $\ip a\cdot$ and $h'_d$ are linearly independent on $V$, the map $h'\mapsto(\ip a{h'},h'_d)$ sends the Haar measure of $H'$ to that of $\T^2$. Therefore $S_\epsilon\cap(M_\epsilon+k\theta')$ has measure $O(\epsilon^2)$, uniformly in $k$. So there is a constant $c>0$ such that for $k_\epsilon=\lfloor c/\epsilon\rfloor$, the set
\[S'_\epsilon=S_\epsilon\setminus\bigcup_{0\le k\le k_\epsilon}(M_\epsilon+k\theta')\]
has at least half the measure of $S_\epsilon$. Let $h'\in S'_\epsilon$. By \eqref{eq:readout} and $h'\notin M_\epsilon$ we have $\varphi(h')\ne\varphi(h'+u)$, almost surely. The update of the state at the phase $h'-k\theta'$ depends only on $\chi'(h'-k\theta')$, which for $1\le k\le k_\epsilon$ is equal to $\chi'(h'-k\theta'+u)$. If the states at $h'-k\theta'$ and $h'-k\theta'+u$ were equal, then so would be those at $h'$ and $h'+u$. Hence
\[S'_\epsilon-k\theta'\subseteq D_\epsilon=\{g\in H':\varphi(g)\ne\varphi(g+u)\}\qquad(0\le k\le k_\epsilon)\]
up to null sets. A point $g$ lies in $S'_\epsilon-k\theta'$ only if $\ip ag+k\theta$ has distance at most $\epsilon$ from an endpoint of $J$. Now let $\epsilon=1/m$, where $m$ is the denominator of a convergent of the irrational number $\theta/2\pi$, and take $c\le\frac12$. The points $k\theta$ with $0\le k<m$ have pairwise distances of at least $\pi/m$ in $\T$. So each $g$ lies in at most a bounded number of these sets. Their measures add up to at least $k_\epsilon\epsilon/2\pi$, and so the measure of $D_\epsilon$ is bounded from below as $m\to\infty$. But $\varphi$ is a measurable function with finitely many values, and therefore the measure of $D_\epsilon$ tends to $0$ as $u\to0$. This is a contradiction.
\end{proof}

\subsection{Attention without a mask}\label{sec:app-mask}
All results at fixed precision are stated for causal attention. If every position attends to all positions $0,\dots,N+1$, then the collapse fails for a simple reason.
\begin{proposition}\label{prop:unmasked}
Consider Transformers as in \cref{def:tf} without a mask, under the once-rounded rule. Without positional encoding they recognize only languages that are closed under permutations of the letters. With any schedule that contains some $\theta\notin2\pi\Z$, they recognize $\{ab\}$.
\end{proposition}
\begin{proof}
Without encoding, the state of a position in each layer is a function of its symbol and of the multiset of all symbols. This proves the first statement. For the second, let $\F$ be a fine and wide grid with rounding to the nearest element. A head with $Q=K=0$ and with value $1$ at $\bos$ and $0$ elsewhere returns $\rd(\rd(1/\rd(N+2)))$, so it reveals whether $N=2$. If $N=2$, then two more such heads with value $1$ at $a$ and at $b$, respectively, reveal the number of letters $a$ and $b$. It remains to distinguish $ab$ from $ba$. We use a head of frequency $\theta$ whose query at $\eos$, before the rotation, is close to $C(\cos\phi,\sin\phi)$, whose key at $a$ is $(1,0)$, whose value at $a$ is $1$, and whose other keys and values are $0$. The score of $a$ is close to $C\cos(2\theta+\phi)$ for $ab$ and to $C\cos(\theta+\phi)$ for $ba$. Since $2\theta\ne\theta$ in $\T$, there is $\phi$ such that the first cosine is positive and the second is negative. If $C$ is large, the head returns $1$ in the first case and $0$ in the second.
\end{proof}
This separation rests on short words. For common number formats and once-rounded sums, rotations have no other effect on regular languages.
\begin{theorem}[Collapse without a mask]\label{thm:mask}
Let $\Theta$ be algebraic, and consider rounding maps whose breakpoints are algebraic numbers. Every regular language that is recognized with the schedule $\Theta$ without a mask, under the once-rounded rule, agrees up to finitely many words with a language that is recognized without a mask and without positional encoding.
\end{theorem}
The condition on the breakpoints is needed for our proof. For example, let $\theta=1$ and let $\rd$ round down to a number set that contains $\cos1$ and $\sin1$. Then $\cos n\ge\cos1$ and $\sin n\ge\sin1$ hold together only for $n=1$, so the label of position $1$ never recurs. A model that can single out this position can test the first letter of a word of any length.
\begin{proof}
Let $L$ be such a language, let $\eta:\Sigma^*\to M$ be its syntactic morphism, and let $\omega\ge1$ be such that $x^\omega$ is idempotent and $x^{k+\omega}=x^k$ for all $x\in M$ and $k\ge\omega$.

\emph{Recurrence.} As in the proof of \cref{prop:decid}, $n\theta_d\notin E$ for all $n\ge1$ and $\theta_d\ne0$. So the proof of \cref{lem:rec} works with $n_0=1$. More generally, for finitely many positions $p_1,\dots,p_m\ge1$ and every residue class modulo $\omega$ there are arbitrarily large $k$ in this class such that $p_i+k$ has the same label as $p_i$ for all $i$, because by \cref{cl:dense} we can choose $k\theta$ arbitrarily close to $0$ in $H$. Finally, for every $\ell\ge1$ there is $K_0(\ell)$ such that every label of a position $n\ge1$ occurs at least $T$ times among any $K_0(\ell)$ consecutive elements of any residue class modulo $\ell$. Indeed, the phases with this label contain a nonempty open subset of $H$, and the multiples of $\ell\theta$ are dense in $H$, so by compactness the return times to this set are bounded. Here $T$ is the constant of \cref{lem:cap}.

\emph{Rare and frequent letters.} By Ramsey's theorem there is $R$ such that every product of $R$ elements of $M$ has a nonempty block of consecutive factors whose product is idempotent. Let $t_0=0$ and $t_{i+1}=(|\Sigma|t_i+1)(R+1)$. For every word there is a least $i\le|\Sigma|$ such that no letter occurs more than $t_i$ and at most $t_{i+1}$ times. We call the letters that occur at most $t_i$ times \emph{rare} and the others \emph{frequent}. A word of length greater than $t^*=|\Sigma|t_{|\Sigma|+1}$ has a frequent letter.

\emph{What the model sees.} The proof of \cref{lem:cap} shows that without a mask the new state of a position is a function of its type and of the capped counts of all types in the whole word. By induction on the layers, the state at $\eos$ is therefore determined by the label of $\eos$ and by the numbers
\[c(\sigma,\rho)=\min\bigl(T,\,|\{1\le n\le N:w_n=\sigma,\ \Rh_n=\rho\}|\bigr),\]
since each capped count in a higher layer is a capped sum of numbers of this kind. We call a letter $\sigma$ \emph{saturated} in $w$ if $w$ has a factor $z^K$ such that $z$ contains $\sigma$ but no rare letter, and $K\ge K_0(|z|)$. Then $c(\sigma,\rho)=T$ for every label $\rho$ of a position $n\ge1$. This property does not depend on where the factor is located in the word.

\emph{Saturation.} We show that $w$ can be changed, without changing membership in $L$ or the numbers of the rare letters, such that all frequent letters become saturated. Suppose that the frequent letter $\sigma$ is not yet saturated. The rare letters divide the word into at most $|\Sigma|t_i+1$ factors, one of which contains $\sigma$ more than $R$ times. We cut this factor after each $\sigma$. By the choice of $R$, some consecutive pieces form a factor $z$ that contains $\sigma$ and for which $\eta(z)$ is idempotent. We replace $z$ by $z^K$ with $K\ge K_0(|z|)$. Letters that were saturated before remain so: a factor $y^{K'}$ that saturates another letter does not contain $\sigma$, because otherwise $\sigma$ would be saturated. So no cut lies in its interior, and it is either contained in $z$ or disjoint from it.

\emph{Insertion.} Let $uv$ be a word in which all frequent letters are saturated, where $v$ is empty or begins with a rare letter, and let $a$ be a frequent letter. We claim that
\begin{equation}\label{eq:insert}
ua^kv\in L\iff uv\in L\qquad\text{for all }k\ge\omega.
\end{equation}
Indeed, by the first step every residue class modulo $\omega$ contains arbitrarily large $k$ such that a shift by $k$ preserves the labels of $\eos$ and of all letters of $v$. For these $k$ all numbers $c(\sigma,\rho)$ and the label of $\eos$ are the same for $uv$ and for $ua^kv$, because $a$ is saturated and the letters of $u$ do not move. Since $\eta(a^k)$ depends only on $k$ modulo $\omega$ for $k\ge\omega$, the claim follows for all $k\ge\omega$. The frequent letters are still saturated in $ua^kv$, because the factors that saturate them contain no rare letter and are not cut by the insertion.

\emph{Conclusion.} Let $w$ and $w'$ be words of length greater than $t^*$ with the same frequent letters and with the same number of occurrences of each rare letter. We show that $w\in L$ iff $w'\in L$. We may assume that the frequent letters are saturated in both. Let $a$ be one of them, and fix the label $\rho$ of some position $n\ge1$. In both words we insert powers of $a$ before each rare letter and before $\eos$, from left to right, such that all rare letters and $\eos$ receive the label $\rho$. This is possible with exponents of size at least $\omega$, because $\rho$ occurs at arbitrarily large positions, and by \eqref{eq:insert} membership does not change. The numbers $c(\sigma,\rho')$ and the label of $\eos$ now agree for the two words, and so does membership in $L$.

So for words of length greater than $t^*$, membership in $L$ is determined by the numbers of occurrences of the letters, each capped at $t_{|\Sigma|+1}+1$. Indeed, all thresholds are at most $t_{|\Sigma|+1}$, so the capped numbers determine $i$, the rare letters, and how often these occur. Without encoding and without a mask, such a number is computed by a head whose score is $0$ at $\bos$ and at the letter $\sigma$ and very negative elsewhere, and whose value is $1$ at $\bos$ and $0$ elsewhere. Over a fine grid with a suitable overflow bound, it returns the rounded value of $1/(1+|w|_\sigma)$ if the number $|w|_\sigma$ of occurrences is below the cap, and $0$ otherwise.
\end{proof}
For sequential sums the situation is different: rotations help, and not only on short words.
\begin{proposition}\label{prop:maskseq}
Let $a,b,c\in\Sigma$ be distinct, and consider sequential sums without a mask.
\begin{enumerate}[label=(\roman*),itemsep=1pt,topsep=2pt]
\item With any schedule that contains some $\theta\notin2\pi\Z$, the language $\Sigma^*ab\,\Sigma^*$ is recognized.
\item Without positional encoding, no language that agrees with $\Sigma^*ab\,\Sigma^*$ up to finitely many words is recognized.
\end{enumerate}
\end{proposition}
\begin{proof}
\emph{(i)} We modify the number set \eqref{eq:Fmix}: we add the number $5$, and we replace $X+1$ by $X+8$ and $X+30$. Numbers between $5C$ and $X+6$ are rounded to $X$, numbers in $[X+6,X+12)$ to $X+8$, and numbers in $[X+12,2X]$ to $X+30$. As in the proof of \cref{lem:allcon}, \cref{cl:phase} holds for a first layer of heads of frequency $\theta$, now at all positions $n\ge1$, because every such position also attends to itself. The \emph{reading} at $n$ is again the tuple of the outputs of these heads at $n$. Since $Z_n=1$ in all cases, it does not depend on the length of the word. For $n\ge1$ let $n^*\ge1$ be a position with the same reading as $n$ that depends only on this reading. Let $\|x\|$ be the distance of $x$ from $2\pi\Z$, choose $\delta$ with $8\delta<\|\theta\|$, and let $X_0$ be a finite $\delta$-net of $\T$.

The second layer has for each $x\in X_0$ a head with $Q=K=0$ and the value $X$ at $\bos$. At a position $j$ for which $j^*\theta$ is within $2\delta$ of $x$, the value is $10$ if $w_j=a$ and $0$ otherwise. At a position $j$ for which $j^*\theta$ is within $4\delta$ of $x+\theta$, the value is $5$ if $w_j=b$ and $-10$ otherwise. We call these positions $x$-first and $x$-second. All other values, including that at $\eos$, are $0$. No position is both $x$-first and $x$-second. If $j$ is $x$-first, then $j\theta$ is within $3\delta$ of $x$, and so $j+1$ is $x$-second. The accumulator starts at $X$. An $x$-first letter $a$ moves it from $X$ to $X+8$. The next position is $x$-second. There the letter $b$ moves it to $X+30$, where it remains, and any other letter moves it back to $X$. At $X$ the summands $5$ and $-10$ have no effect. So the output is $X+30$ iff some $x$-first letter $a$ is followed by $b$. Every position is $x$-first for some $x\in X_0$. Hence $w\in\Sigma^*ab\,\Sigma^*$ iff one of the heads returns $X+30$.

\emph{(ii)} Let $\F$ be the number set of a model without encoding, let $n,m\ge|\F|$, and consider
\[w=c^nb^n(a^nc^nb^n)^m\notin\Sigma^*ab\,\Sigma^*,\qquad w'=c^nb^n(a^nb^nc^n)^mc^nb^n\in\Sigma^*ab\,\Sigma^*.\]
We show by induction on the layers that the state of a position is the same function of its symbol in both words. The maximal score for a given query agrees, because the two words have the same letters. In a sequential sum, each letter $\sigma$ then contributes a fixed finite summand $t_\sigma$ and acts by $f_\sigma:o\mapsto\rd(o+t_\sigma)$. Let $F_\sigma=f_\sigma^n$. If $t_\sigma\ge0$, then $F_\sigma(o)$ is the least fixed point of $f_\sigma$ that is at least $o$. If $t_\sigma\le0$, it is the largest fixed point that is at most $o$. Suppose that $t_\sigma$ and $t_\tau$ have the same sign and that $|t_\sigma|\ge|t_\tau|$. Then every fixed point of $f_\sigma$ is one of $f_\tau$, and $F_\sigma$ followed or preceded by $F_\tau$ is equal to $F_\sigma$. We say that $\sigma$ dominates $\tau$. Write $\mathsf A,\mathsf B,\mathsf C$ for $F_a,F_b,F_c$, and write products in the order of application. We have to show that
\[\mathsf C\mathsf B(\mathsf A\mathsf C\mathsf B)^m=\mathsf C\mathsf B(\mathsf A\mathsf B\mathsf C)^m \mathsf C\mathsf B.\]
\begin{itemize}[itemsep=1pt,topsep=2pt]
\item If $t_b$ and $t_c$ have the same sign, then $\mathsf B\mathsf C=\mathsf C\mathsf B=D$ with $D^2=D$, and both sides are $D(\mathsf AD)^m$.
\item Suppose that $t_a$ and $t_b$ have the same sign. If $a$ dominates $b$, then $\mathsf B\mathsf A=\mathsf A\mathsf B=\mathsf A$, and both sides are $\mathsf C\mathsf B(\mathsf A\mathsf C)^m\mathsf B$. If $b$ dominates $a$, then $\mathsf B\mathsf A=\mathsf A\mathsf B=\mathsf B$, and both sides are $(\mathsf C\mathsf B)^{m+1}$.
\item Suppose that $t_a,t_c\ge0\ge t_b$; the case of opposite signs is symmetric. For a fixed point $p$ of $f_b$ we have $p\le p \mathsf A\mathsf B$ and $p\le p \mathsf C\mathsf B$, and both $p \mathsf A\mathsf B$ and $p \mathsf C\mathsf B$ are fixed points of $f_b$. If $c$ dominates $a$, then $\mathsf C\mathsf A=\mathsf A\mathsf C=\mathsf C$, and the two sides are $(\mathsf C\mathsf B)^{m+1}$ and $\mathsf C\mathsf B\mathsf A\mathsf B(\mathsf C\mathsf B)^m$. For $p=o \mathsf C\mathsf B$ we have $p\le p \mathsf A\mathsf B\le p \mathsf C\mathsf B$, and hence $p(\mathsf C\mathsf B)^m\le p \mathsf A\mathsf B(\mathsf C\mathsf B)^m\le p(\mathsf C\mathsf B)^{m+1}$. The increasing sequence $p(\mathsf C\mathsf B)^k$ is constant for $k\ge|\F|-1$, so all three are equal. If $a$ dominates $c$, then $\mathsf C\mathsf A=\mathsf A\mathsf C=\mathsf A$, and the two sides are $\mathsf C\mathsf B(\mathsf A\mathsf B)^m$ and $\mathsf C\mathsf B(\mathsf A\mathsf B)^m \mathsf C\mathsf B$. The point $p=o \mathsf C\mathsf B(\mathsf A\mathsf B)^m$ satisfies $p \mathsf A\mathsf B=p$, as before. So $p\le p \mathsf C\mathsf B\le p \mathsf A\mathsf B=p$.
\end{itemize}
Hence all sums agree for the two words, and so do the states of the next layer. The model treats $w$ and $w'$ alike for all large $n$ and $m$.
\end{proof}
\begin{openproblem}\label{op:mask}
Characterize the regular languages that are recognized without a mask under the sequential rule, with an algebraic schedule and without encoding.
\end{openproblem}
\noindent Without encoding, a position knows its symbol and some properties of the whole word, but nothing about the letters before it. The evaluation of nested formulas in \cref{lem:sflower} is therefore not available. With rotations, \cref{prop:maskseq} shows that neighbouring positions can be related, and it is not clear how far this extends.

\subsection{Directions beyond the present model}\label{sec:app-future}
\paragraph{From representation to learning.} In our experiments, models without encoding find a solution for $(ab)^*$ under sequential sums in $8$ of $20$ runs, and models with the standard schedule in none, although by \cref{thm:main} both can represent it. A theory of this gap would have to explain which of the solutions in \cref{lem:sflower} are attractive for gradient descent, and how rotations change that. A first step would be to analyse the training of a single accumulator, for a fixed query, with and without rotated values of the score.

\paragraph{Encodings that depend on the input.} In our proofs a label is a function of the position alone. This allows us to move a suffix to another position with the same labels. If the rotation angle depends on the tokens, as in the encodings discussed in \cref{sec:app-related}, then the label is itself the state of a computation. It may have unbounded memory if angles are added exactly. An example is a rotation by $\pi$ at each letter $b$ and by $0$ at each letter $a$. Its label is the parity of the number of letters $b$, so \textsc{Parity} becomes recognizable, in contrast to \cref{cor:all}(b). It would be interesting to know which groups of rotations preserve the star-free languages.

\paragraph{Other number formats and implementations.} We assume that every addition is rounded by the same monotone map. Block floating-point formats, in which several numbers share an exponent, and stochastic rounding violate this assumption. Fused operations and extended accumulators round less often than our sequential rule and more often than the once-rounded rule. On parallel hardware the order of additions may even vary between runs. By \cref{prop:block,prop:pair}, such details can affect which languages are recognized, and a systematic treatment is open.

\paragraph{Testing the predictions on larger models.} The theorems describe the limit of long inputs. The relevant length depends on where sums saturate, which is far beyond practical lengths in \texttt{float32} but not necessarily in formats with $8$ or fewer bits. A controlled study would train a model in high precision, evaluate its attention sums in low precision under several orders of summation, and measure the length at which modular or alternating patterns are lost.

%% file: main.bbl
\newcommand{\etalchar}[1]{$^{#1}$}
\begin{thebibliography}{DRGM{\etalchar{+}}23}

\bibitem[AS23]{alman2023fast}
Josh Alman and Zhao Song.
\newblock Fast attention requires bounded entries.
\newblock In {\em Advances in Neural Information Processing Systems}, 2023.

\bibitem[BAG20]{bhattamishra2020ability}
Satwik Bhattamishra, Kabir Ahuja, and Navin Goyal.
\newblock On the ability and limitations of transformers to recognize formal languages.
\newblock In {\em Conference on Empirical Methods in Natural Language Processing}, 2020.
\newblock arXiv:2009.11264.

\bibitem[BE26]{brosamle2026low}
Moritz Br{\"o}samle and Stephan Eckstein.
\newblock The expressive power of low precision softmax transformers with (summarized) chain-of-thought.
\newblock {\em arXiv preprint arXiv:2605.18079}, 2026.

\bibitem[BF80]{brzozowski1980rtrivial}
Janusz~A. Brzozowski and Faith~E. Fich.
\newblock Languages of {R}-trivial monoids.
\newblock {\em Journal of Computer and System Sciences}, 20(1):32--49, 1980.

\bibitem[BKLP24]{barcelo2024logical}
Pablo Barcel{\'o}, Alexander Kozachinskiy, Anthony~Widjaja Lin, and Vladimir Podolskii.
\newblock Logical languages accepted by transformer encoders with hard attention.
\newblock In {\em International Conference on Learning Representations}, 2024.

\bibitem[BKLZ24]{bergstrasser2024power}
Pascal Bergstr{\"a}{\ss}er, Chris K{\"o}cher, Anthony~Widjaja Lin, and Georg Zetzsche.
\newblock The power of hard attention transformers on data sequences: A formal language theoretic perspective.
\newblock In {\em Advances in Neural Information Processing Systems}, 2024.
\newblock arXiv:2405.16166.

\bibitem[Bus87]{buss1987boolean}
Samuel~R. Buss.
\newblock The {Boolean} formula value problem is in {ALOGTIME}.
\newblock In {\em Proceedings of the 19th Annual ACM Symposium on Theory of Computing}, pages 123--131, 1987.

\bibitem[BVP{\etalchar{+}}24]{barbero2025round}
Federico Barbero, Alex Vitvitskyi, Christos Perivolaropoulos, Razvan Pascanu, and Petar Veli{\v{c}}kovi{\'c}.
\newblock Round and round we go! {What} makes rotary positional encodings useful?
\newblock {\em arXiv preprint arXiv:2410.06205}, 2024.

\bibitem[CC22]{chiang2022overcoming}
David Chiang and Peter Cholak.
\newblock Overcoming a theoretical limitation of self-attention.
\newblock In {\em Annual Meeting of the Association for Computational Linguistics}, 2022.
\newblock arXiv:2202.12172.

\bibitem[CCA{\etalchar{+}}24]{cho2024coupling}
Hanseul Cho, Jaeyoung Cha, Pranjal Awasthi, Srinadh Bhojanapalli, Anupam Gupta, and Chulhee Yun.
\newblock Position coupling: Improving length generalization of arithmetic transformers using task structure.
\newblock In {\em Advances in Neural Information Processing Systems}, 2024.
\newblock arXiv:2405.20671.

\bibitem[CCP23]{chiang2023tighter}
David Chiang, Peter Cholak, and Anand Pillay.
\newblock Tighter bounds on the expressivity of transformer encoders.
\newblock In {\em International Conference on Machine Learning}, 2023.

\bibitem[CFC{\etalchar{+}}23]{chi2023latent}
Ta-Chung Chi, Ting-Han Fan, Li-Wei Chen, Alexander~I. Rudnicky, and Peter~J. Ramadge.
\newblock Latent positional information is in the self-attention variance of transformer language models without positional embeddings.
\newblock In {\em Annual Meeting of the Association for Computational Linguistics}, 2023.
\newblock arXiv:2305.13571.

\bibitem[CFRR22]{chi2022kerple}
Ta-Chung Chi, Ting-Han Fan, Peter~J. Ramadge, and Alexander~I. Rudnicky.
\newblock {KERPLE}: Kernelized relative positional embedding for length extrapolation.
\newblock In {\em Advances in Neural Information Processing Systems}, 2022.
\newblock arXiv:2205.09921.

\bibitem[CFRR23]{chi2023dissecting}
Ta-Chung Chi, Ting-Han Fan, Alexander~I. Rudnicky, and Peter~J. Ramadge.
\newblock Dissecting transformer length extrapolation via the lens of receptive field analysis.
\newblock In {\em Annual Meeting of the Association for Computational Linguistics}, 2023.
\newblock arXiv:2212.10356.

\bibitem[CGK{\etalchar{+}}26]{cao2026flowar}
Yang Cao, Chengyue Gong, Yekun Ke, Xiaoyu Li, Yingyu Liang, Zhizhou Sha, Zhenmei Shi, and Zhao Song.
\newblock On computational limits of {FlowAR} models: Expressivity and efficiency.
\newblock In {\em International Conference on Artificial Intelligence and Statistics (AISTATS)}, 2026.

\bibitem[Chi25]{chiang2025uniform}
David Chiang.
\newblock Transformers in uniform {TC}$^0$.
\newblock {\em Transactions on Machine Learning Research}, 2025.

\bibitem[CLL{\etalchar{+}}25a]{chen2025circuit}
Bo~Chen, Xiaoyu Li, Yingyu Liang, Jiangxuan Long, Zhenmei Shi, Zhao Song, and Jiahao Zhang.
\newblock Circuit complexity bounds for {RoPE}-based transformer architecture.
\newblock In {\em Proceedings of the 2025 Conference on Empirical Methods in Natural Language Processing}, pages 11080--11097, 2025.

\bibitem[CLL{\etalchar{+}}25b]{chen2025mamba}
Yifang Chen, Xiaoyu Li, Yingyu Liang, Zhenmei Shi, and Zhao Song.
\newblock The computational limits of state-space models and {Mamba} via the lens of circuit complexity.
\newblock In {\em Conference on Parsimony and Learning (CPAL)}, 2025.

\bibitem[CLM{\etalchar{+}}24]{chen2024clex}
Guanzheng Chen, Xin Li, Zaiqiao Meng, Shangsong Liang, and Lidong Bing.
\newblock {CLEX}: Continuous length extrapolation for large language models.
\newblock In {\em International Conference on Learning Representations}, 2024.
\newblock arXiv:2310.16450.

\bibitem[CLS{\etalchar{+}}25]{chen2025hsr}
Bo~Chen, Yingyu Liang, Zhizhou Sha, Zhenmei Shi, and Zhao Song.
\newblock {HSR}-enhanced sparse attention acceleration.
\newblock In {\em Conference on Parsimony and Learning (CPAL)}, 2025.
\newblock arXiv:2410.10165.

\bibitem[CPA26]{chakrabarti2026precision}
Sayak Chakrabarti, Toniann Pitassi, and Josh Alman.
\newblock Complexity-theoretic tradeoffs between precision and expressivity in transformers.
\newblock {\em arXiv preprint arXiv:2602.02707}, 2026.

\bibitem[CWCT23]{chen2023extending}
Shouyuan Chen, Sherman Wong, Liangjian Chen, and Yuandong Tian.
\newblock Extending context window of large language models via positional interpolation.
\newblock {\em arXiv preprint arXiv:2306.15595}, 2023.

\bibitem[DC20]{dusell2020stack}
Brian DuSell and David Chiang.
\newblock Learning context-free languages with nondeterministic stack {RNNs}.
\newblock In {\em Conference on Computational Natural Language Learning (CoNLL)}, 2020.
\newblock arXiv:2010.04674.

\bibitem[DC22]{dusell2022hierarchical}
Brian DuSell and David Chiang.
\newblock Learning hierarchical structures with differentiable nondeterministic stacks.
\newblock In {\em International Conference on Learning Representations}, 2022.
\newblock arXiv:2109.01982.

\bibitem[DC23]{dusell2023surprising}
Brian DuSell and David Chiang.
\newblock The surprising computational power of nondeterministic stack {RNNs}.
\newblock In {\em International Conference on Learning Representations}, 2023.
\newblock arXiv:2210.01343.

\bibitem[DC24]{dusell2024stackattention}
Brian DuSell and David Chiang.
\newblock Stack attention: Improving the ability of transformers to model hierarchical patterns.
\newblock In {\em International Conference on Learning Representations}, 2024.
\newblock arXiv:2310.01749.

\bibitem[DHT{\etalchar{+}}26]{du2026rope}
Yufeng Du, Phillip Harris, Minyang Tian, Eliu~A. Huerta, Srikanth Ronanki, Subendhu Rongali, Aram Galstyan, and Hao Peng.
\newblock {RoPE} distinguishes neither positions nor tokens in long contexts, provably.
\newblock {\em arXiv preprint arXiv:2605.15514}, 2026.

\bibitem[DRGM{\etalchar{+}}23]{deletang2023chomsky}
Gr{\'e}goire Del{\'e}tang, Anian Ruoss, Jordi Grau-Moya, Tim Genewein, Li~Kevin Wenliang, Elliot Catt, Chris Cundy, Marcus Hutter, Shane Legg, Joel Veness, and Pedro~A. Ortega.
\newblock Neural networks and the {Chomsky} hierarchy.
\newblock In {\em International Conference on Learning Representations}, 2023.

\bibitem[DSL{\etalchar{+}}25]{du2025protocolbench}
Hongyi Du, Jiaqi Su, Jisen Li, Lijie Ding, Yingxuan Yang, Peixuan Han, Xiangru Tang, Kunlun Zhu, and Jiaxuan You.
\newblock {ProtocolBench}: Which {LLM} {MultiAgent} protocol to choose?
\newblock {\em arXiv preprint arXiv:2510.17149}, 2025.

\bibitem[DSS22]{dufter2022position}
Philipp Dufter, Martin Schmitt, and Hinrich Sch{\"u}tze.
\newblock Position information in transformers: An overview.
\newblock {\em Computational Linguistics}, 2022.
\newblock arXiv:2102.11090.

\bibitem[DYY{\etalchar{+}}19]{dai2019transformerxl}
Zihang Dai, Zhilin Yang, Yiming Yang, Jaime Carbonell, Quoc~V. Le, and Ruslan Salakhutdinov.
\newblock Transformer-{XL}: Attentive language models beyond a fixed-length context.
\newblock In {\em Annual Meeting of the Association for Computational Linguistics}, 2019.
\newblock arXiv:1901.02860.

\bibitem[DYZ{\etalchar{+}}26]{dooley2026vc}
Gavin Dooley, Andy Yang, Yijia~Jessica Zhu, David Chiang, Peter Cholak, and Anand Pillay.
\newblock {VC} dimension and expressivity of real-valued transformers.
\newblock {\em arXiv preprint arXiv:2609.31999}, 2026.

\bibitem[DZZ{\etalchar{+}}24]{ding2024longrope}
Yiran Ding, Li~Lyna Zhang, Chengruidong Zhang, Yuanyuan Xu, Ning Shang, Jiahang Xu, Fan Yang, and Mao Yang.
\newblock {LongRoPE}: Extending {LLM} context window beyond 2 million tokens.
\newblock In {\em International Conference on Machine Learning}, 2024.
\newblock arXiv:2402.13753.

\bibitem[FSS84]{furst1984parity}
Merrick Furst, James~B. Saxe, and Michael Sipser.
\newblock Parity, circuits, and the polynomial-time hierarchy.
\newblock {\em Mathematical Systems Theory}, 17(1):13--27, 1984.

\bibitem[FZG{\etalchar{+}}23]{feng2023revealing}
Guhao Feng, Bohang Zhang, Yuntian Gu, Haotian Ye, Di~He, and Liwei Wang.
\newblock Towards revealing the mystery behind chain of thought: A theoretical perspective.
\newblock In {\em Advances in Neural Information Processing Systems}, 2023.

\bibitem[GEAC25]{gelberg2025drope}
Yoav Gelberg, Koshi Eguchi, Takuya Akiba, and Edoardo Cetin.
\newblock Extending the context of pretrained {LLMs} by dropping their positional embeddings.
\newblock {\em arXiv preprint arXiv:2512.12167}, 2025.

\bibitem[GLL{\etalchar{+}}25]{gong2025highorder}
Chengyue Gong, Xiaoyu Li, Yingyu Liang, Jiangxuan Long, Zhenmei Shi, Zhao Song, and Yu~Tian.
\newblock Theoretical guarantees for high order trajectory refinement in generative flows.
\newblock {\em arXiv preprint arXiv:2503.09069}, 2025.

\bibitem[GLS{\etalchar{+}}25]{gu2025dpntk}
Jiuxiang Gu, Yingyu Liang, Zhizhou Sha, Zhenmei Shi, and Zhao Song.
\newblock Differential privacy mechanisms in neural tangent kernel regression.
\newblock In {\em Winter Conference on Applications of Computer Vision (WACV)}, 2025.
\newblock arXiv:2407.13621.

\bibitem[GPSS80]{gabbay1980temporal}
Dov Gabbay, Amir Pnueli, Saharon Shelah, and Jonathan Stavi.
\newblock On the temporal analysis of fairness.
\newblock In {\em Proceedings of the 7th ACM SIGPLAN-SIGACT Symposium on Principles of Programming Languages}, pages 163--173, 1980.

\bibitem[GWWS24]{golovneva2024cope}
Olga Golovneva, Tianlu Wang, Jason Weston, and Sainbayar Sukhbaatar.
\newblock Contextual position encoding: Learning to count what's important.
\newblock {\em arXiv preprint arXiv:2405.18719}, 2024.

\bibitem[HAF22]{hao2022formal}
Yiding Hao, Dana Angluin, and Robert Frank.
\newblock Formal language recognition by hard attention transformers: Perspectives from circuit complexity.
\newblock {\em Transactions of the Association for Computational Linguistics}, 2022.
\newblock arXiv:2204.06618.

\bibitem[Hah20]{hahn2020theoretical}
Michael Hahn.
\newblock Theoretical limitations of self-attention in neural sequence models.
\newblock {\em Transactions of the Association for Computational Linguistics}, 8:156--171, 2020.

\bibitem[HAM02]{hesse2002uniform}
William Hesse, Eric Allender, and David~A. {Mix Barrington}.
\newblock Uniform constant-depth threshold circuits for division and iterated multiplication.
\newblock {\em Journal of Computer and System Sciences}, 65(4):695--716, 2002.

\bibitem[HBB{\etalchar{+}}26]{huang2026decompiling}
Xinting Huang, Aleksandra Bakalova, Satwik Bhattamishra, William Merrill, and Michael Hahn.
\newblock Discovering interpretable algorithms by decompiling transformers to {RASP}.
\newblock In {\em International Conference on Machine Learning}, 2026.
\newblock arXiv:2602.08857.

\bibitem[HFL{\etalchar{+}}24]{he2024bipe}
Zhenyu He, Guhao Feng, Shengjie Luo, Kai Yang, Liwei Wang, Jingjing Xu, Zhi Zhang, Hongxia Yang, and Di~He.
\newblock Two stones hit one bird: Bilevel positional encoding for better length extrapolation.
\newblock In {\em International Conference on Machine Learning}, 2024.
\newblock arXiv:2401.16421.

\bibitem[HJL{\etalchar{+}}25]{hua2025fope}
Ermo Hua, Che Jiang, Xingtai Lv, Kaiyan Zhang, Youbang Sun, Yuchen Fan, Xuekai Zhu, Biqing Qi, Ning Ding, and Bowen Zhou.
\newblock {Fourier} position embedding: Enhancing attention's periodic extension for length generalization.
\newblock In {\em International Conference on Machine Learning}, 2025.
\newblock arXiv:2412.17739.

\bibitem[HJQ{\etalchar{+}}24]{hong2024token}
Xiangyu Hong, Che Jiang, Biqing Qi, Fandong Meng, Mo~Yu, Bowen Zhou, and Jie Zhou.
\newblock On the token distance modeling ability of higher {RoPE} attention dimension.
\newblock In {\em Findings of the Association for Computational Linguistics: EMNLP}, 2024.
\newblock arXiv:2410.08703.

\bibitem[HLGC21]{he2021deberta}
Pengcheng He, Xiaodong Liu, Jianfeng Gao, and Weizhu Chen.
\newblock {DeBERTa}: Decoding-enhanced {BERT} with disentangled attention.
\newblock In {\em International Conference on Learning Representations}, 2021.
\newblock arXiv:2006.03654.

\bibitem[HLXX20]{huang2020improve}
Zhiheng Huang, Davis Liang, Peng Xu, and Bing Xiang.
\newblock Improve transformer models with better relative position embeddings.
\newblock In {\em Findings of the Association for Computational Linguistics: EMNLP}, 2020.
\newblock arXiv:2009.13658.

\bibitem[HPHY24]{heo2024vision}
Byeongho Heo, Song Park, Dongyoon Han, and Sangdoo Yun.
\newblock Rotary position embedding for vision transformer.
\newblock In {\em European Conference on Computer Vision (ECCV)}, 2024.
\newblock arXiv:2403.13298.

\bibitem[HR24]{hahn2024sensitive}
Michael Hahn and Mark Rofin.
\newblock Why are sensitive functions hard for transformers?
\newblock In {\em Annual Meeting of the Association for Computational Linguistics}, 2024.
\newblock arXiv:2402.09963.

\bibitem[HRP{\etalchar{+}}22]{haviv2022transformer}
Adi Haviv, Ori Ram, Ofir Press, Peter Izsak, and Omer Levy.
\newblock Transformer language models without positional encodings still learn positional information.
\newblock In {\em Findings of the Association for Computational Linguistics: EMNLP}, 2022.
\newblock arXiv:2203.16634.

\bibitem[HVU{\etalchar{+}}19]{huang2019music}
Cheng-Zhi~Anna Huang, Ashish Vaswani, Jakob Uszkoreit, Noam Shazeer, Ian Simon, Curtis Hawthorne, Andrew~M. Dai, Matthew~D. Hoffman, Monica Dinculescu, and Douglas Eck.
\newblock Music transformer.
\newblock In {\em International Conference on Learning Representations}, 2019.
\newblock arXiv:1809.04281.

\bibitem[HYB{\etalchar{+}}25]{huang2025formal}
Xinting Huang, Andy Yang, Satwik Bhattamishra, Yash Sarrof, Andreas Krebs, Hattie Zhou, Preetum Nakkiran, and Michael Hahn.
\newblock A formal framework for understanding length generalization in transformers.
\newblock In {\em International Conference on Learning Representations}, 2025.
\newblock arXiv:2410.02140.

\bibitem[Je{\v{r}}12]{jerabek2012root}
Emil Je{\v{r}}{\'a}bek.
\newblock Root finding with threshold circuits.
\newblock {\em Theoretical Computer Science}, 462:59--69, 2012.

\bibitem[JHZL25]{jiang2025turing}
Hongjian Jiang, Michael Hahn, Georg Zetzsche, and Anthony~Widjaja Lin.
\newblock Softmax transformers are turing-complete.
\newblock {\em arXiv preprint arXiv:2511.20038}, 2025.

\bibitem[JSH{\etalchar{+}}26]{jerad2026contextfree}
Selim Jerad, Anej Svete, Sophie Hao, Ryan Cotterell, and William Merrill.
\newblock Context-free recognition with transformers.
\newblock {\em arXiv preprint arXiv:2601.01754}, 2026.

\bibitem[JSLC26]{jerad2026rope}
Selim Jerad, Anej Svete, Jiaoda Li, and Ryan Cotterell.
\newblock Disentangling the expressivity of {RoPE}.
\newblock In {\em Conference on Language Modeling (COLM)}, 2026.
\newblock arXiv:2608.11909.

\bibitem[Kam68]{kamp1968tense}
Hans Kamp.
\newblock {\em Tense Logic and the Theory of Linear Order}.
\newblock PhD thesis, University of California, Los Angeles, 1968.

\bibitem[KHL21]{ke2021tupe}
Guolin Ke, Di~He, and Tie-Yan Liu.
\newblock Rethinking positional encoding in language pre-training.
\newblock In {\em International Conference on Learning Representations}, 2021.
\newblock arXiv:2006.15595.

\bibitem[KKSI21]{kiyono2021shape}
Shun Kiyono, Sosuke Kobayashi, Jun Suzuki, and Kentaro Inui.
\newblock {SHAPE}: Shifted absolute position embedding for transformers.
\newblock In {\em Conference on Empirical Methods in Natural Language Processing}, 2021.
\newblock arXiv:2109.05644.

\bibitem[KPN{\etalchar{+}}23]{kazemnejad2023impact}
Amirhossein Kazemnejad, Inkit Padhi, Karthikeyan {Natesan Ramamurthy}, Payel Das, and Siva Reddy.
\newblock The impact of positional encoding on length generalization in transformers.
\newblock In {\em Advances in Neural Information Processing Systems}, 2023.
\newblock arXiv:2305.19466.

\bibitem[LAG{\etalchar{+}}23]{liu2023shortcuts}
Bingbin Liu, Jordan~T. Ash, Surbhi Goel, Akshay Krishnamurthy, and Cyril Zhang.
\newblock Transformers learn shortcuts to automata.
\newblock In {\em International Conference on Learning Representations}, 2023.

\bibitem[LC25]{li2025fixed}
Jiaoda Li and Ryan Cotterell.
\newblock Characterizing the expressivity of fixed-precision transformer language models.
\newblock In {\em Advances in Neural Information Processing Systems}, 2025.
\newblock arXiv:2505.23623.

\bibitem[LC26]{li2026local}
Jiaoda Li and Ryan Cotterell.
\newblock Characterizing the expressivity of local attention in transformers.
\newblock {\em arXiv preprint arXiv:2605.00768}, 2026.

\bibitem[Li25]{li2025theoretical}
Yin Li.
\newblock Theoretical analysis of positional encodings in transformer models: Impact on expressiveness and generalization.
\newblock {\em arXiv preprint arXiv:2506.06398}, 2025.

\bibitem[Li26]{li2026exactpruning}
Xiaoyu Li.
\newblock Exact error-compensated pruning in matrix multiplication time.
\newblock Cryptology ePrint Archive, Paper 2026/2004, 2026.

\bibitem[LK25]{london2025pause}
Charles London and Varun Kanade.
\newblock Pause tokens strictly increase the expressivity of constant-depth transformers.
\newblock In {\em Advances in Neural Information Processing Systems}, 2025.

\bibitem[LL26a]{li2026anytime}
Xiaoyu Li and Jiangxuan Long.
\newblock Anytime-valid {PAC-Bayes} certificates for adaptive test-time scaling.
\newblock In {\em Advances in Neural Information Processing Systems}, 2026.
\newblock Extended version: arXiv:2611.21241.

\bibitem[LL26b]{li2026price}
Xiaoyu Li and Jiangxuan Long.
\newblock The price of choosing examples: Context overfitting in adaptive in-context learning.
\newblock In {\em Advances in Neural Information Processing Systems}, 2026.
\newblock Extended version: arXiv:2611.21251.

\bibitem[LLJ{\etalchar{+}}26]{li2026multi}
Jisen Li, Bingxuan Li, Nanyi Jiang, Xuying Ning, Xiyao Wang, Yifan Shen, Heng Wang, Yuqing Jian, Xiaoxia Wu, Ben Athiwaratkun, et~al.
\newblock Multi-turn agentic scientific literature search via workflow induction.
\newblock {\em arXiv preprint arXiv:2607.00597}, 2026.

\bibitem[LLSS24]{li2024sparsegpt}
Xiaoyu Li, Yingyu Liang, Zhenmei Shi, and Zhao Song.
\newblock A tighter complexity analysis of {SparseGPT}.
\newblock In {\em Workshop on Machine Learning and Compression, NeurIPS}, 2024.
\newblock arXiv:2408.12151.

\bibitem[LLZ{\etalchar{+}}22]{luo2022powerful}
Shengjie Luo, Shanda Li, Shuxin Zheng, Tie-Yan Liu, Liwei Wang, and Di~He.
\newblock Your transformer may not be as powerful as you expect.
\newblock In {\em Advances in Neural Information Processing Systems}, 2022.
\newblock arXiv:2205.13401.

\bibitem[LLZM24]{li2024chain}
Zhiyuan Li, Hong Liu, Denny Zhou, and Tengyu Ma.
\newblock Chain of thought empowers transformers to solve inherently serial problems.
\newblock In {\em International Conference on Learning Representations}, 2024.

\bibitem[LSS{\etalchar{+}}25a]{liang2025smoothness}
Yingyu Liang, Zhizhou Sha, Zhenmei Shi, Zhao Song, Mingda Wan, and Yufa Zhou.
\newblock Unraveling the smoothness properties of diffusion models: A {Gaussian} mixture perspective.
\newblock In {\em IEEE/CVF International Conference on Computer Vision (ICCV)}, pages 11436--11446, 2025.
\newblock arXiv:2405.16418.

\bibitem[LSS{\etalchar{+}}25b]{liang2025looped}
Yingyu Liang, Zhizhou Sha, Zhenmei Shi, Zhao Song, and Yufa Zhou.
\newblock Looped {ReLU} {MLPs} may be all you need as practical programmable computers.
\newblock In {\em International Conference on Artificial Intelligence and Statistics (AISTATS)}, 2025.
\newblock arXiv:2410.09375.

\bibitem[LSSM26]{li2026wordram}
Yanhong Li, Anej Svete, Ashish Sabharwal, and William Merrill.
\newblock Efficiently representing algorithms with chain-of-thought transformers.
\newblock In {\em Advances in Neural Information Processing Systems}, 2026.
\newblock arXiv:2606.19697.

\bibitem[LYDH20]{liu2020floater}
Xuanqing Liu, Hsiang-Fu Yu, Inderjit Dhillon, and Cho-Jui Hsieh.
\newblock Learning to encode position for transformer with continuous dynamical model.
\newblock In {\em International Conference on Machine Learning}, 2020.
\newblock arXiv:2003.09229.

\bibitem[LYG{\etalchar{+}}24]{li2024fire}
Shanda Li, Chong You, Guru Guruganesh, Joshua Ainslie, Santiago Ontanon, Manzil Zaheer, Sumit Sanghai, Yiming Yang, Sanjiv Kumar, and Srinadh Bhojanapalli.
\newblock Functional interpolation for relative positions improves long context transformers.
\newblock In {\em International Conference on Learning Representations}, 2024.
\newblock arXiv:2310.04418.

\bibitem[Mah53]{mahler1953pi}
Kurt Mahler.
\newblock On the approximation of $\pi$.
\newblock {\em Indagationes Mathematicae}, 15:30--42, 1953.

\bibitem[MBS{\etalchar{+}}24]{mcleish2024arithmetic}
Sean McLeish, Arpit Bansal, Alex Stein, Neel Jain, John Kirchenbauer, Brian~R. Bartoldson, Bhavya Kailkhura, Abhinav Bhatele, Jonas Geiping, Avi Schwarzschild, and Tom Goldstein.
\newblock Transformers can do arithmetic with the right embeddings.
\newblock In {\em Advances in Neural Information Processing Systems}, 2024.
\newblock arXiv:2405.17399.

\bibitem[Mer19]{merrill2019sequential}
William Merrill.
\newblock Sequential neural networks as automata.
\newblock In {\em Workshop on Deep Learning and Formal Languages, ACL}, 2019.
\newblock arXiv:1906.01615.

\bibitem[Mer20]{merrill2020counter}
William Merrill.
\newblock On the linguistic capacity of real-time counter automata.
\newblock {\em arXiv preprint arXiv:2004.06866}, 2020.

\bibitem[MJL{\etalchar{+}}26]{merrill2026lrnn}
William Merrill, Hongjian Jiang, Yanhong Li, Anthony Lin, and Ashish Sabharwal.
\newblock Why are linear {RNNs} more parallelizable?
\newblock In {\em International Conference on Machine Learning}, 2026.
\newblock arXiv:2603.03612.

\bibitem[MLR{\etalchar{+}}26]{merrill2026olmohybrid}
William Merrill, Yanhong Li, Tyler Romero, Anej Svete, Caia Costello, Pradeep Dasigi, Dirk Groeneveld, David Heineman, Bailey Kuehl, Nathan Lambert, Chuan Li, Kyle Lo, Saumya Malik, DJ~Matusz, Benjamin Minixhofer, Jacob Morrison, Luca Soldaini, Finbarr Timbers, Pete Walsh, Noah~A. Smith, Hannaneh Hajishirzi, and Ashish Sabharwal.
\newblock {Olmo} hybrid: From theory to practice and back.
\newblock {\em arXiv preprint arXiv:2604.03444}, 2026.

\bibitem[MP71]{mcnaughton1971counter}
Robert McNaughton and Seymour Papert.
\newblock {\em Counter-Free Automata}.
\newblock MIT Press, 1971.

\bibitem[MPS24]{merrill2024illusion}
William Merrill, Jackson Petty, and Ashish Sabharwal.
\newblock The illusion of state in state-space models.
\newblock In {\em International Conference on Machine Learning}, 2024.
\newblock arXiv:2404.08819.

\bibitem[MRG{\etalchar{+}}21]{merrill2021norm}
William Merrill, Vivek Ramanujan, Yoav Goldberg, Roy Schwartz, and Noah Smith.
\newblock Effects of parameter norm growth during transformer training: Inductive bias from gradient descent.
\newblock In {\em Conference on Empirical Methods in Natural Language Processing}, 2021.
\newblock arXiv:2010.09697.

\bibitem[MS23a]{merrill2023logic}
William Merrill and Ashish Sabharwal.
\newblock A logic for expressing log-precision transformers.
\newblock In {\em Advances in Neural Information Processing Systems}, 2023.
\newblock arXiv:2210.02671.

\bibitem[MS23b]{merrill2023parallelism}
William Merrill and Ashish Sabharwal.
\newblock The parallelism tradeoff: Limitations of log-precision transformers.
\newblock {\em Transactions of the Association for Computational Linguistics}, 11:531--545, 2023.

\bibitem[MS24]{merrill2024cot}
William Merrill and Ashish Sabharwal.
\newblock The expressive power of transformers with chain of thought.
\newblock In {\em International Conference on Learning Representations}, 2024.
\newblock arXiv:2310.07923.

\bibitem[MS25a]{merrill2025padding}
William Merrill and Ashish Sabharwal.
\newblock Exact expressive power of transformers with padding.
\newblock In {\em Advances in Neural Information Processing Systems}, 2025.

\bibitem[MS25b]{merrill2025depth}
William Merrill and Ashish Sabharwal.
\newblock A little depth goes a long way: The expressive power of log-depth transformers.
\newblock In {\em Advances in Neural Information Processing Systems}, 2025.
\newblock arXiv:2503.03961.

\bibitem[MSS22]{merrill2022saturated}
William Merrill, Ashish Sabharwal, and Noah~A. Smith.
\newblock Saturated transformers are constant-depth threshold circuits.
\newblock {\em Transactions of the Association for Computational Linguistics}, 10:843--856, 2022.

\bibitem[MSU03]{muchnik2003almost}
Andrei Muchnik, Alexei Semenov, and Maxim Ushakov.
\newblock Almost periodic sequences.
\newblock {\em Theoretical Computer Science}, 304(1--3):1--33, 2003.

\bibitem[MT22]{merrill2022extracting}
William Merrill and Nikolaos Tsilivis.
\newblock Extracting finite automata from {RNNs} using state merging.
\newblock {\em arXiv preprint arXiv:2201.12451}, 2022.

\bibitem[MWG{\etalchar{+}}20]{merrill2020hierarchy}
William Merrill, Gail Weiss, Yoav Goldberg, Roy Schwartz, Noah~A. Smith, and Eran Yahav.
\newblock A formal hierarchy of {RNN} architectures.
\newblock In {\em Annual Meeting of the Association for Computational Linguistics}, 2020.
\newblock arXiv:2004.08500.

\bibitem[MXW{\etalchar{+}}24]{men2024base}
Xin Men, Mingyu Xu, Bingning Wang, Qingyu Zhang, Hongyu Lin, Xianpei Han, and Weipeng Chen.
\newblock Base of {RoPE} bounds context length.
\newblock {\em arXiv preprint arXiv:2405.14591}, 2024.

\bibitem[NCB26]{nowak2026compositional}
Franz Nowak, Ryan Cotterell, and Reda Boumasmoud.
\newblock A compositional theory of causally masked transformers.
\newblock {\em arXiv preprint arXiv:2607.26988}, 2026.

\bibitem[PBM21]{perez2021attention}
Jorge P{\'e}rez, Pablo Barcel{\'o}, and Javier Marinkovic.
\newblock Attention is {Turing}-complete.
\newblock {\em Journal of Machine Learning Research}, 22(75):1--35, 2021.

\bibitem[PMB24]{pfau2024dot}
Jacob Pfau, William Merrill, and Samuel~R. Bowman.
\newblock Let's think dot by dot: Hidden computation in transformer language models.
\newblock In {\em Conference on Language Modeling (COLM)}, 2024.
\newblock arXiv:2404.15758.

\bibitem[PMS26]{petty2026statebench}
Jackson Petty, William Merrill, and Ashish Sabharwal.
\newblock A fine-grained hierarchy and benchmark for state tracking in language models.
\newblock {\em arXiv preprint arXiv:2611.03094}, 2026.

\bibitem[PQFS24]{peng2024yarn}
Bowen Peng, Jeffrey Quesnelle, Honglu Fan, and Enrico Shippole.
\newblock {YaRN}: Efficient context window extension of large language models.
\newblock In {\em International Conference on Learning Representations}, 2024.
\newblock arXiv:2309.00071.

\bibitem[PSL22]{press2022alibi}
Ofir Press, Noah~A. Smith, and Mike Lewis.
\newblock Train short, test long: Attention with linear biases enables input length extrapolation.
\newblock In {\em International Conference on Learning Representations}, 2022.

\bibitem[RDG{\etalchar{+}}23]{ruoss2023randomized}
Anian Ruoss, Gr{\'e}goire Del{\'e}tang, Tim Genewein, Jordi Grau-Moya, R{\'o}bert Csord{\'a}s, Mehdi Bennani, Shane Legg, and Joel Veness.
\newblock Randomized positional encodings boost length generalization of transformers.
\newblock In {\em Annual Meeting of the Association for Computational Linguistics}, 2023.
\newblock arXiv:2305.16843.

\bibitem[RSR{\etalchar{+}}20]{raffel2020t5}
Colin Raffel, Noam Shazeer, Adam Roberts, Katherine Lee, Sharan Narang, Michael Matena, Yanqi Zhou, Wei Li, and Peter~J. Liu.
\newblock Exploring the limits of transfer learning with a unified text-to-text transformer.
\newblock {\em Journal of Machine Learning Research}, 2020.
\newblock arXiv:1910.10683.

\bibitem[SAC{\etalchar{+}}25]{strobl2025transducers}
Lena Strobl, Dana Angluin, David Chiang, Jonathan Rawski, and Ashish Sabharwal.
\newblock Transformers as transducers.
\newblock {\em Transactions of the Association for Computational Linguistics}, 2025.
\newblock arXiv:2404.02040.

\bibitem[SAL{\etalchar{+}}24]{su2024roformer}
Jianlin Su, Murtadha Ahmed, Yu~Lu, Shengfeng Pan, Bo~Wen, and Yunfeng Liu.
\newblock {RoFormer}: Enhanced transformer with rotary position embedding.
\newblock {\em Neurocomputing}, 568:127063, 2024.

\bibitem[SC24]{svete2024ngram}
Anej Svete and Ryan Cotterell.
\newblock Transformers can represent $n$-gram language models.
\newblock {\em arXiv preprint arXiv:2404.14994}, 2024.

\bibitem[Sch65]{schutzenberger1965finite}
Marcel-Paul Sch{\"u}tzenberger.
\newblock On finite monoids having only trivial subgroups.
\newblock {\em Information and Control}, 8(2):190--194, 1965.

\bibitem[SDP{\etalchar{+}}23]{sun2023xpos}
Yutao Sun, Li~Dong, Barun Patra, Shuming Ma, Shaohan Huang, Alon Benhaim, Vishrav Chaudhary, Xia Song, and Furu Wei.
\newblock A length-extrapolatable transformer.
\newblock In {\em Annual Meeting of the Association for Computational Linguistics}, 2023.
\newblock arXiv:2212.10554.

\bibitem[Sem84]{semenov1984logical}
Alexei~L. Semenov.
\newblock Logical theories of one-place functions on the set of natural numbers.
\newblock {\em Mathematics of the USSR-Izvestiya}, 22(3):587--618, 1984.

\bibitem[SHT23]{sanford2023representational}
Clayton Sanford, Daniel Hsu, and Matus Telgarsky.
\newblock Representational strengths and limitations of transformers.
\newblock In {\em Advances in Neural Information Processing Systems}, 2023.
\newblock arXiv:2306.02896.

\bibitem[SHT24]{sanford2024parallel}
Clayton Sanford, Daniel Hsu, and Matus Telgarsky.
\newblock Transformers, parallel computation, and logarithmic depth.
\newblock {\em arXiv preprint arXiv:2402.09268}, 2024.

\bibitem[SKR{\etalchar{+}}22]{sinha2022curious}
Koustuv Sinha, Amirhossein Kazemnejad, Siva Reddy, Joelle Pineau, Dieuwke Hupkes, and Adina Williams.
\newblock The curious case of absolute position embeddings.
\newblock In {\em Findings of the Association for Computational Linguistics: EMNLP}, 2022.
\newblock arXiv:2210.12574.

\bibitem[SMCS26]{svete2026padded}
Anej Svete, William Merrill, Ryan Cotterell, and Ashish Sabharwal.
\newblock Revisiting padded transformer expressivity: Which architectural choices matter and which don't.
\newblock {\em arXiv preprint arXiv:2605.30523}, 2026.

\bibitem[SMW{\etalchar{+}}24]{strobl2024survey}
Lena Strobl, William Merrill, Gail Weiss, David Chiang, and Dana Angluin.
\newblock What formal languages can transformers express? {A} survey.
\newblock {\em Transactions of the Association for Computational Linguistics}, 12:543--561, 2024.

\bibitem[SUV18]{shaw2018relative}
Peter Shaw, Jakob Uszkoreit, and Ashish Vaswani.
\newblock Self-attention with relative position representations.
\newblock In {\em Conference of the North American Chapter of the Association for Computational Linguistics (NAACL)}, 2018.
\newblock arXiv:1803.02155.

\bibitem[VSP{\etalchar{+}}17]{vaswani2017attention}
Ashish Vaswani, Noam Shazeer, Niki Parmar, Jakob Uszkoreit, Llion Jones, Aidan~N. Gomez, Lukasz Kaiser, and Illia Polosukhin.
\newblock Attention is all you need.
\newblock In {\em Advances in Neural Information Processing Systems}, 2017.
\newblock arXiv:1706.03762.

\bibitem[Wal82]{walters1982ergodic}
Peter Walters.
\newblock {\em An Introduction to Ergodic Theory}.
\newblock Graduate Texts in Mathematics. Springer, 1982.

\bibitem[WC20]{wang2020what}
Yu-An Wang and Yun-Nung Chen.
\newblock What do position embeddings learn? an empirical study of pre-trained language model positional encoding.
\newblock In {\em Conference on Empirical Methods in Natural Language Processing}, 2020.
\newblock arXiv:2010.04903.

\bibitem[WGY21]{weiss2021thinking}
Gail Weiss, Yoav Goldberg, and Eran Yahav.
\newblock Thinking like transformers.
\newblock In {\em International Conference on Machine Learning}, 2021.
\newblock arXiv:2106.06981.

\bibitem[WJW{\etalchar{+}}24]{wang2024nope}
Jie Wang, Tao Ji, Yuanbin Wu, Hang Yan, Tao Gui, Qi~Zhang, Xuanjing Huang, and Xiaoling Wang.
\newblock Length generalization of causal transformers without position encoding.
\newblock In {\em Findings of the Association for Computational Linguistics: ACL}, 2024.
\newblock arXiv:2404.12224.

\bibitem[WKL{\etalchar{+}}24]{wang2024resonance}
Suyuchen Wang, Ivan Kobyzev, Peng Lu, Mehdi Rezagholizadeh, and Bang Liu.
\newblock Resonance {RoPE}: Improving context length generalization of large language models.
\newblock In {\em Findings of the Association for Computational Linguistics: ACL}, 2024.
\newblock arXiv:2403.00071.

\bibitem[WZL{\etalchar{+}}20]{wang2020complex}
Benyou Wang, Donghao Zhao, Christina Lioma, Qiuchi Li, Peng Zhang, and Jakob~Grue Simonsen.
\newblock Encoding word order in complex embeddings.
\newblock In {\em International Conference on Learning Representations}, 2020.
\newblock arXiv:1912.12333.

\bibitem[YBR{\etalchar{+}}20]{yun2020universal}
Chulhee Yun, Srinadh Bhojanapalli, Ankit~Singh Rawat, Sashank~J. Reddi, and Sanjiv Kumar.
\newblock Are transformers universal approximators of sequence-to-sequence functions?
\newblock In {\em International Conference on Learning Representations}, 2020.
\newblock arXiv:1912.10077.

\bibitem[YBZ{\etalchar{+}}26]{yang2026lengthbounds}
Andy Yang, Pascal Bergstr{\"a}{\ss}er, Georg Zetzsche, David Chiang, and Anthony~W. Lin.
\newblock Length generalization bounds for transformers.
\newblock {\em arXiv preprint arXiv:2603.02238}, 2026.

\bibitem[YC24]{yang2024counting}
Andy Yang and David Chiang.
\newblock Counting like transformers: Compiling temporal counting logic into softmax transformers.
\newblock In {\em Conference on Language Modeling (COLM)}, 2024.
\newblock arXiv:2404.04393.

\bibitem[YCA24]{yang2024masked}
Andy Yang, David Chiang, and Dana Angluin.
\newblock Masked hard-attention transformers recognize exactly the star-free languages.
\newblock In {\em Advances in Neural Information Processing Systems}, 2024.

\bibitem[YCC25]{yang2025knee}
Andy Yang, Micha{\"e}l Cadilhac, and David Chiang.
\newblock Knee-deep in {C-RASP}: A transformer depth hierarchy.
\newblock In {\em Advances in Neural Information Processing Systems}, 2025.

\bibitem[YPPN21]{yao2021bounded}
Shunyu Yao, Binghui Peng, Christos Papadimitriou, and Karthik Narasimhan.
\newblock Self-attention networks can process bounded hierarchical languages.
\newblock In {\em Annual Meeting of the Association for Computational Linguistics}, 2021.
\newblock arXiv:2105.11115.

\bibitem[YSCA24]{yang2024simulating}
Andy Yang, Lena Strobl, David Chiang, and Dana Angluin.
\newblock Simulating hard attention using soft attention.
\newblock {\em arXiv preprint arXiv:2412.09925}, 2024.

\bibitem[YSL{\etalchar{+}}25]{yang2025probability}
Andy Yang, Anej Svete, Jiaoda Li, Anthony~Widjaja Lin, Jonathan Rawski, Ryan Cotterell, and David Chiang.
\newblock Probability distributions computed by autoregressive transformers.
\newblock {\em arXiv preprint arXiv:2510.27118}, 2025.

\bibitem[YSW{\etalchar{+}}25]{yang2025path}
Songlin Yang, Yikang Shen, Kaiyue Wen, Shawn Tan, Mayank Mishra, Liliang Ren, Rameswar Panda, and Yoon Kim.
\newblock {PaTH} attention: Position encoding via accumulating {Householder} transformations.
\newblock In {\em Advances in Neural Information Processing Systems}, 2025.
\newblock arXiv:2505.16381.

\bibitem[YWX{\etalchar{+}}25]{yang2025cookbook}
Andy Yang, Christopher Watson, Anton Xue, Satwik Bhattamishra, Jose Llarena, William Merrill, Emile Dos~Santos Ferreira, Anej Svete, and David Chiang.
\newblock The transformer cookbook.
\newblock {\em arXiv preprint arXiv:2510.00368}, 2025.

\bibitem[ZBL{\etalchar{+}}24]{zhou2024algorithms}
Hattie Zhou, Arwen Bradley, Etai Littwin, Noam Razin, Omid Saremi, Josh Susskind, Samy Bengio, and Preetum Nakkiran.
\newblock What algorithms can transformers learn? a study in length generalization.
\newblock In {\em International Conference on Learning Representations}, 2024.
\newblock arXiv:2310.16028.

\bibitem[ZC26]{zhu2026volume}
Yijia~Jessica Zhu and David Chiang.
\newblock Exact-solution volume and length generalization in transformers.
\newblock {\em arXiv preprint arXiv:2610.07676}, 2026.

\bibitem[ZJY{\etalchar{+}}26]{zetzsche2026compression}
Georg Zetzsche, Hongjian Jiang, Andy Yang, Pascal Bergstr{\"a}{\ss}er, Marco S{\"a}lzer, David Chiang, and Anthony~W. Lin.
\newblock Length generalization for transformers via compression.
\newblock {\em arXiv preprint arXiv:2609.08851}, 2026.

\bibitem[ZZ20]{zeilberger2020pi}
Doron Zeilberger and Wadim Zudilin.
\newblock The irrationality measure of $\pi$ is at most 7.103205334137\ldots.
\newblock {\em Moscow Journal of Combinatorics and Number Theory}, 9(4):407--419, 2020.

\end{thebibliography}
